\documentclass{article}
\ifdefined\pdfsuppressptexinfo\pdfsuppressptexinfo=-1 \fi
\usepackage{iclr2027_conference,times}
\iclrfinalcopy
\usepackage[T1]{fontenc}
\usepackage{amsmath,amssymb,amsthm}
\usepackage{graphicx,booktabs}
\usepackage{multirow}
\newlength{\cmidruleht}
\usepackage{placeins}
\usepackage{titletoc} 
\usepackage{wrapfig}
\usepackage{subcaption}
\usepackage{algorithm,algorithmic}
\usepackage{hyperref}
\usepackage{url}
\usepackage{xcolor}
\usepackage{colortbl}
\definecolor{wcwrow}{gray}{0.90} 
\newcommand{\wcwfirst}[1]{\multicolumn{1}{@{}>{\columncolor{wcwrow}[0pt][\tabcolsep]}l}{#1}}
\newcommand{\wcwlast}[1]{\multicolumn{1}{>{\columncolor{wcwrow}[\tabcolsep][0pt]}c@{}}{#1}}
\newcommand{\rev}[1]{#1} 
\title{Do Not Cross the Boundary: Within-Class Whitening for Test-Time Adaptation}
\author{%
Mansoo Jung$^{1}$\quad\ Youngwook Kim$^{2*}$\quad\ Jungwoo Lee$^{1,3*}$\\
{\normalfont $^{1}$Seoul National University}\\
{\normalfont $^{2}$Kookmin University}\\
{\normalfont $^{3}$HodooAI Labs}\\
{\normalfont\texttt{tlwh1179@snu.ac.kr, youngwook@kookmin.ac.kr, junglee@snu.ac.kr}}
}
\newcommand{\Sw}{\Sigma_{\mathrm{within}}}
\newcommand{\Sm}{\Sigma_{\mathrm{mean}}}
\newcommand{\St}{\Sigma_{\mathrm{total}}}
\newcommand{\hSw}{\widehat{\Sigma}_{\mathrm{within}}}

\newcommand{\tr}{\operatorname{tr}}
\newcommand{\Cov}{\operatorname{Cov}}
\newcommand{\E}{\mathbb{E}}
\newcommand{\R}{\mathbb{R}}
\newcommand{\Ec}{\E_{c\sim\pi}}
\newcommand{\Covc}{\Cov_{c\sim\pi}}
\newcommand{\wcw}{\textsc{WCW}}
\newtheorem{proposition}{Proposition}

\begin{document}
\maketitle
\lhead{Preprint. Accepted as a conference paper at ICLR 2027.} 
{\let\thefootnote\relax\footnotetext{$^{*}$Corresponding authors.}}

\begin{abstract}
Test-time adaptation (TTA) recalibrates a deployed model under domain shift using only unlabeled test data, and recent methods have substantially improved the robustness of such models.
However, most existing TTA methods adjust only class-agnostic statistics and overlook the distortion of the feature distribution within each class.
Concretely, domain shift elongates the covariance of each class, but existing TTA methods leave it elongated even after adaptation, \rev{which can cause} some samples to cross the decision boundary and thus remain misclassified.
To mitigate this, we propose Within-Class Whitening (WCW), a plug-in method that whitens the penultimate features with the class-averaged within-class covariance, without backpropagation or pre-computed source statistics.
We analyze the family of affine feature transformations\rev{, design WCW to make the class-averaged within-class covariance isotropic, and verify that it decreases the probability of crossing the decision boundary, both in its theoretical upper bound and in measurement.}
We also identify that restricting the whitening scope to the within-class component avoids the implicit injection of a uniform class prior caused by the rearrangement of the class means.
Extensive experiments on various datasets, backbones, and adaptation scenarios show that WCW consistently improves representative parameter-updating TTA methods, outperforms existing TTA plug-ins in most cases, and substantially stabilizes the adaptation procedure.
The source code is publicly available at \href{https://github.com/delta6189/Within-Class-Whitening-for-Test-Time-Adaptation}{\textcolor{magenta}{this URL}}.
\end{abstract}

\section{Introduction}
Deep neural networks (DNNs) have recently made significant progress, but deployed DNN models often suffer performance degradation due to the discrepancy between the source and target domains, known as domain shift~\citep{DBLP:conf/iclr/HendrycksD19,DBLP:conf/iccv/HendrycksBMKWDD21}.
Therefore, this discrepancy has become a central challenge in machine learning, motivating extensive research on adaptation frameworks such as unsupervised domain adaptation~\citep{DBLP:conf/aaai/SunFS16,LiWSHL18AdaBN,RoySSBSR19DWT} and test-time training~\citep{DBLP:conf/icml/SunWLMEH20,GandelsmanSCE22TTTMAE}.
More recently, test-time adaptation (TTA) has emerged as a compelling alternative, since it adapts a model with unlabeled test data alone~\citep{DBLP:conf/iclr/WangSLOD21,DBLP:conf/iclr/0004JLPSHY24,DBLP:journals/ict-express/JungJKL25}.

Several TTA methods address domain shift by adjusting the feature statistics~\citep{MirzaSLKPB23ActMAD,MaKZM26PEA, DBLP:conf/icml/YouLH25,murphy2026neo}.
These approaches rest on the assumption that restoring the statistics of the feature distribution to those of the source would substantially compensate for the performance degradation~\citep{DBLP:conf/nips/SchneiderRE0BB20}.
However, most of these methods deal only with class-agnostic statistics, such as the global mean and the total covariance, and pay little attention to the distortion of the distribution within each class.
In practice, domain shift not only disturbs the whole distribution of the features but also deforms their scatter within each class.

\begin{figure}[!t]
\centering
\captionsetup[subfigure]{skip=0pt}
\begin{subfigure}[t]{0.24\linewidth}\centering
\includegraphics[width=\linewidth]{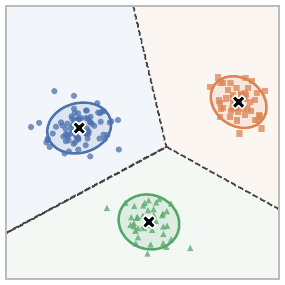}
\caption{Source domain}
\label{fig:schematic-a}
\end{subfigure}\hfill
\begin{subfigure}[t]{0.24\linewidth}\centering
\includegraphics[width=\linewidth]{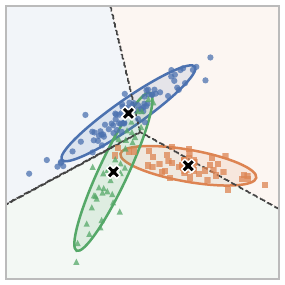}
\caption{Target domain}
\label{fig:schematic-b}
\end{subfigure}\hfill
\begin{subfigure}[t]{0.24\linewidth}\centering
\includegraphics[width=\linewidth]{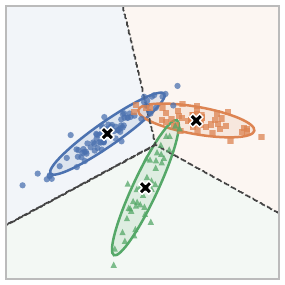}
\caption{Existing TTA}
\label{fig:schematic-c}
\end{subfigure}\hfill
\begin{subfigure}[t]{0.24\linewidth}\centering
\includegraphics[width=\linewidth]{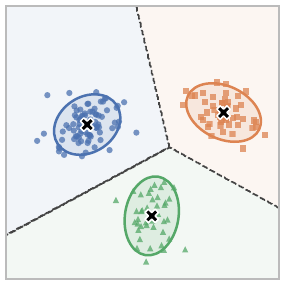}
\caption{WCW (Ours)}
\label{fig:schematic-d}
\end{subfigure}
\caption{\textbf{Two-dimensional schematic of feature variation.} Each color and marker shape denotes a class, ellipses outline the scatter of each class, crosses mark the class means, and dashed lines represent the decision boundaries.}
\label{fig:schematic}
\end{figure}

Figures~\ref{fig:schematic-a} and \ref{fig:schematic-b} illustrate the distortion.
On the source domain (Figure~\ref{fig:schematic-a}), the features of each class scatter about their own mean, and the class means are well separated from one another.
The scatter of each class remains moderate, and its features lie far from the decision boundaries.
Under domain shift (Figure~\ref{fig:schematic-b}), the class means are displaced from their source positions, and the scatter within each class is distorted into an elongated shape.
As the scatter is stretched along certain directions, a portion of it can cross a decision boundary, causing the corresponding features to be misclassified.

\begin{figure}[!t]
\centering
\includegraphics[width=\linewidth]{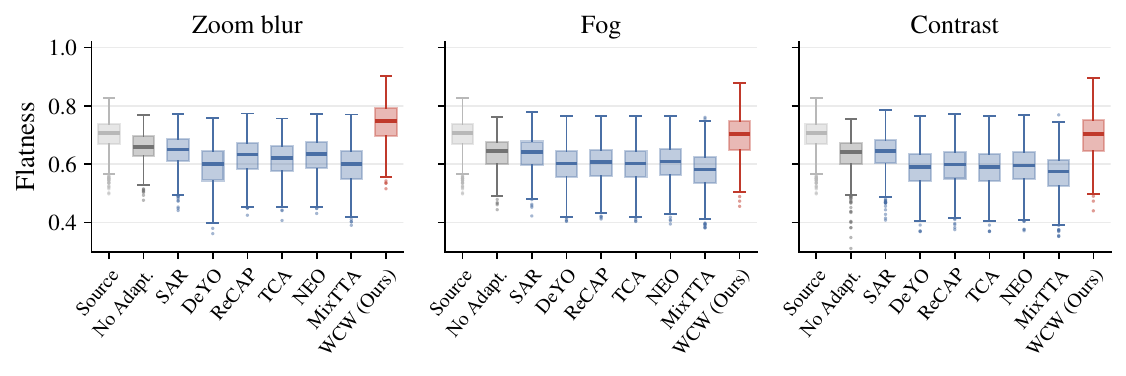}
\caption{\textbf{Spectral flatness of the covariance of each class under adaptation (ViT-B/16, ImageNet-C).}
Each box shows the distribution over the 1,000 classes, with the median and the quartiles marked and the whiskers extending to 1.5 times the interquartile range.
The results for the other corruptions are reported in Appendix~\ref{app:flatness}.}
\label{fig:intro}
\end{figure}

To examine how existing TTA methods treat this distortion, we measure the spectral flatness~\citep{gray1974flatness} of the covariance of each class during adaptation.
The flatness is defined as the ratio of the geometric mean of the eigenvalues to their arithmetic mean and equals one when the covariance is isotropic.
Under domain shift, the flatness of most classes falls below its value on the source domain, as Figure~\ref{fig:intro} shows.
Across six adaptation methods---SAR~\citep{DBLP:conf/iclr/Niu00WCZT23}, DeYO~\citep{DBLP:conf/iclr/0004JLPSHY24}, ReCAP~\citep{DBLP:conf/icml/HuHLTD25}, TCA~\citep{DBLP:conf/icml/YouLH25}, NEO~\citep{murphy2026neo}, and MixTTA~\citep{jung2026mixtta}, where the last three are plug-ins applied on top of DeYO---the flatness of most classes stays below the source level even after adaptation, and the covariance of each class remains far from isotropic.
These measurements suggest that existing TTA methods leave the distortion of the within-class covariance largely unaddressed.

Motivated by this observation, we propose Within-Class Whitening (\wcw), a feature-transformation-based approach that modifies the within-class covariance directly.
It whitens the penultimate features based on the within-class covariance, so that the distorted scatter becomes closer to isotropic and fewer samples spill into the decision regions of adjacent classes.
Figures~\ref{fig:schematic-c} and \ref{fig:schematic-d} contrast existing adaptation with the proposed method.
After adaptation with existing TTA methods (Figure~\ref{fig:schematic-c}), the class means have moved back close to their source positions, but the scatter within each class remains distorted, so a portion of the features still crosses a decision boundary.
With \wcw\ (Figure~\ref{fig:schematic-d}), the scatter of each class becomes nearly isotropic and the features lie on their own side of the boundaries.
As Figure~\ref{fig:intro} shows, \wcw\ raises the flatness above its value under any of the existing TTA methods.

Our analysis further shows that restricting the whitening to the within-class covariance avoids interfering with the arrangement of the class means.
Since this arrangement is coupled with the predicted class distribution, excluding the class-mean covariance prevents the whitening from distorting the class prior.
Notably, \wcw\ requires neither backpropagation nor any offline pass over source data and can be integrated with existing parameter-updating TTA methods in a fully online manner.
Our experiments show that this simple whitening strategy suffices to obtain consistent accuracy gains across the evaluated settings and stabilizes adaptation in scenarios where it is often fragile.


\section{Related work}

\paragraph{Test-time adaptation via model update.}
TTA improves the robustness of a deployed model to domain shift using only unlabeled test data. 
Early TTA methods mostly update the affine parameters of normalization layers to control the first- and second-order moments of intermediate features. 
For instance, Tent~\citep{DBLP:conf/iclr/WangSLOD21} updates normalization parameters by minimizing the prediction entropy, and later methods keep this update rule while augmenting it with complementary components: EATA~\citep{DBLP:conf/icml/NiuW0CZZT22} filters individual samples by their entropy and proposes an anti-forgetting regularizer, SAR~\citep{DBLP:conf/iclr/Niu00WCZT23} rejects high-gradient samples and flattens the loss surface, DeYO~\citep{DBLP:conf/iclr/0004JLPSHY24} introduces another filtering criterion to detect spurious correlations, ReCAP~\citep{DBLP:conf/icml/HuHLTD25} employs a region confidence proxy, and COME~\citep{ZhangBKZZ25COME} treats the prediction as a Dirichlet opinion with an explicit uncertainty mass to mitigate overconfidence.
In parallel, another line of work replaces or complements entropy minimization with self-supervised learning.
This line includes pseudo-label self-training~\citep{WangZYZL23TSD}, contrastive learning~\citep{ChenWDE22AdaContrast}, temporal ensembling~\citep{WangFVD22CoTTA,DoblerMY23RMT}, and transformation invariance~\citep{ZhangLF22MEMO,NguyenNLT23TIPI}.
Regardless of the adaptation objective, these methods depend on updating the model parameters.
In contrast, \wcw\ transforms the features directly and requires no model update, so it operates without backpropagation, even on a frozen model.

\paragraph{Domain adaptation via feature statistics.}
Domain shift can also be addressed by adjusting the feature statistics themselves.
AdaBN~\citep{LiWSHL18AdaBN} replaces the statistics of batch normalization with those of the target domain.
CORAL~\citep{DBLP:conf/aaai/SunFS16} matches second-order statistics across domains.
DWT~\citep{RoySSBSR19DWT} replaces batch normalization with whitening layers that decorrelate the intermediate features of each domain with its own batch covariance.
Several TTA methods bring this strategy to test time by aligning the statistics of the target features with those of the source.
TTAC~\citep{DBLP:conf/nips/SuXJ22} models the target features as class-wise Gaussians and aligns them with source anchors.
CAFA~\citep{JungLKSBC23CAFA} aligns target features with class-conditional source Gaussians through a Mahalanobis objective.
ActMAD~\citep{MirzaSLKPB23ActMAD} aligns the mean and variance of intermediate activations across multiple layers to those of the training set.
FOA~\citep{NiuMCWZ24FOA} learns an input prompt with a derivative-free evolution strategy whose fitness function employs the prediction entropy and the discrepancy between target and source activation statistics.
PEA~\citep{MaKZM26PEA} characterizes domain shift as a translation, scaling, and rotation of the embeddings and progressively realigns every block with the source statistics through a whitening-and-coloring transformation.
However, most of the methods above rely on information from the source domain, whether its data or its pre-computed statistics, which is often unavailable in practical deployments.

\paragraph{Source-free adjustment of feature statistics.}
To overcome the dependence on information from the source domain, several approaches exploit the test stream alone.
T3A~\citep{IwasawaM21T3A} replaces the linear classifier with class prototypes of pseudo-labeled test features without backpropagation.
TCA~\citep{DBLP:conf/icml/YouLH25} uses high-certainty test samples as a surrogate source and fits a linear map that aligns the feature covariance with that of these samples, and NEO~\citep{murphy2026neo} re-centers the features with a running mean.
ADAPT~\citep{ZhangKCKLH25ADAPT} and DOTA~\citep{HanYWLXSZ25DOTA} target vision-language models and complement their zero-shot classifiers with a Gaussian discriminant function.
Motivated by neural collapse~\citep{PapyanHD20NC}, in which the class means align with the classifier weights, NCTTA~\citep{chen2026neural} extends this alignment to individual samples and adapts the model so that each test feature moves toward the classifier weights of its likely classes.
MixTTA~\citep{jung2026mixtta} augments normalization layers with a low-rank cross-channel mixing branch, which makes the inter-channel correlation adaptable.
Likewise, \wcw\ adjusts the feature statistics to improve model robustness without any information about the source, focusing on the within-class covariance.

\section{Preliminaries}
\label{sec:prelim}

\subsection{Total covariance decomposition by class conditioning}
\label{sec:decomposition}
For a penultimate-layer feature $z\in\R^D$ with class label $y\in\{1,\ldots,C\}$, the law of total covariance~\citep{CasellaBerger02} decomposes the covariance of $z$ into the expectation of the conditional covariance and the covariance of the conditional mean:
\begin{equation}
 \Cov(z)=\Ec\big[\Cov(z\mid y=c)\big]+\Covc\big(\E[z\mid y=c]\big),
 \label{eq:class-conditioned}
\end{equation}
where the outer expectation and covariance are taken over the class label $y$, which follows the class prior $\pi$ with $\pi_c=\Pr(y=c)$.
In Eq.~\eqref{eq:class-conditioned}, the first term on the right-hand side is the class-averaged scatter of features about their own class mean, and the second is the scatter of the class means about the global mean.
Accordingly, Eq.~\eqref{eq:class-conditioned} can be rewritten as
\begin{equation}
 \St=\Sw+\Sm,
 \label{eq:components}
\end{equation}
where $\St$ is the total covariance of $z$, $\Sw$ is its class-averaged within-class covariance, and $\Sm$ is its class-mean covariance.
This identity shows that the feature covariance can be exactly decomposed by conditioning on the class, and the total covariance alone does not reveal whether a deviation from the source stems from the arrangement of the class means or from the scatter within a class.

\subsection{Affine transformation of the penultimate feature}
\label{sec:reparam}
In this paper, we focus on affine transformations of the penultimate feature of the form
\begin{equation}
 z'=T(z-m),\qquad T\in\R^{D\times D}\ \text{invertible},\quad m\in\R^D,
 \label{eq:affine}
\end{equation}
whose output is fed to the fixed linear head.
We restrict our attention to this family for two reasons.
First, the family can realize any adjustment of the first- and second-order moments of the features.
Specifically, a translation by $m$ can impose any target mean and an invertible linear map $T$ can carry any covariance to any other.
Second, the family contains the feature transformations of recent statistics-adjusting methods: NEO~\citep{murphy2026neo} is a pure translation by the running mean, and TCA~\citep{DBLP:conf/icml/YouLH25} transforms the feature covariance toward that of high-certainty test samples and shifts the mean accordingly.
The activation shifting of FOA~\citep{NiuMCWZ24FOA}, which translates the class token toward the source mean, also belongs to the family.
Hence, the analysis in Section~\ref{sec:method} holds for each of these transformations under its own choice of $T$ and $m$.

\section{Within-class whitening}
\label{sec:method}
\subsection{Mitigation of boundary crossing through within-class whitening}
\label{sec:headview}
Suppose that two classes $i$ and $j$ are separated by a decision boundary.
Under domain shift, the covariance of each class is elongated, so a portion of the features can spill across the boundary and be misclassified.
The following proposition bounds the probability of crossing the decision boundary.

\begin{proposition}
\label{prop:spread}
Let $n_{ij}$ denote the unit normal of the decision boundary between classes $i$ and $j$, $d_{ij}$ the distance from the mean of class $i$ to the decision boundary, and $\sigma_{ij}^2$ the variance of class $i$ along $n_{ij}$.
If the mean of class $i$ lies on its own side of the boundary, a feature of class $i$ crosses the boundary with probability at most $\sigma_{ij}^2/(\sigma_{ij}^2+d_{ij}^2)$.
\end{proposition}
Since its proof in Appendix~\ref{app:proof-spread} relies only on Cantelli's inequality, the bound holds for any feature distribution with finite variance.
To reduce this bound for every pair of classes, $d_{ij}$ should be increased and $\sigma_{ij}^2$ should be reduced.
As Figure~\ref{fig:intro} shows, domain shift stretches the covariance of each class along certain directions, and existing TTA methods leave it distorted.
Since the stretched covariance raises $\sigma_{ij}^2$ whenever $n_{ij}$ lies along one of these directions, we concentrate on controlling this variance, and the following proposition shows how the affine transformation in Eq.~\eqref{eq:affine} rescales it.

\begin{proposition}
\label{prop:width}
For a unit direction $n$, let $\sigma_y^2(n)$ denote the variance of the transformed features of class $y$ along $n$, so that $\sigma^2_{ij}=\sigma^2_i(n_{ij})$. Then, the class-averaged variance along the direction $n$ is
\begin{equation}
 \E_{y\sim\pi}\!\left[\sigma_y^2(n)\right]=n^\top T\Sw T^\top n,
 \label{eq:margin-variance}
\end{equation}
and it equals one in every direction when $T\Sw T^\top=I$\rev{, where $I$ denotes the identity matrix}.
\end{proposition}
Its proof is in Appendix~\ref{app:proof-width}.
As Eq.~\eqref{eq:margin-variance} describes, a transformation with $T\Sw T^\top=I$ \rev{removes the anisotropy of the pooled within-class covariance, which in turn mitigates the anisotropy of individual class covariances (Figure~\ref{fig:intro}) and suppresses the inflation of $\sigma_{ij}^2$.}
However, this condition does not yield a unique solution: it holds for $T=Q\Sw^{-1/2}$ with any orthogonal $Q$.
The following proposition resolves this degree of freedom.
\begin{proposition}
\label{prop:zca}
Let $\mu_c$ denote the feature mean of class $c$ and $u=z-\mu_c$ the within-class residual. Among the transformations with $T\Sw T^\top=I$, $T^*=\Sw^{-1/2}$ is the unique one that minimizes $\E\big[\|Tu-u\|^2\big]$.
\end{proposition}
The proposition follows from \citet{KessyLS18} and is proved in Appendix~\ref{app:proof-zca}.
Combining the above propositions, we conclude that, among the operators that make the class-averaged within-class covariance of the transformed feature $z'$ insensitive to the distortion of $\Sw$ under domain shift, the within-class whitening transformation $T^*=\Sw^{-1/2}$ is the unique one that minimizes the displacement of the within-class residual.
\rev{A more detailed analysis that includes the margin $d_{ij}$ is given in Appendix~\ref{app:self-duality}.}

\subsection{Whitening the total covariance distorts the class prior}
\label{sec:total}
Restricting the whitening scope to $\Sw$ has a further advantage: whitening the total covariance implicitly interferes with the class prior $\pi$, whereas within-class whitening does not.
To see how the prior is affected, we consider the transformation $T_\alpha=(\Sw+\alpha\Sm)^{-1/2}$ with $\alpha\ge0$, which is equivalent to within-class whitening at $\alpha=0$ and total whitening at $\alpha=1$.
The following proposition reveals the resulting impact on the class prior.
\begin{proposition}
\label{prop:total}
Let $\mu$ denote the global feature mean. Then,
\begin{equation}
 \big\|T_\alpha(\mu_c-\mu)\big\|^2<\frac{1}{\alpha\,\pi_c}.
 \label{eq:total-factor}
\end{equation}
\end{proposition}
Its proof is in Appendix~\ref{app:proof-total}.
\rev{For a transformed feature $z'=T_\alpha(z-\mu)$, the head prefers class $i$ over class $j$ when $(w_i-w_j)^\top z'+b_i-b_j>0$, where $w_i$ and $b_i$ denote the weight vector and the bias of the head for class $i$.
Averaging this quantity over the features of class $i$ gives
\begin{equation}
 (w_i-w_j)^\top T_\alpha(\mu_i-\mu)+(b_i-b_j).
\end{equation}
For any weights, the Cauchy--Schwarz inequality and Proposition~\ref{prop:total} yield
\begin{equation}
 \big|(w_i-w_j)^\top T_\alpha(\mu_i-\mu)\big|\le\|w_i-w_j\|\,\big\|T_\alpha(\mu_i-\mu)\big\|<\frac{\|w_i-w_j\|}{\sqrt{\alpha\,\pi_i}},
\end{equation}
so the magnitude of the first term of class $i$ is bounded above by $\|w_i-w_j\|/\sqrt{\alpha\pi_i}$ whatever the weights are.
As $\alpha$ grows, the bound tightens and the first term diminishes, so the averaged decision falls back on the biases, and this upper bound is smallest for frequent classes.}
Consequently, samples of frequent classes are more likely to be misclassified as rare classes; frequent classes are thus predicted less often than they occur, and rare classes more often.
This flattens the distribution of predicted classes toward uniform, which amounts to an implicit injection of a uniform class prior.
By contrast, whitening only the within-class covariance ($\alpha=0$) is not subject to this bound and does not incur the uniform-prior injection of total whitening.

\begin{figure}[!t]
\centering
\includegraphics[width=\linewidth]{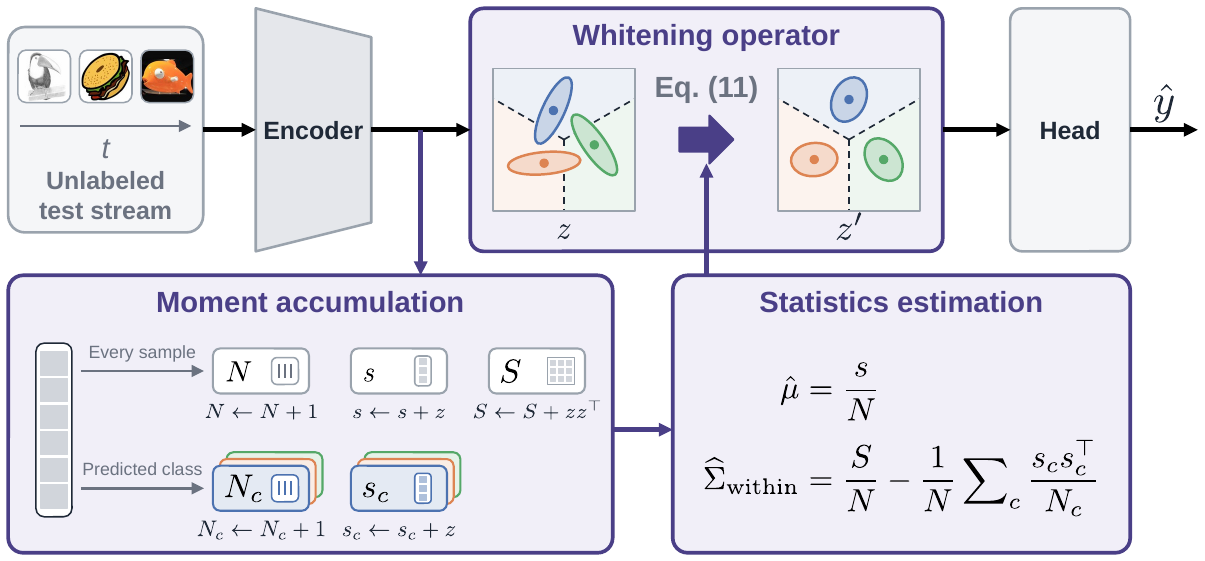}
\caption{\textbf{Overview of \wcw.} \wcw\ accumulates the global and class-wise counts and moment sums of the features of each test batch, estimates the global mean $\hat\mu$ and the class-averaged within-class covariance $\hSw$ from them, and transforms the penultimate feature.}
\label{fig:method}
\end{figure}

\subsection{Online estimation of the whitening operator}
\label{sec:operator}
As the analysis above suggests, $T^*=\Sw^{-1/2}$ is the natural choice in the affine family of Eq.~\eqref{eq:affine} to make the within-class covariance isotropic while suppressing the interference with the class prior.
Building on $T^*$, we propose \wcw, whose overall procedure is shown in Figure~\ref{fig:method}.
Specifically, \wcw\ accumulates the count and the first two moment sums of the arriving features.
Every feature $z$ of the batch updates the global count $N$ and the moment sums $s$, $S$ as
\begin{equation}
 N \leftarrow N+1, \quad s \leftarrow s+z, \quad S \leftarrow S+zz^{\top},
 \label{eq:update-global}
\end{equation}
and, for its predicted class $c=\hat y$ only, the class-wise count $N_c$ and moment sum $s_c$ as
\begin{equation}
 N_c \leftarrow N_c+1, \quad s_c \leftarrow s_c+z.
 \label{eq:update-class}
\end{equation}
The global mean and the class-averaged within-class covariance then follow in closed form as
\begin{equation}
 \hat{\mu}=\frac{s}{N}, \qquad \hSw=\frac{S}{N}-\frac{1}{N}\sum_{c:N_c>0}\frac{s_cs_c^\top}{N_c},
 \label{eq:estimator}
\end{equation}
which are derived in Appendix~\ref{app:algebra}.
Given these estimates, we define the within-class whitening operator $\hat{T}$ and transform the feature $z$ to $z'$:
\begin{equation}
 \hat{T}:=(\hSw + \varepsilon I)^{-1/2}, \qquad z' = \gamma\,\hat{T}(z-\hat{\mu}),
 \label{eq:operator}
\end{equation}
where $\gamma$ is a coefficient that restores the scale of the feature norm and $\varepsilon>0$ is a small constant that regularizes the inverse square root.
The linear map $\hat{T}$ estimates $T^*$ and whitens the within-class covariance of the features, while the translation by $\hat{\mu}$ corresponds to the re-centering strategy proposed by NEO~\citep{murphy2026neo}.
Since $\hat{T}$ is built from the estimated within-class covariance alone, it requires neither source feature statistics nor target labels.

\section{Experiments}
\subsection{Experimental protocol}
\label{sec:protocol}
\paragraph{Backbones, datasets, and baselines.}
We employ ViT-B/16~\citep{DBLP:conf/iclr/DosovitskiyB0WZ21} and ResNet-50~\citep{DBLP:conf/cvpr/HeZRS16} with group normalization~\citep{DBLP:conf/eccv/WuH18} as backbones.
We evaluate on ImageNet-C~\citep{DBLP:conf/iclr/HendrycksD19} at severity level 5, which applies 15 types of corruption to the validation images of ImageNet~\citep{RussakovskyDSKS15ImageNet}, as well as on ImageNet-R~\citep{DBLP:conf/iccv/HendrycksBMKWDD21} and ImageNet-Sketch~\citep{DBLP:conf/nips/WangGLX19}, whose renditions and sketches impose broader domain shifts.
We adapt the model with three parameter-updating TTA methods, SAR~\citep{DBLP:conf/iclr/Niu00WCZT23}, DeYO~\citep{DBLP:conf/iclr/0004JLPSHY24}, and ReCAP~\citep{DBLP:conf/icml/HuHLTD25}, and combine each with three plug-ins, TCA~\citep{DBLP:conf/icml/YouLH25}, NEO~\citep{murphy2026neo}, and MixTTA~\citep{jung2026mixtta}. 
\rev{Except for ReCAP, which itself estimates the feature variance from a small set of source samples, none of these methods requires any information about the source domain.}
We also report results for the frozen backbone with \wcw\ and with each plug-in except MixTTA, which requires parameter updates.
\paragraph{Scenarios and evaluation.}
On ImageNet-C, we follow the mild and three wild scenarios of \citet{DBLP:conf/iclr/Niu00WCZT23}: an input stream with temporally correlated labels (imbalanced label shifts), adaptation on a single sample at a time (batch size 1), and a stream that mixes all 15 corruptions (mixed shifts).
ImageNet-R and ImageNet-Sketch are evaluated in the mild scenario.
All results are averaged over three seeds, with the standard deviation across seeds as a subscript.
Further implementation details, including the hyperparameters of all employed methods, are reported in Appendix~\ref{app:protocol}.

\label{sec:experiments}
\begin{table}[!t]
\centering
\caption{\rev{Top-1 accuracy (\%) on ResNet-50 GN and ViT-B/16.} \textbf{Bold} values denote the top-performing results within each block. Since MixTTA requires parameter updates, the Source+MixTTA row is left blank.}
\label{tab:main-rn}
\resizebox{\textwidth}{!}{
\setlength{\tabcolsep}{3.5pt}%
\begin{tabular}{@{}lcccccccccccc@{}}
\toprule
\multirow{3}{*}[-\cmidruleht]{Method} & \multicolumn{6}{c}{ResNet-50 GN} & \multicolumn{6}{c}{ViT-B/16} \\
\cmidrule(lr){2-7}\cmidrule(l){8-13}
 & \multicolumn{4}{c}{ImageNet-C} & \multirow{2}{*}[-0.5\cmidruleht]{IN-R} & \multirow{2}{*}[-0.5\cmidruleht]{IN-Sketch} & \multicolumn{4}{c}{ImageNet-C} & \multirow{2}{*}[-0.5\cmidruleht]{IN-R} & \multirow{2}{*}[-0.5\cmidruleht]{IN-Sketch} \\
\cmidrule(lr){2-5}\cmidrule(lr){8-11}
 & Mild & Label shifts & Batch size 1 & Mixed shifts &  &  & Mild & Label shifts & Batch size 1 & Mixed shifts &  &  \\
\midrule
Source & $31.4_{\pm 0.0}$ & $31.4_{\pm 0.0}$ & $31.4_{\pm 0.0}$ & $31.4_{\pm 0.0}$ & $40.8_{\pm 0.0}$ & $29.2_{\pm 0.0}$ & $31.6_{\pm 0.0}$ & $31.6_{\pm 0.0}$ & $31.6_{\pm 0.0}$ & $31.6_{\pm 0.0}$ & $43.2_{\pm 0.0}$ & $18.2_{\pm 0.0}$ \\
+TCA & $32.5_{\pm 0.0}$ & $32.8_{\pm 0.0}$ & $32.5_{\pm 0.0}$ & $33.7_{\pm 0.0}$ & $\mathbf{42.5}_{\pm 0.0}$ & $30.2_{\pm 0.0}$ & $32.1_{\pm 0.0}$ & $32.4_{\pm 0.0}$ & $32.1_{\pm 0.0}$ & $32.5_{\pm 0.0}$ & $45.4_{\pm 0.0}$ & $18.9_{\pm 0.0}$ \\
+NEO & $34.3_{\pm 0.0}$ & $34.2_{\pm 0.0}$ & $34.3_{\pm 0.0}$ & $32.1_{\pm 0.0}$ & \rev{$41.9_{\pm 0.0}$} & \rev{$30.4_{\pm 0.0}$} & $35.0_{\pm 0.0}$ & $34.8_{\pm 0.0}$ & $35.0_{\pm 0.0}$ & $33.5_{\pm 0.0}$ & $45.1_{\pm 0.0}$ & $20.8_{\pm 0.0}$ \\
+MixTTA & \textemdash & \textemdash & \textemdash & \textemdash & \textemdash & \textemdash & \textemdash & \textemdash & \textemdash & \textemdash & \textemdash & \textemdash \\
\rowcolor{wcwrow} \wcwfirst{+WCW} & $\mathbf{36.4}_{\pm 0.0}$ & $\mathbf{36.9}_{\pm 0.0}$ & $\mathbf{36.4}_{\pm 0.0}$ & $\mathbf{34.9}_{\pm 0.0}$ & $42.1_{\pm 0.1}$ & $\mathbf{32.4}_{\pm 0.0}$ & $\mathbf{37.1}_{\pm 0.0}$ & $\mathbf{37.4}_{\pm 0.1}$ & $\mathbf{37.1}_{\pm 0.0}$ & $\mathbf{35.7}_{\pm 0.0}$ & $\mathbf{46.8}_{\pm 0.0}$ & \wcwlast{$\mathbf{22.7}_{\pm 0.0}$} \\
\midrule
SAR & $36.7_{\pm 1.3}$ & $36.0_{\pm 1.2}$ & $36.0_{\pm 0.0}$ & $38.5_{\pm 0.1}$ & $41.6_{\pm 0.0}$ & $30.5_{\pm 0.1}$ & $56.8_{\pm 0.2}$ & $59.0_{\pm 0.5}$ & $57.8_{\pm 0.2}$ & $57.7_{\pm 0.0}$ & $47.4_{\pm 0.4}$ & $25.2_{\pm 0.6}$ \\
+TCA & $38.5_{\pm 0.1}$ & $38.5_{\pm 1.2}$ & $37.2_{\pm 0.0}$ & $39.6_{\pm 0.1}$ & $43.2_{\pm 0.0}$ & $31.6_{\pm 0.1}$ & $57.0_{\pm 0.1}$ & $59.9_{\pm 0.3}$ & $58.0_{\pm 0.2}$ & $58.1_{\pm 0.0}$ & $49.9_{\pm 0.6}$ & $29.2_{\pm 1.0}$ \\
+NEO & \rev{$42.0_{\pm 0.1}$} & \rev{$44.7_{\pm 0.1}$} & \rev{$40.1_{\pm 0.0}$} & $39.6_{\pm 0.0}$ & \rev{$43.0_{\pm 0.0}$} & \rev{$33.0_{\pm 0.0}$} & \rev{$58.8_{\pm 0.0}$} & \rev{$61.4_{\pm 0.0}$} & \rev{$59.3_{\pm 0.1}$} & \rev{$58.1_{\pm 0.0}$} & \rev{$53.6_{\pm 0.1}$} & \rev{$38.4_{\pm 0.1}$} \\
+MixTTA & $37.5_{\pm 1.3}$ & $37.5_{\pm 1.6}$ & $36.7_{\pm 0.3}$ & $38.3_{\pm 0.0}$ & $41.7_{\pm 0.0}$ & $31.5_{\pm 0.2}$ & $57.2_{\pm 0.2}$ & $60.8_{\pm 0.2}$ & $57.9_{\pm 0.2}$ & $58.9_{\pm 0.1}$ & $49.6_{\pm 0.3}$ & $35.6_{\pm 0.1}$ \\
\rowcolor{wcwrow} \wcwfirst{+WCW} & $\mathbf{46.7}_{\pm 0.0}$ & $\mathbf{49.7}_{\pm 0.1}$ & $\mathbf{45.5}_{\pm 0.0}$ & $\mathbf{42.3}_{\pm 0.0}$ & $\mathbf{44.0}_{\pm 0.1}$ & $\mathbf{36.4}_{\pm 0.1}$ & $\mathbf{60.7}_{\pm 0.0}$ & $\mathbf{63.4}_{\pm 0.0}$ & $\mathbf{61.1}_{\pm 0.1}$ & $\mathbf{59.5}_{\pm 0.0}$ & $\mathbf{55.8}_{\pm 0.1}$ & \wcwlast{$\mathbf{40.6}_{\pm 0.0}$} \\
\midrule
DeYO & $45.2_{\pm 0.3}$ & $41.3_{\pm 3.0}$ & $45.8_{\pm 1.7}$ & $36.6_{\pm 1.3}$ & $44.2_{\pm 0.1}$ & $34.5_{\pm 0.2}$ & $64.3_{\pm 0.3}$ & $64.8_{\pm 0.0}$ & $64.3_{\pm 0.2}$ & $59.6_{\pm 0.1}$ & $59.6_{\pm 0.1}$ & $43.3_{\pm 0.3}$ \\
+TCA & $45.8_{\pm 0.2}$ & $42.5_{\pm 2.3}$ & $45.5_{\pm 0.8}$ & $38.9_{\pm 1.4}$ & $45.8_{\pm 0.0}$ & $35.3_{\pm 0.2}$ & $64.5_{\pm 0.2}$ & $65.0_{\pm 0.1}$ & $64.5_{\pm 0.4}$ & $60.0_{\pm 0.1}$ & $61.3_{\pm 0.1}$ & $43.6_{\pm 0.3}$ \\
+NEO & \rev{$49.0_{\pm 0.0}$} & \rev{$50.5_{\pm 0.1}$} & \rev{$50.8_{\pm 0.0}$} & \rev{$41.5_{\pm 0.1}$} & \rev{$46.3_{\pm 0.1}$} & \rev{$37.7_{\pm 0.1}$} & \rev{$65.1_{\pm 0.0}$} & \rev{$65.1_{\pm 0.0}$} & $65.7_{\pm 0.0}$ & \rev{$60.1_{\pm 0.1}$} & \rev{$61.5_{\pm 0.0}$} & \rev{$45.0_{\pm 0.2}$} \\
+MixTTA & $44.4_{\pm 1.8}$ & $42.1_{\pm 2.7}$ & $45.8_{\pm 1.8}$ & $40.1_{\pm 1.3}$ & $44.8_{\pm 0.2}$ & $36.0_{\pm 0.5}$ & $65.6_{\pm 0.1}$ & $65.6_{\pm 0.1}$ & $66.2_{\pm 0.1}$ & $\mathbf{62.5}_{\pm 0.1}$ & $58.2_{\pm 0.3}$ & $43.7_{\pm 0.1}$ \\
\rowcolor{wcwrow} \wcwfirst{+WCW} & $\mathbf{51.6}_{\pm 0.0}$ & $\mathbf{52.7}_{\pm 0.0}$ & \rev{$\mathbf{52.1}_{\pm 0.1}$} & $\mathbf{45.2}_{\pm 0.1}$ & $\mathbf{47.8}_{\pm 0.1}$ & $\mathbf{39.3}_{\pm 0.1}$ & $\mathbf{66.0}_{\pm 0.0}$ & $\mathbf{66.3}_{\pm 0.0}$ & $\mathbf{66.4}_{\pm 0.0}$ & $62.0_{\pm 0.0}$ & $\mathbf{62.7}_{\pm 0.1}$ & \wcwlast{$\mathbf{47.0}_{\pm 0.1}$} \\
\midrule
ReCAP & $46.4_{\pm 0.6}$ & $42.6_{\pm 3.9}$ & $47.5_{\pm 2.5}$ & $42.1_{\pm 0.1}$ & $45.3_{\pm 0.1}$ & $36.0_{\pm 0.3}$ & $64.0_{\pm 0.1}$ & $64.7_{\pm 0.1}$ & $64.8_{\pm 1.0}$ & $60.0_{\pm 0.1}$ & $60.1_{\pm 0.1}$ & $43.3_{\pm 0.1}$ \\
+TCA & $47.0_{\pm 0.6}$ & $43.7_{\pm 3.8}$ & $49.3_{\pm 0.6}$ & $42.9_{\pm 0.1}$ & $46.7_{\pm 0.1}$ & $36.7_{\pm 0.2}$ & $64.1_{\pm 0.0}$ & $63.9_{\pm 1.5}$ & $65.6_{\pm 0.4}$ & $60.3_{\pm 0.1}$ & $61.5_{\pm 0.1}$ & $43.6_{\pm 0.1}$ \\
+NEO & \rev{$49.7_{\pm 0.1}$} & \rev{$50.8_{\pm 0.1}$} & \rev{$51.6_{\pm 0.0}$} & \rev{$43.1_{\pm 0.0}$} & \rev{$46.9_{\pm 0.2}$} & \rev{$38.1_{\pm 0.0}$} & \rev{$64.6_{\pm 0.0}$} & $64.9_{\pm 0.1}$ & \rev{$66.3_{\pm 0.0}$} & \rev{$60.2_{\pm 0.0}$} & \rev{$61.0_{\pm 0.0}$} & \rev{$44.5_{\pm 0.1}$} \\
+MixTTA & $48.0_{\pm 0.1}$ & $43.5_{\pm 2.3}$ & $47.3_{\pm 2.2}$ & $43.2_{\pm 0.2}$ & $45.8_{\pm 0.1}$ & $36.8_{\pm 0.5}$ & $64.9_{\pm 0.1}$ & $65.7_{\pm 0.1}$ & $66.8_{\pm 0.1}$ & $\mathbf{62.4}_{\pm 0.1}$ & $58.2_{\pm 0.5}$ & $42.9_{\pm 0.0}$ \\
\rowcolor{wcwrow} \wcwfirst{+WCW} & $\mathbf{51.8}_{\pm 0.0}$ & $\mathbf{52.5}_{\pm 0.1}$ & \rev{$\mathbf{52.3}_{\pm 0.0}$} & $\mathbf{45.4}_{\pm 0.1}$ & $\mathbf{48.0}_{\pm 0.1}$ & $\mathbf{39.5}_{\pm 0.1}$ & $\mathbf{65.3}_{\pm 0.0}$ & $\mathbf{66.0}_{\pm 0.1}$ & $\mathbf{66.9}_{\pm 0.0}$ & $61.8_{\pm 0.0}$ & $\mathbf{61.8}_{\pm 0.1}$ & \wcwlast{$\mathbf{46.1}_{\pm 0.0}$} \\
\bottomrule
\end{tabular}
}
\end{table}

\subsection{Main results}
\label{sec:comparison}
Table~\ref{tab:main-rn} presents the main results on ResNet-50 GN \rev{and ViT-B/16}.
\wcw\ improves all parameter-updating methods regardless of the \rev{backbone,} adaptation scenario\rev{,} or dataset, and records the highest accuracy among the plug-ins in most cases.
\rev{On ResNet-50 GN, the} largest gains are 13.7 points for SAR under label shifts on ImageNet-C, 3.6 points for DeYO on ImageNet-R, and 5.9 points for SAR on ImageNet-Sketch.
\rev{On ViT-B/16, the largest gain on each dataset occurs on SAR: 4.4 points under label shifts on ImageNet-C, 8.4 points on ImageNet-R, and 15.4 points on ImageNet-Sketch.}
\wcw\ also remains effective in the backpropagation-free setting: on the frozen backbone, it improves the mild-scenario accuracy from 31.4\% to 36.4\% \rev{on ResNet-50 GN and from 31.6\% to 37.1\% on ViT-B/16}, exceeding the gains of TCA and NEO.
Beyond the consistent gain, \wcw\ substantially stabilizes the adaptation procedure: \rev{on ResNet-50 GN,} the base methods show standard deviations of up to 3.9 points under label shifts and 2.5 points under batch size 1, whereas those of \wcw\ never exceed 0.1 points in any setting.
This stabilization is particularly pronounced for DeYO under mixed shifts, where the standard deviation of DeYO and its combinations with \rev{TCA and MixTTA} ranges from 1.3 to 1.4 points, whereas \wcw\ lowers it to only 0.1 points.
\rev{On ViT-B/16, the standard deviation reaches 1.0 point for the base methods, whereas it never exceeds 0.1 points with \wcw.}
Appendices~\rev{\ref{app:self-duality}, \ref{app:continual}, \ref{app:domainnet},} \ref{app:cost}, \ref{app:gt-label}, and~\ref{app:detailed} report \rev{the results on CLIP~\citep{DBLP:conf/icml/RadfordKHRGASAM21}, the results under continual adaptation, the results on DomainNet-126~\citep{PengBXHSW19DomainNet,SaitoKSDS19MME},} the computational overhead, the effect of pseudo-label contamination, and the per-corruption accuracy, respectively.

\begin{table}[!t]
\centering
\caption{\label{tab:affine-ablation}Ablation of the affine map.}
\begin{tabular}{@{}lcccccc@{}}
\toprule
 & \multirow{2}{*}[-0.5\cmidruleht]{Translation} & \multirow{2}{*}[-0.5\cmidruleht]{Whitening} & \multicolumn{2}{c}{ResNet-50 GN} & \multicolumn{2}{c}{ViT-B/16} \\
\cmidrule(lr){4-5}\cmidrule(lr){6-7}
 &  &  & DeYO & ReCAP & DeYO & ReCAP \\
\midrule
(1) Baseline &  &  & $45.2_{\pm 0.3}$ & $46.4_{\pm 0.6}$ & $64.3_{\pm 0.3}$ & $64.0_{\pm 0.1}$ \\
(2) NEO & \checkmark &  & \rev{$49.0_{\pm 0.0}$} & \rev{$49.7_{\pm 0.1}$} & \rev{$65.1_{\pm 0.0}$} & \rev{$64.6_{\pm 0.0}$} \\
(3) &  & \checkmark & $\mathbf{51.6}_{\pm 0.0}$ & $51.7_{\pm 0.0}$ & $65.6_{\pm 0.0}$ & $64.8_{\pm 0.0}$ \\
\rowcolor{wcwrow} \wcwfirst{(4) \wcw} & \checkmark & \checkmark & $\mathbf{51.6}_{\pm 0.0}$ & $\mathbf{51.8}_{\pm 0.0}$ & $\mathbf{66.0}_{\pm 0.0}$ & \wcwlast{$\mathbf{65.3}_{\pm 0.0}$} \\
\bottomrule
\end{tabular}

\end{table}

\subsection{Ablation of the affine map}
\label{sec:ablation}
Table~\ref{tab:affine-ablation} ablates the two parts of the map in Eq.~\eqref{eq:operator} in the mild scenario of ImageNet-C: the translation alone ($z'=z-\hat{\mu}$, which coincides with NEO), the whitening alone ($z'=\gamma\,\hat{T}z$), and the full map ($z'=\gamma\,\hat{T}(z-\hat{\mu})$).
On ResNet-50 GN, the whitening alone matches the full map to within 0.1 points in every cell.
On ViT-B/16, the two parts are complementary: the translation and the whitening contribute 0.6 and 1.0 points on average, respectively, whereas the full map contributes 1.5 points, and the whitening alone remains 0.4 to 0.5 points below the full map in every cell.
Therefore, we conclude that the gain of \wcw\ originates mainly from the whitening, and the mean subtraction contributes a consistent but minor gain only on ViT-B/16.

\subsection{\rev{Elongation along the relevant decision-boundary directions}}
\label{sec:elongation}
\rev{One may argue that the elongated directions of the within-class covariance do not necessarily align with the relevant decision-boundary directions, in which case a low spectral flatness would not imply boundary crossing.
To investigate the elongation along the relevant decision boundary, we measure the following standard-deviation ratio for each class $i$:
\begin{equation}
 r_i=\frac{\sigma_{ij}}{\bar\sigma_i},\qquad \bar\sigma_i=\sqrt{\frac{\operatorname{tr}(\Sigma_i)}{D}},
 \label{eq:elongation}
\end{equation}
where $\Sigma_i$ denotes the covariance of class $i$, $\sigma_{ij}$ denotes the standard deviation of class $i$ along the normal $n_{ij}$ of its relevant decision boundary (the boundary with the class $j$ \rev{that class $i$} is most often confused with), and $\bar\sigma_i$ denotes the standard deviation averaged over the axes of the feature space, whose dimension is $D$.
A ratio larger than one means that the class is elongated toward the relevant decision boundary.

Table~\ref{tab:elongation} reports $r_i$ averaged over the 1,000 classes and the 15 corruptions of ImageNet-C at severity 5.
Without adaptation, the ratio is far above one (3.86 for ViT-B/16 and 3.95 for ResNet-50 GN), which means that the features of each class spread toward the relevant decision boundary about four times more than along an average direction.
Furthermore, the parameter-updating methods (SAR, DeYO, and ReCAP) do not reduce this elongation: the ratio rises to 4.43--4.47 on ViT-B/16 and stays at 3.94--4.09 on ResNet-50 GN.
In contrast, \wcw\ lowers the ratio by 0.45 to 0.69 for all three methods on both backbones, to below the level of the source model.
These observations are consistent with the measurements of the spectral flatness in Figure~\ref{fig:intro} and Appendix~\ref{app:flatness} and confirm that the elongation reduced by \wcw\ lies along the directions that cross the relevant decision boundary.}

\begin{table}[!t]
\centering
\caption{\rev{Standard-deviation ratio $r_i$ of Eq.~\eqref{eq:elongation}, averaged over the 1,000 classes and the 15 corruptions of ImageNet-C (severity 5).}}
\label{tab:elongation}
{\setlength{\tabcolsep}{3.2pt}%
\begin{tabular}{@{}lcccccccc@{}}
\toprule
\multirow{2}{*}[-0.5\cmidruleht]{Backbone} & \multicolumn{2}{c}{Source} & \multicolumn{2}{c}{SAR} & \multicolumn{2}{c}{DeYO} & \multicolumn{2}{c}{ReCAP} \\
\cmidrule(lr){2-3}\cmidrule(lr){4-5}\cmidrule(lr){6-7}\cmidrule(l){8-9}
 & Base & +\wcw & Base & +\wcw & Base & +\wcw & Base & +\wcw \\
\midrule
ResNet-50 GN & 3.95 & 3.47 ($-$0.48) & 4.09 & 3.58 ($-$0.51) & 3.99 & 3.50 ($-$0.49) & 3.94 & 3.49 ($-$0.45) \\
ViT-B/16 & 3.86 & 3.37 ($-$0.49) & 4.43 & 3.74 ($-$0.69) & 4.47 & 3.79 ($-$0.68) & 4.43 & 3.78 ($-$0.65) \\
\bottomrule
\end{tabular}}
\end{table}

\subsection{Boundary-crossing probability and its bound}
\label{sec:variance-gain}
\begin{figure}[!t]
\centering
\begin{minipage}[t]{0.48\linewidth}\centering
\includegraphics[width=\linewidth]{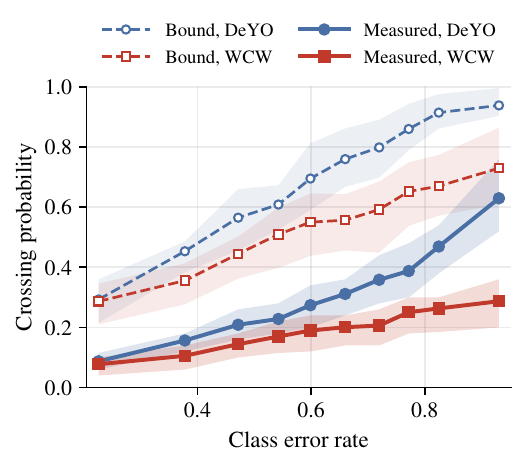}
\caption{\textbf{Crossing probability against the class error rate of DeYO (ResNet-50 GN, zoom blur).} Classes are grouped into deciles of the class error rate; lines and bands show the decile means and interquartile ranges of the measured crossing probability (solid) and the bound of Proposition~\ref{prop:spread} (dashed).}
\label{fig:variance-gain}
\end{minipage}\hfill
\begin{minipage}[t]{0.48\linewidth}\centering
\includegraphics[width=\linewidth]{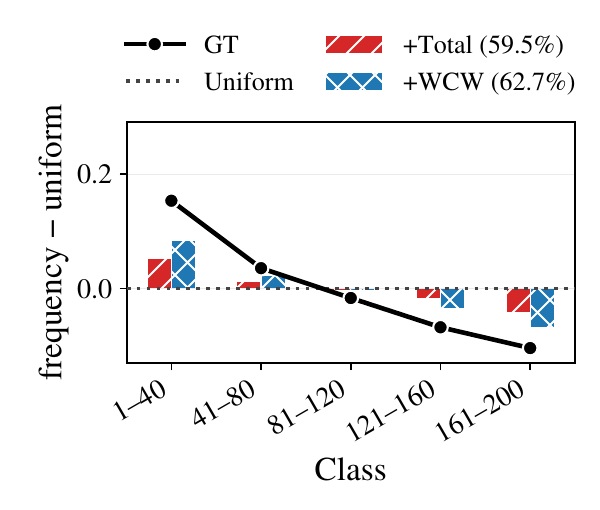}
\caption{\textbf{Predicted class distribution on ImageNet-R (ViT-B/16, DeYO).} The line with markers denotes the ground-truth class frequency and the bars indicate the predicted frequency, both as deviations from the uniform distribution; the legend gives the accuracy of each whitening method.}
\label{fig:prior}
\end{minipage}
\end{figure}

For ResNet-50 GN under the zoom blur corruption, Figure~\ref{fig:variance-gain} groups the classes by their error rate under DeYO and reports the measured crossing probability of each group together with its upper bound from Proposition~\ref{prop:spread}.
\rev{These quantities are evaluated on the boundary each class crosses most easily.}
Both the measured probability and its bound rise with the error rate, and \wcw\ lowers both with a reduction that grows with the error rate.
In the decile with the highest DeYO error rate, the crossing probability falls from \rev{0.63 to 0.29} and the bound from \rev{0.94 to 0.73}.
These observations support Propositions~\ref{prop:spread} and~\ref{prop:width}: the measured crossing probability never exceeds the bound, and the whitening operator of Proposition~\ref{prop:zca} lowers both the bound and the crossing probability.

\subsection{Implicit uniform prior injection of total whitening}
\label{sec:imbalance}
Section~\ref{sec:total} argues that whitening with the total covariance flattens the predicted class distribution toward uniform.
To verify this, we compare \wcw\ with Total, which replaces the class-averaged within-class covariance in Eq.~\eqref{eq:operator} with the total covariance, on ImageNet-R, whose class frequencies are imbalanced.
Figure~\ref{fig:prior} groups the classes by their ground-truth label frequency and plots how far the predicted frequency of each group departs from the uniform distribution.
Under Total, which remains at the accuracy of DeYO (59.5\% vs.\ 59.6\%), the predicted distribution moves toward uniform: frequent classes are predicted less often than they occur and rare classes more often.
In contrast, \wcw\ (62.7\%) follows the true class proportions more closely, consistent with the analysis in Section~\ref{sec:total}.
Appendix~\ref{app:alpha} sweeps $\alpha$ of $T_\alpha$ and shows that the accuracy decreases monotonically from \wcw\ to Total.

\subsection{t-SNE visualization of confusable-class features}
\label{sec:tsne}
\begin{figure}[!t]
\centering
\includegraphics[width=0.9\linewidth]{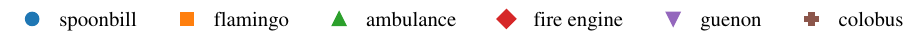}\\[0pt]
\captionsetup[subfigure]{skip=2pt}
\begin{subfigure}[t]{0.3\linewidth}
\centering\includegraphics[width=\linewidth]{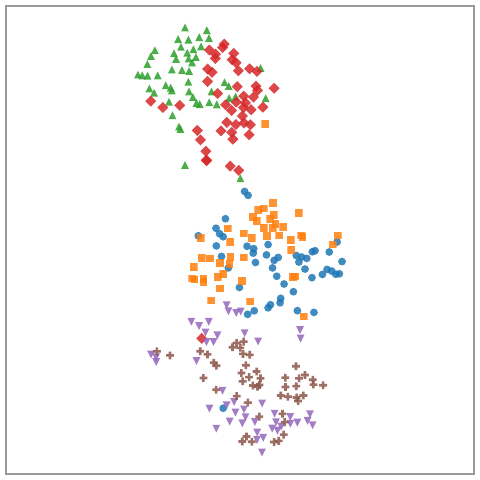}
\caption{No adaptation}
\end{subfigure}\hspace{0.015\linewidth}
\begin{subfigure}[t]{0.3\linewidth}
\centering\includegraphics[width=\linewidth]{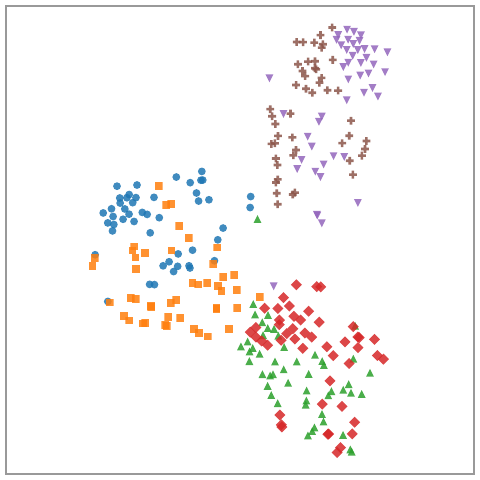}
\caption{ReCAP}
\end{subfigure}\hspace{0.015\linewidth}
\begin{subfigure}[t]{0.3\linewidth}
\centering\includegraphics[width=\linewidth]{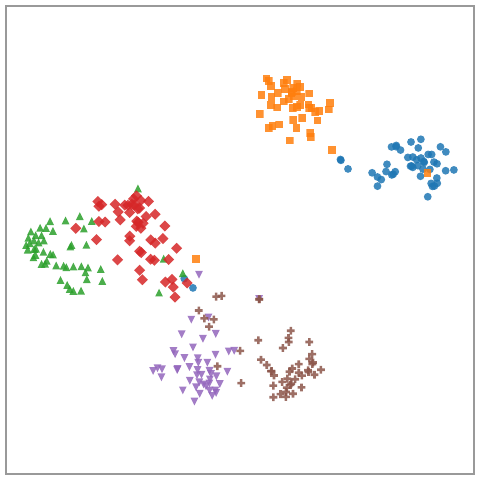}
\caption{ReCAP + \wcw}
\end{subfigure}
\vspace{-6pt}
\caption{\textbf{t-SNE visualization of the penultimate features of three pairs of similar classes.}}
\label{fig:tsne}
\vspace{-6pt}
\end{figure}

To investigate how \wcw\ deals with classes that resemble each other, we select three pairs of similar classes whose features lie in the same neighborhood under ReCAP---spoonbill and flamingo (birds), ambulance and fire engine (vehicles), and guenon and colobus (monkeys)---and plot the t-SNE embedding of their features in Figure~\ref{fig:tsne} for ResNet-50 GN under the elastic transform corruption of ImageNet-C.
Before and after adaptation with ReCAP, the two classes of each pair remain mixed in a single cluster.
However, integrating \wcw\ into ReCAP separates each class into its own cluster, indicating that \wcw\ recovers the ability to discriminate between similar classes.

\begin{table}[!t]
\centering
\caption{\label{tab:oracle_results}Comparison with the source oracle.}
\setlength{\tabcolsep}{3pt}%
\begin{tabular}{@{}llcccccc@{}}
\toprule
\multirow{2}{*}[-0.5\cmidruleht]{Baseline} & \multirow{2}{*}[-0.5\cmidruleht]{Method} & \multicolumn{3}{c}{ResNet-50 GN} & \multicolumn{3}{c}{ViT-B/16} \\
\cmidrule(lr){3-5}\cmidrule(lr){6-8}
 &  & IN-C & IN-R & IN-Sketch & IN-C & IN-R & IN-Sketch \\
\midrule
\multirow{2}{*}{\rev{Source}} & \rev{\wcw} & \rev{$\mathbf{36.4}_{\pm 0.0}$} & \rev{$\mathbf{42.1}_{\pm 0.1}$} & \rev{$\mathbf{32.4}_{\pm 0.0}$} & \rev{$\mathbf{37.1}_{\pm 0.0}$} & \rev{$\mathbf{46.8}_{\pm 0.0}$} & \rev{$\mathbf{22.7}_{\pm 0.0}$} \\
 & \rev{Oracle} & \rev{$36.3_{\pm 0.0}$} & \rev{$41.5_{\pm 0.0}$} & \rev{$31.8_{\pm 0.0}$} & \rev{$36.6_{\pm 0.0}$} & \rev{$45.4_{\pm 0.0}$} & \rev{$22.2_{\pm 0.1}$} \\
\midrule
\multirow{2}{*}{\rev{SAR}} & \rev{\wcw} & \rev{$\mathbf{46.7}_{\pm 0.0}$} & \rev{$\mathbf{44.0}_{\pm 0.1}$} & \rev{$\mathbf{36.4}_{\pm 0.1}$} & \rev{$\mathbf{60.7}_{\pm 0.0}$} & \rev{$\mathbf{55.8}_{\pm 0.1}$} & \rev{$\mathbf{40.6}_{\pm 0.0}$} \\
 & \rev{Oracle} & \rev{$46.6_{\pm 0.0}$} & \rev{$43.3_{\pm 0.2}$} & \rev{$35.7_{\pm 0.1}$} & \rev{$59.7_{\pm 0.0}$} & \rev{$54.0_{\pm 0.2}$} & \rev{$39.8_{\pm 0.0}$} \\
\midrule
\multirow{2}{*}{DeYO} & \wcw & $\mathbf{51.6}_{\pm 0.0}$ & $\mathbf{47.8}_{\pm 0.1}$ & $\mathbf{39.3}_{\pm 0.1}$ & $\mathbf{66.0}_{\pm 0.0}$ & $\mathbf{62.7}_{\pm 0.1}$ & $\mathbf{47.0}_{\pm 0.1}$ \\
 & Oracle & $51.3_{\pm 0.0}$ & $46.7_{\pm 0.2}$ & $38.3_{\pm 0.1}$ & $65.6_{\pm 0.0}$ & $61.3_{\pm 0.0}$ & $46.4_{\pm 0.1}$ \\
\midrule
\multirow{2}{*}{ReCAP} & \wcw & $\mathbf{51.8}_{\pm 0.0}$ & $\mathbf{48.0}_{\pm 0.1}$ & $\mathbf{39.5}_{\pm 0.1}$ & $\mathbf{65.3}_{\pm 0.0}$ & $\mathbf{61.8}_{\pm 0.1}$ & $\mathbf{46.1}_{\pm 0.0}$ \\
 & Oracle & $51.5_{\pm 0.0}$ & $47.0_{\pm 0.2}$ & $38.8_{\pm 0.2}$ & $65.0_{\pm 0.0}$ & $60.9_{\pm 0.1}$ & $45.8_{\pm 0.1}$ \\
\bottomrule
\end{tabular}

\vspace{-8pt}
\end{table}
\subsection{Is whitening enough? Oracle comparison with source recoloring}
\label{sec:oracle}

One may wonder whether realigning the within-class covariance with that of the source is better than whitening it.
We therefore compare \wcw\ with the source oracle, which recolors the class-averaged within-class covariance toward that of the source:
\begin{equation}
 T_{\mathrm{oracle}}=(\Sw^{\mathrm{source}}+\varepsilon I)^{1/2}\,(\hSw+\varepsilon I)^{-1/2},
 \label{eq:oracle}
\end{equation}
where $\Sw^{\mathrm{source}}$ denotes the class-averaged within-class covariance of the source features.
Table~\ref{tab:oracle_results} reports the comparison between $\hat{T}$ and $T_{\mathrm{oracle}}$.
Although $T_{\mathrm{oracle}}$ restores the within-class covariance to its source counterpart, it underperforms \wcw\ in all settings.
These results suggest that restoring the source structure brings no additional benefit and that whitening alone suffices.

\section{Conclusion}
We identified that existing TTA methods leave the within-class covariance largely uncontrolled, so that a portion of the samples can still be misclassified.
Based on this finding, we proposed \wcw, a plug-in module that whitens the penultimate features with the class-averaged within-class covariance estimated online from the predictions of the model.
Our analysis shows that this whitening makes the features robust to the distortion of the within-class covariance and avoids the class-prior distortion caused by rearranging the class means.
Requiring neither backpropagation nor pre-computation of source statistics, \wcw\ improves existing parameter-updating methods and substantially stabilizes the adaptation procedure.
\label{sec:main-end}

\clearpage
\subsection*{AI use statement}
In this work, we used generative AI tools for the following tasks with required disclosure: implementing the proposed method and the evaluation scripts on top of the published code of the baselines, executing the experiments and collecting their logs, and assisting in the writing of the proofs of Propositions~\ref{prop:spread} to~\ref{prop:total}. 
We have not used generative AI tools to develop the theoretical model or conceptual framework, formulate the mathematical claims (the statements of Propositions~\ref{prop:spread} to~\ref{prop:total}), provide critical ingredients for the proofs, propose or refine hypotheses, design the methodology and experiments, interpret the results, generate synthetic data, translate text, or clean and reformat datasets; qualitative and thematic data analysis is not applicable to this work. 
Additionally, we used generative AI tools for tasks with recommended disclosure: drafting and editing parts of the paper to improve readability, creating and revising the figures, identifying related literature, and formatting references. 
We have reviewed all AI-assisted work and take responsibility for the final content of this work, including text, claims, and artifacts produced with the aid of generative AI.

\subsection*{Ethics statement}
This work studies test-time adaptation of image classifiers on the public benchmarks ImageNet-C, ImageNet-R, and ImageNet-Sketch with pretrained models released by their authors, used in accordance with their terms of use; it involves no human subjects, no personal data, and no newly collected data. The proposed method adapts a model with unlabeled test data at deployment, so its predictions inherit the biases of the pretrained model and of the test stream, and the pseudo-labels it relies on can reinforce existing errors under severe distribution shift. The reported accuracy therefore provides no evidence of fairness across groups or of safe behavior in a specific application, and we recommend application-specific validation and monitoring before deployment. We do not foresee other ethical concerns beyond those common to adaptation methods for image classification.

\subsection*{Reproducibility statement}
Section~\ref{sec:operator} and Figure~\ref{fig:method} specify the proposed method, and Appendix~\ref{app:algebra} derives its closed-form estimator from the accumulated statistics. The assumptions and the complete proofs of Propositions~\ref{prop:spread} to~\ref{prop:total} are given in Appendix~\ref{app:proofs}. Section~\ref{sec:protocol} describes the backbones, datasets, baselines, and evaluation scenarios, and Appendix~\ref{app:protocol} lists every hyperparameter in Table~\ref{tab:hparams} together with the warm-up and refresh rules of the operator and the settings inherited from the published implementations of the baselines. All reported accuracies are averages over three seeds with their standard deviations, the per-corruption results are reported in Appendix~\ref{app:detailed}, and the protocol of the cost measurement is stated in Appendix~\ref{app:cost}. \rev{The source code is publicly available at \href{https://github.com/delta6189/Within-Class-Whitening-for-Test-Time-Adaptation}{\textcolor{magenta}{this URL}}.}

\subsection*{\rev{Acknowledgements}}
\rev{This work is in part supported by the National Research Foundation of Korea (NRF, RS-2024-00451435(20\%), RS-2024-00413957(20\%)), Institute of Information \& communications Technology Planning \& Evaluation (IITP, RS-2025-02305453(15\%), RS-2025-02273157(15\%), RS-2025-25442149(15\%), RS-2021-II211343(15\%)) grant funded by the Ministry of Science and ICT (MSIT), Institute of New Media and Communications(INMAC), and the BK21 FOUR program of the Education, Artificial Intelligence Graduate School Program (Seoul National University), and Research Program for Future ICT Pioneers, Seoul National University in 2026.
This work was supported by the Institute of Information \&Communications Technology Planning \& Evaluation (IITP) under the AI Star Fellowship (Kookmin University) (RS-2025-02219317 (10\%)) and the Leading Generative AI Human Resources Development (IITP-2026-RS-2026-25546026 (10\%)) grant funded by the Korea government (MSIT), the National Research Foundation of Korea (NRF, RS-2026-25606050 (10\%), RS-2027-25657292 (10\%)).
}

\bibliography{iclr2027_conference}
\bibliographystyle{iclr2027_conference}

\clearpage
\appendix
\startcontents[appendix]
{
\noindent{\LARGE\scshape Appendix}\par\vspace{1.2em}
\noindent{\large\scshape Contents}\par\vspace{0.3em}
\printcontents[appendix]{}{1}{\setcounter{tocdepth}{2}}
}
\clearpage
\FloatBarrier
\section{Proofs of Propositions~\ref{prop:spread}--\ref{prop:total}}
\label{app:proofs}
Throughout, we assume $\Sw\succ0$, and $\Sigma^{-1/2}$ denotes the unique symmetric inverse square root of a symmetric positive definite matrix $\Sigma$.

\subsection{Proof of Proposition~\ref{prop:spread}}
\label{app:proof-spread}
\begin{proof}
Let $w_i$ and $b_i$ denote the weight vector and the bias of the head for class $i$.
The decision boundary between classes $i$ and $j$ is the set of features $z$ with $(w_i-w_j)^\top z+b_i-b_j=0$, and its unit normal is $n_{ij}=(w_i-w_j)/\|w_i-w_j\|$.
The signed distance from a feature $z$ to the boundary is
\begin{equation}
 g(z)=\frac{(w_i-w_j)^\top z+b_i-b_j}{\|w_i-w_j\|},
\end{equation}
which is positive on the side where class $i$ lies, so that a feature of class $i$ crosses the boundary exactly when $g(z)<0$.
Since $g$ is affine in $z$, its mean over the features of class $i$ is the signed distance of the class mean, which equals $d_{ij}$ when the mean of class $i$ lies on that side, and its variance is
\begin{equation}
 \operatorname{Var}\big(g(z)\mid y=i\big)=n_{ij}^\top\Cov(z\mid y=i)\,n_{ij}=\sigma_{ij}^2.
\end{equation}
Cantelli's inequality then gives
\begin{equation}
 \Pr\big(g(z)<0\mid y=i\big)\le\Pr\big(g(z)-d_{ij}\le-d_{ij}\mid y=i\big)\le\frac{\sigma_{ij}^2}{\sigma_{ij}^2+d_{ij}^2}.
\end{equation}
\end{proof}

\subsection{Proof of Proposition~\ref{prop:width}}
\label{app:proof-width}
\begin{proof}
For the transformed feature $z'=T(z-m)$ of Eq.~\eqref{eq:affine} and a unit direction $n$, the variance of class $y$ along $n$ is
\begin{equation}
 \sigma_y^2(n)=\operatorname{Var}\big(n^\top z'\mid y\big)=n^\top T\,\Cov(z\mid y)\,T^\top n.
\end{equation}
Averaging over $y\sim\pi$ and using $\E_{y\sim\pi}[\Cov(z\mid y)]=\Sw$ gives Eq.~\eqref{eq:margin-variance}.
If $T\Sw T^\top=I$, the right-hand side of Eq.~\eqref{eq:margin-variance} equals $n^\top n=1$ for every unit direction $n$.
The condition $T\Sw T^\top=I$ states that $T\Sw^{1/2}$ is orthogonal, so its solutions are exactly $T=Q\Sw^{-1/2}$ with $Q$ orthogonal.
\end{proof}

\subsection{Proof of Proposition~\ref{prop:zca}}
\label{app:proof-zca}
\begin{proof}
Let $T=Q\Sw^{-1/2}$ with $Q$ orthogonal.
Since $\E[uu^\top]=\E_{c\sim\pi}[\Cov(z\mid y=c)]=\Sw$,
\begin{equation}
\begin{split}
 \E\big[\|Tu-u\|^2\big]&=\tr(T\Sw T^\top)-2\tr(T\Sw)+\tr(\Sw)\\
 &=D-2\tr\big(Q\Sw^{1/2}\big)+\tr(\Sw),
\end{split}
\end{equation}
so the displacement is minimized when $\tr(Q\Sw^{1/2})$ is maximized.
Write $\Sw=U\Lambda U^\top$ with $\Lambda=\operatorname{diag}(\lambda_1,\dots,\lambda_D)$ \rev{and $\lambda_i>0$.
Then
\begin{equation}
 \tr(Q\Sw^{1/2})=\tr\big(U^\top QU\Lambda^{1/2}\big)=\sum_{i=1}^{D}\lambda_i^{1/2}\,\big(U^\top QU\big)_{ii}.
\end{equation}
Since $U^\top QU$ is orthogonal, its rows have unit norm, so each of its diagonal entries is at most one, with equality for every $i$ only if $U^\top QU=I$.
Hence the trace is maximized uniquely at $Q=I$,} which is Proposition~1 of \citet{KessyLS18}.
\end{proof}

\subsection{Proof of Proposition~\ref{prop:total}}
\label{app:proof-total}
\begin{proof}
\rev{Let $v=\mu_c-\mu$ and $\alpha>0$.
Since $T_\alpha$ is symmetric and $T_\alpha^2=(\Sw+\alpha\Sm)^{-1}$,
\begin{equation}
 \big\|T_\alpha v\big\|^2=v^\top(\Sw+\alpha\Sm)^{-1}v .
 \label{eq:total-proof-norm}
\end{equation}
The class-mean covariance is $\Sm=\sum_{k}\pi_k(\mu_k-\mu)(\mu_k-\mu)^\top$.
Separating the term of class $c$ from those of the other classes gives
\begin{equation}
 \Sw+\alpha\Sm=A+\alpha\,\pi_c\,vv^\top,
\end{equation}
where $A$ is defined as $\Sw+\alpha\sum_{k\neq c}\pi_k(\mu_k-\mu)(\mu_k-\mu)^\top$.
Since $\Sw\succ0$, the matrix $A$ is positive definite and hence invertible, and the Sherman--Morrison formula gives
\begin{equation}
 (\Sw+\alpha\Sm)^{-1}=A^{-1}-\frac{\alpha\,\pi_c\,A^{-1}vv^\top A^{-1}}{1+\alpha\,\pi_c\,v^\top A^{-1}v} .
\end{equation}
Substituting this into Eq.~\eqref{eq:total-proof-norm} yields
\begin{equation}
 \big\|T_\alpha v\big\|^2
 =v^\top A^{-1}v-\frac{\alpha\,\pi_c\,\big(v^\top A^{-1}v\big)^2}{1+\alpha\,\pi_c\,v^\top A^{-1}v}
 =\frac{v^\top A^{-1}v}{1+\alpha\,\pi_c\,v^\top A^{-1}v}
 <\frac{1}{\alpha\,\pi_c},
\end{equation}
where the last inequality holds as $v^\top A^{-1}v\ge0$.
This is Eq.~\eqref{eq:total-factor}.}
\end{proof}

\FloatBarrier

\section{Derivation of the within-class covariance estimator}
\label{app:algebra}
By the definition in Eq.~\eqref{eq:class-conditioned},
\begin{equation}
 \Sw=\Ec\big[\Cov(z\mid y=c)\big]=\sum_{c=1}^{C}\pi_c\,\Cov(z\mid y=c).
\end{equation}
We estimate it from the $N$ accumulated features by replacing the label with the predicted class $\hat y_i$, the prior $\pi_c$ with the empirical frequency $N_c/N$, and the covariance of class $c$ with the sample covariance about the class mean $\hat\mu_c=s_c/N_c$:
\begin{align}
 \hSw&=\sum_{c:N_c>0}\frac{N_c}{N}\cdot\frac{1}{N_c}\sum_{i:\hat y_i=c}(z_i-\hat\mu_c)(z_i-\hat\mu_c)^\top\notag\\
 &=\frac{1}{N}\sum_{c:N_c>0}\;\sum_{i:\hat y_i=c}(z_i-\hat\mu_c)(z_i-\hat\mu_c)^\top.
 \label{eq:estimator-def}
\end{align}
Expanding the outer products with $s_c=\sum_{i:\hat y_i=c}z_i=N_c\hat\mu_c$ gives, for each class,
\begin{align}
 \sum_{i:\hat y_i=c}(z_i-\hat\mu_c)(z_i-\hat\mu_c)^\top
 &=\sum_{i:\hat y_i=c}z_iz_i^\top-s_c\hat\mu_c^\top
   -\hat\mu_cs_c^\top+N_c\hat\mu_c\hat\mu_c^\top\notag\\
 &=\sum_{i:\hat y_i=c}z_iz_i^\top-\frac{s_cs_c^\top}{N_c}.
\end{align}
Substituting this into Eq.~\eqref{eq:estimator-def} and using $\sum_{c}\sum_{i:\hat y_i=c}z_iz_i^\top=S$ yields Eq.~\eqref{eq:estimator}.


\FloatBarrier

\section{Further analysis of the margin-to-spread ratio and self-duality}
\label{app:self-duality}
\rev{Proposition~\ref{prop:width} shows that a transformation with $T\Sw T^\top=I$ makes the class-averaged variance equal in every direction.
However, the bound of Proposition~\ref{prop:spread} depends on the variance $\sigma_{ij}^2$ of an individual class and on the margin $d_{ij}$.
In this section, we examine how \wcw\ affects these two quantities and proposes a condition under which it increases the margin measured in units of the class-averaged spread.}

\paragraph{\rev{What a single transformation can control.}}
\rev{The elongation of each class covariance can be viewed as a distortion shared by all classes combined with a class-specific shape.
Since \wcw\ applies a single transformation to all classes, it removes the shared distortion, which is what Proposition~\ref{prop:width} guarantees, but it cannot equalize the class-specific anisotropy.
A transformation that makes one class isotropic generally distorts another, so no transformation of Eq.~\eqref{eq:affine} whitens all class covariances simultaneously.
This residual anisotropy is therefore a limitation of the affine family rather than of the particular choice of $T$.
Nevertheless, \wcw\ can still increase the margin-to-standard-deviation ratio: although the class-specific variances are beyond the reach of a single transformation, the margin measured in units of the class-averaged spread can be maximized, as shown below.}

\paragraph{\rev{Margin in units of the class-averaged spread.}}
\rev{Let $w_i$ and $w_j$ denote the weight vectors of the head for classes $i$ and $j$, $d_{ij}$ the distance from the feature mean of class $i$ to the decision boundary between classes $i$ and $j$, and $d_{ji}$ the distance from the mean of class $j$ to the same boundary.
Since the boundary is shared, moving it toward one class enlarges one distance at the expense of the other, so we consider the two distances together.
For a transformation of Eq.~\eqref{eq:affine}, the two distances are measured along $n_{ij}=(w_i-w_j)/\|w_i-w_j\|$, so their sum is $d_{ij}+d_{ji}=n_{ij}^\top T(\mu_i-\mu_j)$, and the class-averaged variance along $n_{ij}$ is $n_{ij}^\top T\Sw T^\top n_{ij}$ (Eq.~\eqref{eq:margin-variance}).
Hence, the sum of the two margin-to-standard-deviation ratios is given by
\begin{equation}
 \frac{d_{ij}+d_{ji}}{\sqrt{n_{ij}^\top T\Sw T^\top n_{ij}}}
 =\big\|\Sw^{-1/2}(\mu_i-\mu_j)\big\|\cos\theta_{ij},
 \label{eq:margin-ratio}
\end{equation}
where $\theta_{ij}$ is the angle between $\Sw^{1/2}T^\top n_{ij}$ and $\Sw^{-1/2}(\mu_i-\mu_j)$.
The norm on the right-hand side does not depend on the transformation $T$, so a transformation changes the sum only through $\cos\theta_{ij}$.}

\paragraph{\rev{Self-duality.}}
\rev{The sum in Eq.~\eqref{eq:margin-ratio} can be maximized under one condition: the self-duality of neural collapse~\citep{PapyanHD20NC}, i.e., the weight vector of each class aligns with its globally centered feature mean.
With \wcw\ ($T=\Sw^{-1/2}$), $\theta_{ij}$ becomes the angle between $n_{ij}$ and the displacement of the transformed class means, $\Sw^{-1/2}(\mu_i-\mu_j)$.
Under self-duality on the transformed features, $w_i-w_j$ is parallel to this displacement, so $\cos\theta_{ij}$ equals 1 and the sum attains its largest value for every pair of classes.
In contrast, without \wcw\ ($T=I$), $\cos\theta_{ij}=1$ requires $\Sw n_{ij}$ to be parallel to $\mu_i-\mu_j$.
A head satisfying self-duality points along the difference of the class means, so it meets this requirement only when $\mu_i-\mu_j$ is an eigenvector of $\Sw$.
Since this does not hold in general, the sum stays below its largest value.
Empirically, self-duality holds approximately in classifiers trained with the cross-entropy loss~\citep{PapyanHD20NC}, so \wcw\ increases the sum of the two margin-to-standard-deviation ratios toward its largest value, which no other transformation of the form of Eq.~\eqref{eq:affine} can exceed.
When self-duality fails, $\cos\theta_{ij}$ can be small or even negative, and \wcw\ brings no accuracy gain.}

\vspace{1.5ex plus 0.5ex minus .2ex}
\begin{wraptable}{r}{0.42\textwidth}
\vspace{-\intextsep}
\centering
\caption{\rev{Class-averaged cosine similarity between the globally centered class means and the weight vectors of the head (ViT-B/16, ImageNet-C, severity 5, average over 15 corruptions).}}
\label{tab:self-duality}
{
\small
\begin{tabular}{@{}lcc@{}}
\toprule
Method & Without \wcw & With \wcw \\
\midrule
SAR & 0.736 & 0.737 \\
DeYO & 0.777 & 0.748 \\
ReCAP & 0.774 & 0.746 \\
\bottomrule
\end{tabular}}
\end{wraptable}
\noindent{\normalsize\bf \rev{Self-duality under WCW.}}\hspace{1em}%
\rev{To examine whether self-duality holds after adaptation with and without WCW, we measure the cosine similarity between each globally centered class mean and the corresponding weight vector of the head (ViT-B/16, ImageNet-C, severity 5).
As Table~\ref{tab:self-duality} reports, the models adapted with SAR, DeYO, or ReCAP attain a cosine similarity of 0.736 to 0.777 on the target data, and adding \wcw\ changes it by only $+0.001$ to $-0.029$.
These observations suggest that the models adapted with existing TTA methods approximately satisfy self-duality, and that \wcw\ largely preserves it.}

\paragraph{\rev{When self-duality does not hold.}}
\rev{Neural collapse is observed in classifiers trained with the cross-entropy loss, but it does not hold in vision--language models such as CLIP~\citep{DBLP:conf/icml/RadfordKHRGASAM21}.
In zero-shot CLIP, the head (text embeddings) and the image features come from different encoders, so the image class means are not aligned with the head.
To restore the alignment, as pre-processing, we apply an orthogonal Procrustes rotation
\begin{equation}
 R^{\star}=\operatorname*{arg\,min}_{R^\top R=I}\;\sum_{c=1}^{C}\big\|R\mu_c-w_c\big\|^2,
 \label{eq:procrustes}
\end{equation}
which aligns the class means $\mu_c$ of the image features with the text embeddings $w_c$ as closely as a single rotation allows.
To examine the effect of this rotation, we evaluate \wcw\ on zero-shot CLIP with and without it across nine datasets: ImageNet-C~\citep{DBLP:conf/iclr/HendrycksD19}, ImageNet-A~\citep{HendrycksZBSS21ImageNetA}, ImageNet-R~\citep{DBLP:conf/iccv/HendrycksBMKWDD21}, ImageNet-Sketch~\citep{DBLP:conf/nips/WangGLX19}, Flowers102~\citep{NilsbackZ08Flowers}, Food101~\citep{BossardGV14Food101}, DTD~\citep{CimpoiMKMV14DTD}, EuroSAT~\citep{HelberBDB19EuroSAT}, and UCF101~\citep{SoomroZS12UCF101}.
As reported in Table~\ref{tab:clip}, without the rotation, \wcw\ decreases the accuracy on eight of the nine datasets.
However, once the rotation restores self-duality, \wcw\ improves over the rotation alone on all nine datasets (by 0.5 to 4.8 points), and the combination outperforms zero-shot CLIP on every dataset.
These results indicate that the benefit of \wcw\ depends on self-duality: it vanishes when self-duality does not hold and reappears once self-duality is restored.
Hence, the benefit of \wcw\ is not specific to classifiers trained with the cross-entropy loss, and it generalizes to a vision--language model that satisfies self-duality.}

\begin{table}[!htb]
\centering
\caption{\rev{Top-1 accuracy (\%) of zero-shot CLIP with the Procrustes rotation of Eq.~\eqref{eq:procrustes}, with \wcw, and with both.}}
\label{tab:clip}
{
\resizebox{\textwidth}{!}{%
\setlength{\tabcolsep}{3.5pt}%
\begin{tabular}{@{}lccccccccc@{}}
\toprule
Method & IN-C & IN-A & IN-R & IN-Sketch & Flowers102 & Food101 & DTD & EuroSAT & UCF101 \\
\midrule
Zero-shot & $25.5_{\pm 0.0}$ & $47.8_{\pm 0.0}$ & $74.0_{\pm 0.0}$ & $46.1_{\pm 0.0}$ & $67.4_{\pm 0.0}$ & $85.2_{\pm 0.0}$ & $44.4_{\pm 0.0}$ & $42.1_{\pm 0.0}$ & $65.1_{\pm 0.0}$ \\
+Rotation & $25.0_{\pm 0.0}$ & $45.0_{\pm 0.2}$ & $72.0_{\pm 0.2}$ & $45.4_{\pm 0.1}$ & $71.5_{\pm 0.5}$ & $84.1_{\pm 0.1}$ & $47.7_{\pm 0.5}$ & $58.7_{\pm 0.8}$ & $70.2_{\pm 0.4}$ \\
+\wcw & $27.3_{\pm 0.0}$ & $46.0_{\pm 0.1}$ & $73.1_{\pm 0.1}$ & $45.4_{\pm 0.1}$ & $64.1_{\pm 0.8}$ & $82.0_{\pm 0.1}$ & $43.9_{\pm 0.3}$ & $39.4_{\pm 0.1}$ & $64.3_{\pm 0.1}$ \\
\rowcolor{wcwrow} \wcwfirst{+Rotation, \wcw} & $\mathbf{28.7}_{\pm 0.0}$ & $\mathbf{48.7}_{\pm 0.3}$ & $\mathbf{76.8}_{\pm 0.1}$ & $\mathbf{48.1}_{\pm 0.1}$ & $\mathbf{72.0}_{\pm 0.4}$ & $\mathbf{85.6}_{\pm 0.1}$ & $\mathbf{48.8}_{\pm 0.0}$ & $\mathbf{61.4}_{\pm 0.3}$ & \wcwlast{$\mathbf{71.5}_{\pm 0.4}$} \\
\bottomrule
\end{tabular}}}
\end{table}
\FloatBarrier

\section{\rev{Results on continual test-time adaptation}}
\label{app:continual}
\rev{
We also evaluate \wcw\ under continual adaptation, where the 15 corruptions of ImageNet-C arrive in sequence and neither the model nor the statistics are reset.
In addition to SAR, DeYO, and ReCAP, we employ CoTTA~\citep{WangFVD22CoTTA}, a representative continual TTA method.}

\paragraph{\rev{\wcw-C.}}
\rev{The sums of Eqs.~\eqref{eq:update-global} and~\eqref{eq:update-class} weight all past features equally, which is not suited to a stream whose distribution keeps changing.
We therefore consider an exponentially weighted variant, \wcw-C, which multiplies every accumulated quantity by a decay factor $\rho\in(0,1)$ before a batch $B$ is added:
\begin{equation}
\begin{aligned}
 N&\leftarrow\rho N+|B|, & s&\leftarrow\rho s+\sum_{z\in B}z, & S&\leftarrow\rho S+\sum_{z\in B}zz^\top,\\
 N_c&\leftarrow\rho N_c+|B_c|, & s_c&\leftarrow\rho s_c+\sum_{z\in B_c}z,
\end{aligned}
\label{eq:wcw-c}
\end{equation}
where $B_c$ denotes the features of $B$ whose predicted class is $c$.
The estimates of Eq.~\eqref{eq:estimator} then become exponentially weighted averages, while the operator of Eq.~\eqref{eq:operator}, the pseudo-labels, and the warm-up and refresh schedule remain unchanged.
We use $\rho=0.99$, and also report NEO-C~\citep{murphy2026neo}, the continual variant of NEO, which analogously replaces its running mean with an exponential moving average of the batch means.}

\paragraph{\rev{Results.}}
\rev{Table~\ref{tab:continual} reports the accuracy over the whole stream.
\wcw-C attains the highest accuracy in every row, and it improves over \wcw\ by 0.3 to 3.0 points.
\wcw\ with the cumulative statistics of the main text is the second best in six of the eight rows.
\wcw\ also stabilizes the adaptation on this stream: DeYO on ViT-B/16 attains 49.3\% with a standard deviation of 18.0 points across the seeds, whereas DeYO with \wcw\ attains 65.5\% with a standard deviation below 0.1 points.
These results confirm that \wcw\ and \wcw-C remain effective under continual adaptation, in terms of both the accuracy gain and the stability of the adaptation.}

\begin{table}[!htb]
\centering
\caption{\rev{Top-1 accuracy (\%) under continual adaptation on ImageNet-C (severity 5, 15 corruptions in sequence without reset). NEO-C and \wcw-C denote the continual variants of NEO and \wcw.}}
\label{tab:continual}
{
\resizebox{\textwidth}{!}{%
\begin{tabular}{@{}lccccc>{\columncolor{wcwrow}}c>{\columncolor{wcwrow}[\tabcolsep][0pt]}c@{}}
\toprule
Method & Source & +TCA & +NEO & +NEO-C & +MixTTA & +\wcw & +\wcw-C \\
\midrule
\multicolumn{6}{@{}l}{\textit{ResNet-50 GN}} & & \\
CoTTA & $30.5_{\pm 2.7}$ & $31.4_{\pm 2.3}$ & $34.1_{\pm 0.4}$ & $30.1_{\pm 5.0}$ & $31.8_{\pm 0.8}$ & $36.9_{\pm 0.8}$ & $\mathbf{38.8}_{\pm 0.8}$ \\
SAR & $26.2_{\pm 0.2}$ & $27.4_{\pm 0.2}$ & $14.7_{\pm 0.3}$ & $43.6_{\pm 0.0}$ & $29.2_{\pm 1.3}$ & $44.2_{\pm 0.0}$ & $\mathbf{47.1}_{\pm 0.0}$ \\
DeYO & $12.0_{\pm 0.9}$ & $12.9_{\pm 1.1}$ & $11.5_{\pm 0.9}$ & $48.6_{\pm 0.0}$ & $10.4_{\pm 0.4}$ & $49.0_{\pm 0.1}$ & $\mathbf{52.0}_{\pm 0.0}$ \\
ReCAP & $34.2_{\pm 8.7}$ & $35.7_{\pm 8.4}$ & $20.2_{\pm 12.4}$ & $49.6_{\pm 0.1}$ & $36.5_{\pm 17.4}$ & $49.5_{\pm 0.1}$ & $\mathbf{52.1}_{\pm 0.0}$ \\
\midrule
\multicolumn{6}{@{}l}{\textit{ViT-B/16}} & & \\
CoTTA & $48.8_{\pm 0.6}$ & $49.0_{\pm 0.5}$ & $50.7_{\pm 0.2}$ & $51.3_{\pm 0.6}$ & $48.6_{\pm 0.4}$ & $53.3_{\pm 0.2}$ & $\mathbf{54.9}_{\pm 0.1}$ \\
SAR & $60.0_{\pm 0.0}$ & $60.1_{\pm 0.0}$ & $60.4_{\pm 0.0}$ & $60.7_{\pm 0.0}$ & $62.2_{\pm 0.2}$ & $62.1_{\pm 0.0}$ & $\mathbf{62.7}_{\pm 0.0}$ \\
DeYO & $49.3_{\pm 18.0}$ & $49.6_{\pm 18.2}$ & $49.3_{\pm 17.8}$ & $63.7_{\pm 0.2}$ & $52.2_{\pm 19.7}$ & $65.5_{\pm 0.0}$ & $\mathbf{65.9}_{\pm 0.0}$ \\
ReCAP & $60.8_{\pm 2.0}$ & $61.1_{\pm 2.1}$ & $62.4_{\pm 0.1}$ & $63.8_{\pm 0.2}$ & $24.2_{\pm 0.1}$ & $65.3_{\pm 0.0}$ & $\mathbf{65.6}_{\pm 0.0}$ \\
\bottomrule
\end{tabular}}}
\end{table}

\FloatBarrier

\section{\rev{Results on DomainNet-126}}
\label{app:domainnet}
\rev{To examine whether the gain of \wcw\ extends beyond the ImageNet family, we evaluate it on DomainNet-126~\citep{PengBXHSW19DomainNet,SaitoKSDS19MME}, which consists of 126 classes in four domains (Clipart, Painting, Real, and Sketch), over all 12 ordered transfers among the domains.
Following the experimental protocol of AdaContrast~\citep{ChenWDE22AdaContrast}, we insert a linear bottleneck of 256 dimensions into ResNet-50 GN, and for each source domain, we train the source models from the ImageNet-pretrained checkpoints.
As Table~\ref{tab:domainnet} reports, \wcw\ improves every baseline on both backbones by 1.4 to 3.5 points and achieves the highest average accuracy among the plug-ins in every row.}

\begin{table}[!htb]
\centering
\caption{\rev{Top-1 accuracy (\%) on DomainNet-126, averaged over the 12 transfers.}}
\label{tab:domainnet}
{
\begin{tabular}{@{}lcccc>{\columncolor{wcwrow}[\tabcolsep][0pt]}c@{}}
\toprule
Method & Baseline & +TCA & +NEO & +MixTTA & +\wcw \\
\midrule
\multicolumn{5}{@{}l}{\textit{ResNet-50 GN}} & \\
Source & $60.5_{\pm 0.0}$ & $61.9_{\pm 0.0}$ & $62.0_{\pm 0.0}$ & \textemdash & $\mathbf{63.6}_{\pm 0.0}$ \\
SAR & $60.7_{\pm 0.0}$ & $62.1_{\pm 0.0}$ & $62.2_{\pm 0.0}$ & $60.7_{\pm 0.0}$ & $\mathbf{63.9}_{\pm 0.0}$ \\
DeYO & $61.7_{\pm 0.0}$ & $63.0_{\pm 0.0}$ & $63.0_{\pm 0.0}$ & $61.8_{\pm 0.1}$ & $\mathbf{64.4}_{\pm 0.1}$ \\
ReCAP & $60.9_{\pm 0.1}$ & $62.3_{\pm 0.1}$ & $62.3_{\pm 0.0}$ & $60.8_{\pm 0.1}$ & $\mathbf{64.1}_{\pm 0.1}$ \\
\midrule
\multicolumn{5}{@{}l}{\textit{ViT-B/16}} & \\
Source & $72.5_{\pm 0.0}$ & $74.1_{\pm 0.0}$ & $73.5_{\pm 0.0}$ & \textemdash & $\mathbf{74.4}_{\pm 0.0}$ \\
SAR & $70.9_{\pm 0.0}$ & $72.9_{\pm 0.0}$ & $72.8_{\pm 0.0}$ & $71.4_{\pm 0.0}$ & $\mathbf{74.4}_{\pm 0.0}$ \\
DeYO & $73.5_{\pm 0.1}$ & $74.3_{\pm 0.1}$ & $74.1_{\pm 0.1}$ & $72.3_{\pm 0.0}$ & $\mathbf{74.9}_{\pm 0.0}$ \\
ReCAP & $73.3_{\pm 0.0}$ & $74.1_{\pm 0.0}$ & $73.9_{\pm 0.0}$ & $72.0_{\pm 0.1}$ & $\mathbf{74.8}_{\pm 0.1}$ \\
\bottomrule
\end{tabular}}
\end{table}

\FloatBarrier

\section{\rev{Results across severity levels}}
\label{app:severity}
\rev{
To investigate how the gain of \wcw\ depends on the strength of the domain shift, we repeat the evaluation on the mild scenario at severity levels 1 to 5 for the frozen source model, SAR, DeYO, and ReCAP on both backbones.
As Table~\ref{tab:severity} reports, \wcw\ improves the accuracy at every severity level, and the gain increases monotonically with the severity.
For example, for SAR, it grows from 1.3 to 10.0 points on ResNet-50 GN and from 1.3 to 3.9 points on ViT-B/16.
For DeYO and ReCAP on ResNet-50 GN, it grows from 0.5 to 6.4 points and from 0.3 to 5.4 points, respectively.
On ViT-B/16, the gain for these two methods is only 0.1 points at level 1 and reaches 1.7 and 1.3 points at level 5.
The same trend holds for the frozen source model, where the gain grows from 1.1 to 5.0 points on ResNet-50 GN and from 2.7 to 5.5 points on ViT-B/16.
These results indicate that the gain of \wcw\ grows with the strength of the domain shift.}

\begin{table}[!htb]
\centering
\small
\caption{\rev{Top-1 accuracy (\%) at severity levels 1 to 5 of ImageNet-C.}}
\label{tab:severity}
{
\setlength{\tabcolsep}{5pt}%
\begin{tabular}{@{}llccccc@{}}
\toprule
\multirow{2}{*}[-0.5\cmidruleht]{Backbone} & \multirow{2}{*}[-0.5\cmidruleht]{Method} & \multicolumn{5}{c}{Severity level} \\
\cmidrule(l){3-7}
 & & 1 & 2 & 3 & 4 & 5 \\
\midrule
\multirow{8}{*}[-1.5\cmidruleht]{ResNet-50 GN} & Source & 69.3 & 61.8 & 54.4 & 43.4 & 31.4 \\
& \cellcolor{wcwrow}+\wcw & \cellcolor{wcwrow}70.4 ($+$1.1) & \cellcolor{wcwrow}63.7 ($+$1.9) & \cellcolor{wcwrow}57.2 ($+$2.9) & \cellcolor{wcwrow}47.7 ($+$4.2) & \wcwlast{36.4 ($+$5.0)} \\
\cmidrule(l){2-7}
& SAR & 70.5 & 64.0 & 57.8 & 48.8 & 36.7 \\
& \cellcolor{wcwrow}+\wcw & \cellcolor{wcwrow}71.8 ($+$1.3) & \cellcolor{wcwrow}66.5 ($+$2.5) & \cellcolor{wcwrow}62.0 ($+$4.2) & \cellcolor{wcwrow}55.1 ($+$6.2) & \wcwlast{46.7 ($+$10.0)} \\
\cmidrule(l){2-7}
& DeYO & 72.7 & 67.4 & 62.6 & 55.0 & 45.2 \\
& \cellcolor{wcwrow}+\wcw & \cellcolor{wcwrow}73.2 ($+$0.5) & \cellcolor{wcwrow}68.8 ($+$1.4) & \cellcolor{wcwrow}65.0 ($+$2.4) & \cellcolor{wcwrow}59.0 ($+$4.0) & \wcwlast{51.6 ($+$6.4)} \\
\cmidrule(l){2-7}
& ReCAP & 72.9 & 67.8 & 63.2 & 56.1 & 46.4 \\
& \cellcolor{wcwrow}+\wcw & \cellcolor{wcwrow}73.2 ($+$0.3) & \cellcolor{wcwrow}68.8 ($+$1.0) & \cellcolor{wcwrow}65.1 ($+$1.9) & \cellcolor{wcwrow}59.1 ($+$3.1) & \wcwlast{51.8 ($+$5.4)} \\
\midrule
\multirow{8}{*}[-1.5\cmidruleht]{ViT-B/16} & Source & 68.0 & 59.9 & 54.3 & 44.4 & 31.6 \\
& \cellcolor{wcwrow}+\wcw & \cellcolor{wcwrow}70.7 ($+$2.7) & \cellcolor{wcwrow}63.4 ($+$3.5) & \cellcolor{wcwrow}58.3 ($+$4.0) & \cellcolor{wcwrow}49.1 ($+$4.8) & \wcwlast{37.1 ($+$5.5)} \\
\cmidrule(l){2-7}
& SAR & 75.7 & 71.8 & 69.3 & 64.2 & 56.8 \\
& \cellcolor{wcwrow}+\wcw & \cellcolor{wcwrow}77.1 ($+$1.3) & \cellcolor{wcwrow}73.6 ($+$1.8) & \cellcolor{wcwrow}71.4 ($+$2.1) & \cellcolor{wcwrow}66.9 ($+$2.7) & \wcwlast{60.7 ($+$3.9)} \\
\cmidrule(l){2-7}
& DeYO & 79.0 & 76.1 & 74.2 & 70.3 & 64.3 \\
& \cellcolor{wcwrow}+\wcw & \cellcolor{wcwrow}79.1 ($+$0.1) & \cellcolor{wcwrow}76.4 ($+$0.4) & \cellcolor{wcwrow}74.7 ($+$0.5) & \cellcolor{wcwrow}71.0 ($+$0.8) & \wcwlast{66.0 ($+$1.7)} \\
\cmidrule(l){2-7}
& ReCAP & 78.8 & 75.8 & 73.8 & 69.8 & 64.0 \\
& \cellcolor{wcwrow}+\wcw & \cellcolor{wcwrow}78.9 ($+$0.1) & \cellcolor{wcwrow}76.1 ($+$0.3) & \cellcolor{wcwrow}74.3 ($+$0.5) & \cellcolor{wcwrow}70.6 ($+$0.7) & \wcwlast{65.3 ($+$1.3)} \\
\bottomrule
\end{tabular}}
\end{table}


\section{Computational cost}
\label{app:cost}
\rev{Table~\ref{tab:cost} reports the throughput and the peak GPU memory of SAR, DeYO, and ReCAP with each plug-in on both backbones.}
Each configuration is run three times over the 50,000 images of the Gaussian noise corruption of ImageNet-C at severity 5 in the mild scenario on a single NVIDIA RTX A6000. The throughput is the number of images per second over the whole stream, including data loading and the memory is the peak usage of the process reported by \texttt{nvidia-smi} at intervals of 0.5 seconds.
\rev{As reported in Table~\ref{tab:cost}, \wcw\ lowers the throughput by less than 1\% on ViT-B/16, which is comparable to TCA and NEO and less than MixTTA (2.4 to 2.5\%).
On ResNet-50 GN, \wcw\ lowers the throughput by 7.4 to 10.2\%, which is about a quarter of that of MixTTA (40.9 to 43.4\%).
In addition, \wcw\ raises the peak memory by 0.12 to 0.19\,GiB, whereas TCA raises it by 0.9 to 2.8\,GiB and MixTTA by 0.3 to 2.3\,GiB.
These results suggest that the additional cost of \wcw\ is acceptable in practice.}
\begin{table}[!htb]
\centering
\small
\caption{\rev{Throughput (images/s) and peak GPU memory (GiB) of the plug-ins.}}
\label{tab:cost}
{
\begin{tabular}{@{}lcccc@{}}
\toprule
\multirow{2}{*}[-0.5\cmidruleht]{Method} & \multicolumn{2}{c}{ResNet-50 GN} & \multicolumn{2}{c}{ViT-B/16} \\
\cmidrule(lr){2-3}\cmidrule(l){4-5}
 & Throughput & Memory & Throughput & Memory \\
\midrule
SAR & 238.3 & 6.61 & 97.1 & 7.04 \\
+TCA & 236.8 ($-$0.6\%) & 9.29 ($+$40.5\%) & 96.3 ($-$0.8\%) & 8.12 ($+$15.5\%) \\
+NEO & 236.8 ($-$0.6\%) & 6.70 ($+$1.4\%) & 97.2 ($+$0.1\%) & 7.18 ($+$2.1\%) \\
+MixTTA & 134.9 ($-$43.4\%) & 8.07 ($+$22.2\%) & 94.8 ($-$2.4\%) & 7.36 ($+$4.6\%) \\
\rowcolor{wcwrow} \wcwfirst{+\wcw} & 220.7 ($-$7.4\%) & 6.80 ($+$2.9\%) & 96.9 ($-$0.2\%) & \wcwlast{7.16 ($+$1.7\%)} \\
\midrule
DeYO & 330.8 & 6.72 & 130.1 & 7.44 \\
+TCA & 327.2 ($-$1.1\%) & 9.51 ($+$41.4\%) & 129.9 ($-$0.2\%) & 8.53 ($+$14.6\%) \\
+NEO & 326.0 ($-$1.5\%) & 6.82 ($+$1.4\%) & 129.9 ($-$0.2\%) & 7.44 ($+$0.0\%) \\
+MixTTA & 193.3 ($-$41.6\%) & 9.00 ($+$33.9\%) & 127.0 ($-$2.4\%) & 7.76 ($+$4.2\%) \\
\rowcolor{wcwrow} \wcwfirst{+\wcw} & 297.2 ($-$10.2\%) & 6.91 ($+$2.8\%) & 129.4 ($-$0.5\%) & \wcwlast{7.57 ($+$1.7\%)} \\
\midrule
ReCAP & 323.9 & 6.98 & 129.1 & 7.37 \\
+TCA & 322.3 ($-$0.5\%) & 9.76 ($+$39.8\%) & 128.7 ($-$0.3\%) & 8.27 ($+$12.2\%) \\
+NEO & 320.7 ($-$1.0\%) & 7.04 ($+$0.9\%) & 129.0 ($-$0.1\%) & 7.37 ($+$0.0\%) \\
+MixTTA & 191.4 ($-$40.9\%) & 9.25 ($+$32.5\%) & 125.9 ($-$2.5\%) & 7.68 ($+$4.2\%) \\
\rowcolor{wcwrow} \wcwfirst{+\wcw} & 292.4 ($-$9.7\%) & 7.14 ($+$2.3\%) & 128.3 ($-$0.6\%) & \wcwlast{7.50 ($+$1.8\%)} \\
\bottomrule
\end{tabular}}
\end{table}

\FloatBarrier

\section{Pseudo-labels versus ground-truth labels in the within-class statistics}
\label{app:gt-label}
\wcw\ estimates the class-averaged within-class covariance from the predictions of the model.
To examine the influence of approximating the true covariance $\Sw$ with its estimate $\hSw$, we replace the predicted labels in the class sums of Eq.~\eqref{eq:estimator} with the ground-truth labels of each batch \rev{and measure the retained gain ratio: the gain of \wcw\ over the base method with pseudo-labels, divided by the gain with ground-truth labels.
As Table~\ref{tab:gt-label} reports, the pseudo-labels retain 81 to 99\% of the gain obtained with ground-truth labels in both the mild and the wild scenarios.
Notably, even for the frozen backbone, whose pseudo-labels are the least accurate (31.4\% on ResNet-50 GN and 31.6\% on ViT-B/16), they retain 90 to 95\% of the gain obtained with ground-truth labels.}
\rev{These results suggest} that whitening with $\hSw$ performs comparably to whitening with $\Sw$\rev{, regardless of the adaptation scenario, and that \wcw\ remains robust even when the pseudo-labels are severely noisy}.
\begin{table}[!htb]
\centering
\caption{\rev{Retained gain ratio.}}
\label{tab:gt-label}
{
\begin{tabular}{@{}llcccc@{}}
\toprule
Backbone & Method & Mild & Label shifts & Batch size 1 & Mixed shifts \\
\midrule
\multirow{4}{*}{ResNet-50 GN} & Source & 91\% & 90\% & 91\% & 90\% \\
& SAR & 96\% & 97\% & 98\% & 96\% \\
& DeYO & 96\% & 97\% & 99\% & 96\% \\
& ReCAP & 96\% & 97\% & 99\% & 91\% \\
\midrule
\multirow{4}{*}{ViT-B/16} & Source & 93\% & 94\% & 94\% & 95\% \\
& SAR & 93\% & 94\% & 91\% & 87\% \\
& DeYO & 89\% & 85\% & 91\% & 88\% \\
& ReCAP & 81\% & 81\% & 90\% & 85\% \\
\bottomrule
\end{tabular}}
\end{table}

\FloatBarrier

\section{Implementation details}
\label{app:protocol}
Since $\hSw$ can be rank deficient early in the stream, the operator $\hat T$ is kept as the identity until both 24 batches have been processed and the number of accumulated samples $N$ reaches twice the feature dimension $D$.
The operator $\hat T$ is recomputed from the accumulated sums every 10 batches by a symmetric eigendecomposition.
The regularizer $\varepsilon$ is set to 0.01 times the mean eigenvalue of $\hSw$ so that it scales with the features. The factor $\gamma$ is the mean feature norm of the batch before the transformation divided by that after it, so that the transformation changes the shape of the features but not their overall scale.
All other hyperparameters are inherited from the published settings of each method and are not tuned for \wcw.
Table~\ref{tab:hparams} lists them.
\rev{The effect of the warm-up length and the refresh period of \wcw\ is analyzed in Appendix~\ref{app:hparam-analysis}.}
\begin{table}[!htb]
\centering
\small
\setlength{\tabcolsep}{5pt}
\caption{\label{tab:hparams}Hyperparameters. $C$ is the number of classes and $D$ the feature dimension (768 for ViT-B/16 and 2048 for ResNet-50 GN); values that differ between the backbones are given as ViT / ResNet.}
\begin{tabular}{@{}lp{0.56\linewidth}@{}}
\toprule
Setting & Value \\
\midrule
\multicolumn{2}{@{}l}{\textit{General}} \\
Optimizer & SGD with momentum 0.9 \\
Batch size & 64; 1 in the batch-size-1 scenario \\
Learning rate & $1\times10^{-3}$ / $2.5\times10^{-4}$ \\
Learning rate at batch size 1 & $3.1\times10^{-5}$ / $1.6\times10^{-5}$ \\
\midrule
\multicolumn{2}{@{}l}{\textit{SAR}} \\
Entropy threshold $E_0$ & $0.4\ln C$ \\
Recovery threshold $e_m$ & 0.2 \\
\midrule
\multicolumn{2}{@{}l}{\textit{DeYO}} \\
Entropy threshold & $0.5\ln C$ \\
Reweighting margin $\mathrm{Ent}_0$ & $0.4\ln C$ \\
PLPD threshold & 0.2, with $4\times4$ patch shuffling \\
\midrule
\multicolumn{2}{@{}l}{\textit{ReCAP}} \\
Regional-entropy threshold $\tau_{\mathrm{RE}}$ & $1.0\ln C$ / $0.8\ln C$ \\
Reference entropy $L_0$ & $1.0\ln C$ / $0.8\ln C$ \\
Reweighting threshold & 1.5 / 3.0 \\
\midrule
\multicolumn{2}{@{}l}{\textit{TCA}} \\
Supports per pseudo-class $K$ & 100 \\
CORAL iterations and step size & 20 and $10^{-3}$ \\
\midrule
\multicolumn{2}{@{}l}{\textit{MixTTA}} \\
Rank $r$  & 4 \\
Spectral projection strength $\eta$ & 0.9 \\
\midrule
\multicolumn{2}{@{}l}{\textit{WCW}} \\
Warm-up & identity for the first 24 batches and while $N<2D$ \\
Refresh of $\hat T$ & every 10 batches \\
Regularizer $\varepsilon$ & $0.01$ times the mean eigenvalue of $\hSw$ \\
Scale $\gamma$ & ratio of the mean feature norms of the batch before and after the transformation \\
\bottomrule
\end{tabular}
\end{table}

\FloatBarrier

\section{\rev{Hyperparameter analysis}}
\label{app:hparam-analysis}
\rev{To investigate the effect of the hyperparameters of \wcw, we evaluate \wcw\ applied to DeYO with varying warm-up lengths and refresh periods (Appendix~\ref{app:protocol}) in the mild scenario of ImageNet-C.}

\paragraph{\rev{Warm-up length.}}
\rev{As Table~\ref{tab:warmup} reports, every warm-up length improves over DeYO without \wcw.
Doubling the default length to 48 batches changes the accuracy by at most 0.2 points, whereas a warm-up of 192 batches lowers it by 0.7 points on ViT-B/16 and by 2.1 points on ResNet-50 GN, since the operator is then applied to a smaller part of the stream.}

\paragraph{\rev{Refresh period.}}
\rev{Table~\ref{tab:refresh} reports the accuracy for varying refresh periods, together with the throughput under the protocol of Appendix~\ref{app:cost} and the retained gain ratio defined in Appendix~\ref{app:gt-label}.
The accuracy is nearly identical for periods of 1 to 10 batches (within 0.2 points) and stays within 0.3 points of the default at a period of 50 batches.
In contrast, the throughput depends strongly on the period: refreshing $\hat T$ at every batch lowers the throughput of DeYO from 130.1 to 122.7 images/s on ViT-B/16 and from 330.8 to 167.7 images/s on ResNet-50 GN, whereas a period of 50 batches raises the throughput on ResNet-50 GN from 297.2 images/s at the default period to 322.5 images/s, so the computational overhead of \wcw\ can be traded off against a small loss in accuracy.
The retained gain ratio also increases with the period, from 59\% and 76\% at a period of 1 batch to 89\% and 96\% at the default period.
This indicates that a more frequent refresh is beneficial with ground-truth labels but brings no further gain with pseudo-labels.
Taken together, the default period of 10 batches balances the accuracy, the throughput, and the robustness to the errors of the pseudo-labels.}

\begin{table}[!t]
\centering
\caption{\rev{Top-1 accuracy (\%) of DeYO with \wcw\ for varying warm-up lengths.}}
\label{tab:warmup}
{
\begin{tabular}{@{}lccccc@{}}
\toprule
\multirow{2}{*}[-0.5\cmidruleht]{Backbone} & \multirow{2}{*}[-0.5\cmidruleht]{DeYO} & \multicolumn{4}{c}{Warm-up length (batches)} \\
\cmidrule(l){3-6}
 & & 24 (default) & 48 & 96 & 192 \\
\midrule
ResNet-50 GN & $45.2_{\pm 0.3}$ & $51.6_{\pm 0.0}$ & $51.6_{\pm 0.0}$ & $51.0_{\pm 0.0}$ & $49.5_{\pm 0.0}$ \\
ViT-B/16 & $64.3_{\pm 0.3}$ & $66.0_{\pm 0.0}$ & $65.8_{\pm 0.1}$ & $65.6_{\pm 0.1}$ & $65.3_{\pm 0.0}$ \\
\bottomrule
\end{tabular}}
\end{table}

\begin{table}[!t]
\centering
\caption{\rev{Top-1 accuracy (\%), throughput (images/s), and retained gain ratio of DeYO with \wcw\ for varying refresh periods.}}
\label{tab:refresh}
{
\begin{tabular}{@{}llccccc@{}}
\toprule
\multirow{2}{*}[-0.5\cmidruleht]{Backbone} & & \multirow{2}{*}[-0.5\cmidruleht]{DeYO} & \multicolumn{4}{c}{Refresh period (batches)} \\
\cmidrule(l){4-7}
 & & & 1 & 5 & 10 (default) & 50 \\
\midrule
\multirow{3}{*}{ResNet-50 GN} & Accuracy & $45.2_{\pm 0.3}$ & $51.8_{\pm 0.0}$ & $51.7_{\pm 0.0}$ & $51.6_{\pm 0.0}$ & $51.4_{\pm 0.1}$ \\
& Throughput & 330.8 & 167.7 & 275.6 & 297.2 & 322.5 \\
& Retained gain & \textemdash & 76\% & 93\% & 96\% & 98\% \\
\midrule
\multirow{3}{*}{ViT-B/16} & Accuracy & $64.3_{\pm 0.3}$ & $66.0_{\pm 0.1}$ & $66.0_{\pm 0.0}$ & $66.0_{\pm 0.0}$ & $65.8_{\pm 0.1}$ \\
& Throughput & 130.1 & 122.7 & 128.9 & 129.4 & 131.1 \\
& Retained gain & \textemdash & 59\% & 82\% & 89\% & 95\% \\
\bottomrule
\end{tabular}}
\end{table}

\FloatBarrier

\section{Interpolation between within-class and total whitening}
\label{app:alpha}
\begin{figure}[!htb]
\centering
\includegraphics[width=0.85\linewidth]{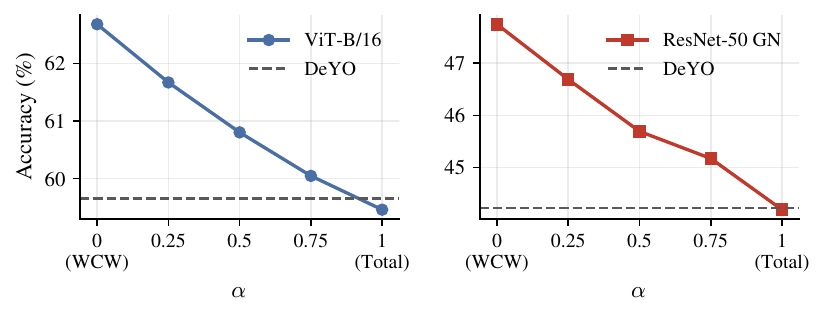}
\caption{\textbf{Accuracy on ImageNet-R against $\alpha$ of $T_\alpha$.} Here, $\alpha=0$ corresponds to \wcw\ and $\alpha=1$ to Total. The dashed line is the accuracy of DeYO without whitening.}
\label{fig:alpha}
\end{figure}

Figure~\ref{fig:alpha} reports the accuracy of DeYO combined with $T_\alpha$ on ImageNet-R, whose class frequencies are imbalanced, for $\alpha\in\{0,0.25,0.5,0.75,1\}$.
The accuracy decreases monotonically with $\alpha$ on both backbones, from 62.7 to 59.5 on ViT-B/16 and from 47.8 to 44.2 on ResNet-50 GN.
Since no intermediate value of $\alpha$ improves the accuracy over within-class whitening ($\alpha=0$), we conclude that including the class-mean covariance in the whitening operator degrades the adaptation performance under an imbalanced class distribution such as that of ImageNet-R.

\FloatBarrier

\section{Spectral flatness of all corruptions}
\label{app:flatness}
\begin{figure}[!ht]
\centering
\includegraphics[width=0.9\linewidth]{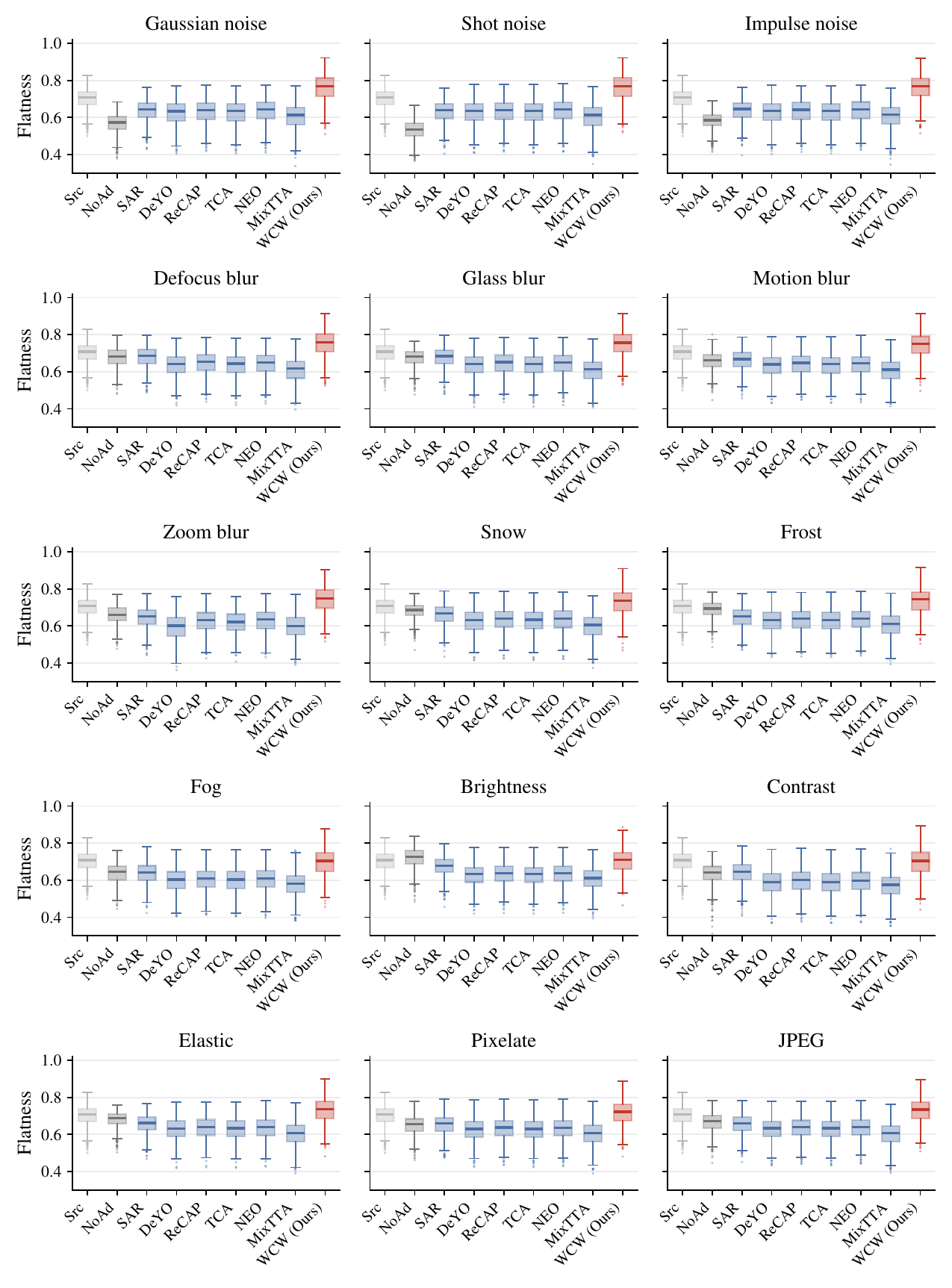}
\caption{\textbf{Spectral flatness of the covariance of each class for the 15 ImageNet-C corruptions (ViT-B/16).}
Each panel follows the format of Figure~\ref{fig:intro}; Src and NoAd abbreviate Source and No Adapt.}
\label{fig:flatness-grid}
\end{figure}

Figure~\ref{fig:flatness-grid} repeats the measurement of Figure~\ref{fig:intro} for every ImageNet-C corruption on ViT-B/16.

\FloatBarrier

\section{Per-corruption adaptation results}
\label{app:detailed}
Tables~\ref{tab:corr-normal}--\ref{tab:corr-bs1} report the per-corruption accuracies for the three ImageNet-C adaptation scenarios that have a corruption axis.
\begin{table}[p]
\centering
\caption{\label{tab:corr-normal}ImageNet-C, mild scenario: top-1 accuracy (\%) per corruption for ResNet-50 GN (top) and ViT-B/16 (bottom).}
\setlength{\tabcolsep}{2pt}
\resizebox{\textwidth}{!}{%
\begin{tabular}{@{}lcccccccccccccccc@{}}
\toprule
\multirow{2}{*}[-0.5\cmidruleht]{Method} & \multicolumn{3}{c}{Noise} & \multicolumn{4}{c}{Blur} & \multicolumn{4}{c}{Weather} & \multicolumn{4}{c}{Digital} & \multirow{2}{*}[-0.5\cmidruleht]{Avg.} \\
\cmidrule(lr){2-4}\cmidrule(lr){5-8}\cmidrule(lr){9-12}\cmidrule(lr){13-16}
 & Gauss. & Shot & Impulse & Defocus & Glass & Motion & Zoom & Snow & Frost & Fog & Brit. & Contr. & Elastic & Pixel & JPEG & \\
\midrule
\multicolumn{17}{@{}l}{\textit{ResNet-50 GN}} \\
Source & $22.1_{\pm 0.0}$ & $23.0_{\pm 0.0}$ & $22.0_{\pm 0.0}$ & $19.8_{\pm 0.0}$ & $11.4_{\pm 0.0}$ & $21.5_{\pm 0.0}$ & $25.0_{\pm 0.0}$ & $40.3_{\pm 0.0}$ & $47.0_{\pm 0.0}$ & $34.0_{\pm 0.0}$ & $68.8_{\pm 0.0}$ & $36.2_{\pm 0.0}$ & $18.5_{\pm 0.0}$ & $29.2_{\pm 0.0}$ & $52.6_{\pm 0.0}$ & $31.4_{\pm 0.0}$ \\
+TCA & $22.9_{\pm 0.0}$ & $23.6_{\pm 0.0}$ & $22.7_{\pm 0.0}$ & $20.3_{\pm 0.0}$ & $12.1_{\pm 0.0}$ & $22.8_{\pm 0.0}$ & $25.8_{\pm 0.0}$ & $41.6_{\pm 0.0}$ & $47.5_{\pm 0.0}$ & $39.0_{\pm 0.0}$ & $69.1_{\pm 0.0}$ & $37.6_{\pm 0.0}$ & $20.4_{\pm 0.0}$ & $29.7_{\pm 0.0}$ & $52.9_{\pm 0.0}$ & $32.5_{\pm 0.0}$ \\
+NEO & $24.3_{\pm 0.0}$ & \rev{$25.1_{\pm 0.0}$} & \rev{$24.5_{\pm 0.0}$} & $22.0_{\pm 0.0}$ & $13.1_{\pm 0.0}$ & $24.2_{\pm 0.0}$ & $27.1_{\pm 0.0}$ & $42.8_{\pm 0.0}$ & $48.8_{\pm 0.0}$ & \rev{$48.1_{\pm 0.0}$} & \rev{$69.2_{\pm 0.0}$} & $38.7_{\pm 0.0}$ & \rev{$21.7_{\pm 0.0}$} & $31.3_{\pm 0.0}$ & $53.7_{\pm 0.0}$ & $34.3_{\pm 0.0}$ \\
+MixTTA & \textemdash & \textemdash & \textemdash & \textemdash & \textemdash & \textemdash & \textemdash & \textemdash & \textemdash & \textemdash & \textemdash & \textemdash & \textemdash & \textemdash & \textemdash & \textemdash \\
\rowcolor{wcwrow} \wcwfirst{+WCW} & $\mathbf{26.2}_{\pm 0.0}$ & $\mathbf{27.0}_{\pm 0.0}$ & $\mathbf{26.2}_{\pm 0.0}$ & $\mathbf{23.2}_{\pm 0.0}$ & $\mathbf{14.9}_{\pm 0.0}$ & $\mathbf{26.6}_{\pm 0.0}$ & $\mathbf{29.8}_{\pm 0.0}$ & $\mathbf{45.7}_{\pm 0.0}$ & $\mathbf{50.3}_{\pm 0.1}$ & $\mathbf{49.1}_{\pm 0.0}$ & $\mathbf{69.7}_{\pm 0.0}$ & $\mathbf{42.1}_{\pm 0.0}$ & $\mathbf{26.7}_{\pm 0.1}$ & $\mathbf{33.4}_{\pm 0.1}$ & $\mathbf{55.4}_{\pm 0.1}$ & \wcwlast{$\mathbf{36.4}_{\pm 0.0}$} \\
\midrule
SAR & $32.1_{\pm 0.3}$ & $34.0_{\pm 0.1}$ & $33.2_{\pm 0.3}$ & $18.5_{\pm 0.2}$ & $18.5_{\pm 0.5}$ & $30.4_{\pm 0.4}$ & $30.5_{\pm 0.4}$ & $42.4_{\pm 0.3}$ & $43.4_{\pm 0.1}$ & $33.3_{\pm 17.7}$ & $70.3_{\pm 0.0}$ & $44.0_{\pm 0.0}$ & $15.5_{\pm 0.5}$ & $49.0_{\pm 0.1}$ & $55.3_{\pm 0.0}$ & $36.7_{\pm 1.3}$ \\
+TCA & $32.6_{\pm 0.3}$ & $34.5_{\pm 0.1}$ & $33.7_{\pm 0.3}$ & $19.3_{\pm 0.2}$ & $19.2_{\pm 0.6}$ & $31.2_{\pm 0.4}$ & $31.5_{\pm 0.4}$ & $44.4_{\pm 0.2}$ & $44.4_{\pm 0.1}$ & $47.5_{\pm 1.1}$ & $70.5_{\pm 0.0}$ & $44.6_{\pm 0.0}$ & $18.3_{\pm 0.3}$ & $49.6_{\pm 0.1}$ & $55.6_{\pm 0.0}$ & $38.5_{\pm 0.1}$ \\
+NEO & \rev{$34.6_{\pm 0.2}$} & \rev{$36.4_{\pm 0.2}$} & \rev{$35.9_{\pm 0.1}$} & \rev{$24.7_{\pm 0.1}$} & \rev{$24.3_{\pm 0.3}$} & $33.6_{\pm 0.1}$ & \rev{$35.0_{\pm 0.1}$} & \rev{$48.1_{\pm 0.1}$} & \rev{$46.3_{\pm 0.2}$} & \rev{$51.6_{\pm 0.3}$} & \rev{$70.7_{\pm 0.0}$} & \rev{$46.0_{\pm 0.0}$} & \rev{$35.8_{\pm 0.2}$} & \rev{$50.8_{\pm 0.1}$} & \rev{$56.6_{\pm 0.1}$} & \rev{$42.0_{\pm 0.1}$} \\
+MixTTA & $33.7_{\pm 0.4}$ & $36.0_{\pm 0.5}$ & $34.9_{\pm 0.2}$ & $18.8_{\pm 0.1}$ & $20.3_{\pm 0.2}$ & $31.5_{\pm 0.2}$ & $31.9_{\pm 0.3}$ & $41.8_{\pm 0.5}$ & $43.6_{\pm 0.5}$ & $34.6_{\pm 17.1}$ & $70.5_{\pm 0.1}$ & $44.4_{\pm 0.2}$ & $13.9_{\pm 0.4}$ & $50.5_{\pm 0.1}$ & $55.5_{\pm 0.0}$ & $37.5_{\pm 1.3}$ \\
\rowcolor{wcwrow} \wcwfirst{+WCW} & $\mathbf{39.0}_{\pm 0.1}$ & $\mathbf{40.5}_{\pm 0.2}$ & $\mathbf{39.8}_{\pm 0.0}$ & $\mathbf{32.1}_{\pm 0.1}$ & $\mathbf{31.1}_{\pm 0.1}$ & $\mathbf{38.4}_{\pm 0.1}$ & $\mathbf{41.5}_{\pm 0.0}$ & $\mathbf{51.4}_{\pm 0.1}$ & $\mathbf{51.5}_{\pm 0.2}$ & $\mathbf{55.2}_{\pm 0.1}$ & $\mathbf{71.8}_{\pm 0.0}$ & $\mathbf{50.5}_{\pm 0.1}$ & $\mathbf{43.3}_{\pm 0.2}$ & $\mathbf{55.8}_{\pm 0.0}$ & $\mathbf{58.6}_{\pm 0.0}$ & \wcwlast{$\mathbf{46.7}_{\pm 0.0}$} \\
\midrule
DeYO & $40.8_{\pm 0.2}$ & $42.9_{\pm 0.1}$ & $41.9_{\pm 0.1}$ & $21.9_{\pm 0.1}$ & $23.9_{\pm 0.1}$ & $38.3_{\pm 0.0}$ & $34.2_{\pm 4.1}$ & $50.6_{\pm 0.3}$ & $49.1_{\pm 0.1}$ & $55.8_{\pm 0.2}$ & $72.9_{\pm 0.1}$ & $50.0_{\pm 0.1}$ & $42.0_{\pm 0.3}$ & $56.0_{\pm 0.2}$ & $57.9_{\pm 0.0}$ & $45.2_{\pm 0.3}$ \\
+TCA & $41.0_{\pm 0.3}$ & $43.0_{\pm 0.2}$ & $42.1_{\pm 0.1}$ & $22.9_{\pm 0.1}$ & $24.6_{\pm 0.1}$ & $38.7_{\pm 0.0}$ & $35.9_{\pm 3.3}$ & $51.4_{\pm 0.2}$ & $49.7_{\pm 0.1}$ & $57.1_{\pm 0.1}$ & $72.9_{\pm 0.1}$ & $50.4_{\pm 0.1}$ & $42.8_{\pm 0.3}$ & $56.6_{\pm 0.1}$ & $58.2_{\pm 0.1}$ & $45.8_{\pm 0.2}$ \\
+NEO & \rev{$42.7_{\pm 0.2}$} & \rev{$44.4_{\pm 0.1}$} & \rev{$43.8_{\pm 0.1}$} & \rev{$33.4_{\pm 0.1}$} & \rev{$31.4_{\pm 0.2}$} & \rev{$41.4_{\pm 0.1}$} & \rev{$43.3_{\pm 0.1}$} & \rev{$53.6_{\pm 0.1}$} & \rev{$51.9_{\pm 0.0}$} & \rev{$58.9_{\pm 0.2}$} & \rev{$73.1_{\pm 0.1}$} & \rev{$52.3_{\pm 0.1}$} & \rev{$47.9_{\pm 0.0}$} & \rev{$58.2_{\pm 0.1}$} & \rev{$59.2_{\pm 0.1}$} & \rev{$49.0_{\pm 0.0}$} \\
+MixTTA & $42.9_{\pm 0.4}$ & $44.9_{\pm 0.3}$ & $44.1_{\pm 0.5}$ & $23.7_{\pm 0.3}$ & $25.2_{\pm 0.1}$ & $40.4_{\pm 0.2}$ & $36.3_{\pm 1.3}$ & $52.4_{\pm 0.1}$ & $50.5_{\pm 0.4}$ & $20.2_{\pm 26.9}$ & \rev{$\mathbf{73.2}_{\pm 0.1}$} & $51.1_{\pm 0.2}$ & $46.0_{\pm 0.4}$ & $57.8_{\pm 0.2}$ & $58.0_{\pm 0.1}$ & $44.4_{\pm 1.8}$ \\
\rowcolor{wcwrow} \wcwfirst{+WCW} & $\mathbf{44.4}_{\pm 0.1}$ & $\mathbf{46.1}_{\pm 0.2}$ & $\mathbf{45.5}_{\pm 0.2}$ & $\mathbf{36.1}_{\pm 0.2}$ & $\mathbf{35.8}_{\pm 0.3}$ & $\mathbf{44.8}_{\pm 0.1}$ & $\mathbf{48.5}_{\pm 0.1}$ & $\mathbf{55.3}_{\pm 0.1}$ & $\mathbf{54.2}_{\pm 0.1}$ & \rev{$\mathbf{60.4}_{\pm 0.2}$} & $73.0_{\pm 0.0}$ & $\mathbf{54.9}_{\pm 0.1}$ & $\mathbf{53.2}_{\pm 0.1}$ & $\mathbf{61.0}_{\pm 0.0}$ & $\mathbf{61.1}_{\pm 0.1}$ & \wcwlast{$\mathbf{51.6}_{\pm 0.0}$} \\
\midrule
ReCAP & $41.8_{\pm 0.1}$ & $43.6_{\pm 0.1}$ & $43.0_{\pm 0.1}$ & $24.4_{\pm 0.6}$ & $25.4_{\pm 0.4}$ & $40.2_{\pm 0.3}$ & $40.7_{\pm 0.2}$ & $51.9_{\pm 0.2}$ & $50.4_{\pm 0.0}$ & $57.0_{\pm 0.3}$ & $73.1_{\pm 0.0}$ & $51.0_{\pm 0.2}$ & $37.9_{\pm 9.7}$ & $57.2_{\pm 0.2}$ & $58.4_{\pm 0.1}$ & $46.4_{\pm 0.6}$ \\
+TCA & $42.1_{\pm 0.1}$ & $43.8_{\pm 0.1}$ & $43.2_{\pm 0.2}$ & $25.5_{\pm 0.4}$ & $26.2_{\pm 0.3}$ & $40.6_{\pm 0.3}$ & $41.7_{\pm 0.2}$ & $52.5_{\pm 0.1}$ & $50.7_{\pm 0.1}$ & $58.1_{\pm 0.2}$ & $73.1_{\pm 0.0}$ & $51.3_{\pm 0.1}$ & $39.1_{\pm 8.8}$ & $57.6_{\pm 0.1}$ & $58.7_{\pm 0.1}$ & $47.0_{\pm 0.6}$ \\
+NEO & \rev{$43.1_{\pm 0.1}$} & \rev{$44.9_{\pm 0.1}$} & \rev{$44.4_{\pm 0.1}$} & \rev{$34.2_{\pm 0.2}$} & \rev{$32.3_{\pm 0.3}$} & \rev{$42.3_{\pm 0.1}$} & \rev{$44.5_{\pm 0.1}$} & \rev{$54.1_{\pm 0.1}$} & \rev{$52.2_{\pm 0.1}$} & \rev{$59.4_{\pm 0.1}$} & \rev{$73.3_{\pm 0.0}$} & \rev{$52.8_{\pm 0.1}$} & \rev{$49.0_{\pm 0.2}$} & \rev{$59.0_{\pm 0.1}$} & \rev{$59.5_{\pm 0.1}$} & \rev{$49.7_{\pm 0.1}$} \\
+MixTTA & $43.5_{\pm 0.4}$ & $45.4_{\pm 0.2}$ & $44.4_{\pm 0.4}$ & $25.2_{\pm 0.3}$ & $26.7_{\pm 0.2}$ & $41.9_{\pm 0.3}$ & $40.9_{\pm 1.7}$ & $53.0_{\pm 0.2}$ & $51.3_{\pm 0.1}$ & $59.2_{\pm 1.1}$ & \rev{$\mathbf{73.4}_{\pm 0.1}$} & $51.8_{\pm 0.1}$ & $46.9_{\pm 0.4}$ & $58.6_{\pm 0.2}$ & $58.5_{\pm 0.2}$ & $48.0_{\pm 0.1}$ \\
\rowcolor{wcwrow} \wcwfirst{+WCW} & $\mathbf{44.5}_{\pm 0.1}$ & $\mathbf{46.3}_{\pm 0.1}$ & $\mathbf{45.6}_{\pm 0.3}$ & $\mathbf{36.2}_{\pm 0.1}$ & $\mathbf{36.0}_{\pm 0.2}$ & $\mathbf{45.1}_{\pm 0.2}$ & $\mathbf{48.8}_{\pm 0.1}$ & $\mathbf{55.4}_{\pm 0.1}$ & $\mathbf{54.1}_{\pm 0.0}$ & \rev{$\mathbf{60.5}_{\pm 0.4}$} & $73.0_{\pm 0.0}$ & $\mathbf{55.1}_{\pm 0.1}$ & $\mathbf{53.3}_{\pm 0.2}$ & $\mathbf{61.3}_{\pm 0.1}$ & $\mathbf{61.2}_{\pm 0.0}$ & \wcwlast{$\mathbf{51.8}_{\pm 0.0}$} \\
\midrule
\multicolumn{17}{@{}l}{\textit{ViT-B/16}} \\
Source & $16.8_{\pm 0.0}$ & $12.0_{\pm 0.0}$ & $16.5_{\pm 0.0}$ & $29.2_{\pm 0.0}$ & $23.6_{\pm 0.0}$ & $33.9_{\pm 0.0}$ & $27.3_{\pm 0.0}$ & $15.8_{\pm 0.0}$ & $26.6_{\pm 0.0}$ & $47.5_{\pm 0.0}$ & $55.4_{\pm 0.0}$ & $44.3_{\pm 0.0}$ & $31.0_{\pm 0.0}$ & $45.1_{\pm 0.0}$ & $49.1_{\pm 0.0}$ & $31.6_{\pm 0.0}$ \\
+TCA & $17.3_{\pm 0.0}$ & $12.6_{\pm 0.0}$ & $17.0_{\pm 0.0}$ & $29.3_{\pm 0.0}$ & $23.9_{\pm 0.0}$ & $34.7_{\pm 0.0}$ & $28.0_{\pm 0.0}$ & $16.5_{\pm 0.0}$ & $27.1_{\pm 0.0}$ & $48.6_{\pm 0.0}$ & $55.5_{\pm 0.0}$ & $44.8_{\pm 0.0}$ & $32.0_{\pm 0.0}$ & $45.3_{\pm 0.0}$ & $49.1_{\pm 0.0}$ & $32.1_{\pm 0.0}$ \\
+NEO & $19.7_{\pm 0.0}$ & $14.7_{\pm 0.0}$ & $19.2_{\pm 0.0}$ & $33.3_{\pm 0.0}$ & $26.7_{\pm 0.0}$ & $37.1_{\pm 0.0}$ & $31.1_{\pm 0.0}$ & $18.8_{\pm 0.0}$ & $30.1_{\pm 0.0}$ & $52.7_{\pm 0.0}$ & $57.4_{\pm 0.0}$ & $48.2_{\pm 0.0}$ & $36.2_{\pm 0.0}$ & $47.5_{\pm 0.0}$ & $52.0_{\pm 0.0}$ & $35.0_{\pm 0.0}$ \\
+MixTTA & \textemdash & \textemdash & \textemdash & \textemdash & \textemdash & \textemdash & \textemdash & \textemdash & \textemdash & \textemdash & \textemdash & \textemdash & \textemdash & \textemdash & \textemdash & \textemdash \\
\rowcolor{wcwrow} \wcwfirst{+WCW} & $\mathbf{21.3}_{\pm 0.0}$ & $\mathbf{16.3}_{\pm 0.0}$ & $\mathbf{21.1}_{\pm 0.0}$ & $\mathbf{35.3}_{\pm 0.0}$ & $\mathbf{28.8}_{\pm 0.0}$ & $\mathbf{39.8}_{\pm 0.0}$ & $\mathbf{33.9}_{\pm 0.1}$ & $\mathbf{20.9}_{\pm 0.0}$ & $\mathbf{32.2}_{\pm 0.0}$ & $\mathbf{55.4}_{\pm 0.1}$ & $\mathbf{58.8}_{\pm 0.1}$ & $\mathbf{51.2}_{\pm 0.0}$ & $\mathbf{39.1}_{\pm 0.1}$ & $\mathbf{49.2}_{\pm 0.0}$ & $\mathbf{53.5}_{\pm 0.0}$ & \wcwlast{$\mathbf{37.1}_{\pm 0.0}$} \\
\midrule
SAR & $46.3_{\pm 0.1}$ & $45.0_{\pm 0.2}$ & $46.9_{\pm 0.1}$ & $52.9_{\pm 0.1}$ & $50.0_{\pm 0.1}$ & $55.9_{\pm 0.1}$ & $51.5_{\pm 0.1}$ & $57.0_{\pm 0.9}$ & $53.5_{\pm 2.4}$ & $66.5_{\pm 0.1}$ & $74.8_{\pm 0.0}$ & $64.4_{\pm 0.1}$ & $55.2_{\pm 0.3}$ & $66.8_{\pm 0.1}$ & $64.5_{\pm 0.0}$ & $56.8_{\pm 0.2}$ \\
+TCA & $46.4_{\pm 0.1}$ & $45.2_{\pm 0.2}$ & $47.0_{\pm 0.1}$ & $53.0_{\pm 0.1}$ & $50.1_{\pm 0.1}$ & $56.0_{\pm 0.1}$ & $51.8_{\pm 0.1}$ & $57.7_{\pm 0.6}$ & $55.8_{\pm 1.1}$ & $66.6_{\pm 0.1}$ & $74.8_{\pm 0.1}$ & $64.4_{\pm 0.1}$ & $55.5_{\pm 0.3}$ & $66.8_{\pm 0.0}$ & $64.5_{\pm 0.0}$ & $57.0_{\pm 0.1}$ \\
+NEO & \rev{$47.7_{\pm 0.1}$} & \rev{$46.7_{\pm 0.1}$} & \rev{$48.6_{\pm 0.1}$} & \rev{$54.1_{\pm 0.1}$} & \rev{$52.1_{\pm 0.1}$} & \rev{$57.2_{\pm 0.0}$} & \rev{$53.6_{\pm 0.1}$} & \rev{$60.4_{\pm 0.1}$} & \rev{$60.5_{\pm 0.1}$} & \rev{$68.0_{\pm 0.1}$} & \rev{$75.5_{\pm 0.0}$} & \rev{$65.2_{\pm 0.1}$} & \rev{$58.8_{\pm 0.1}$} & \rev{$67.6_{\pm 0.1}$} & \rev{$65.7_{\pm 0.0}$} & \rev{$58.8_{\pm 0.0}$} \\
+MixTTA & $47.8_{\pm 0.1}$ & $46.9_{\pm 0.3}$ & $49.1_{\pm 0.2}$ & $51.7_{\pm 0.3}$ & $49.0_{\pm 1.2}$ & $55.7_{\pm 0.5}$ & $50.4_{\pm 0.5}$ & $58.9_{\pm 0.5}$ & $57.4_{\pm 0.3}$ & $67.0_{\pm 0.2}$ & $74.8_{\pm 0.1}$ & $64.1_{\pm 0.0}$ & $53.9_{\pm 0.7}$ & $67.4_{\pm 0.5}$ & $64.2_{\pm 0.2}$ & $57.2_{\pm 0.2}$ \\
\rowcolor{wcwrow} \wcwfirst{+WCW} & $\mathbf{50.1}_{\pm 0.1}$ & $\mathbf{49.3}_{\pm 0.1}$ & $\mathbf{50.8}_{\pm 0.0}$ & $\mathbf{55.6}_{\pm 0.1}$ & $\mathbf{54.4}_{\pm 0.1}$ & $\mathbf{59.2}_{\pm 0.1}$ & $\mathbf{56.6}_{\pm 0.1}$ & $\mathbf{62.3}_{\pm 0.1}$ & $\mathbf{61.9}_{\pm 0.1}$ & $\mathbf{69.3}_{\pm 0.1}$ & $\mathbf{76.1}_{\pm 0.0}$ & $\mathbf{66.1}_{\pm 0.1}$ & $\mathbf{62.0}_{\pm 0.1}$ & $\mathbf{69.2}_{\pm 0.1}$ & $\mathbf{67.1}_{\pm 0.1}$ & \wcwlast{$\mathbf{60.7}_{\pm 0.0}$} \\
\midrule
DeYO & $54.5_{\pm 0.0}$ & $54.8_{\pm 0.1}$ & $55.5_{\pm 0.1}$ & $58.2_{\pm 0.1}$ & $58.7_{\pm 0.1}$ & $63.2_{\pm 0.2}$ & $56.6_{\pm 3.4}$ & $67.0_{\pm 0.1}$ & $65.7_{\pm 0.1}$ & $73.3_{\pm 0.0}$ & $78.2_{\pm 0.1}$ & $68.3_{\pm 0.1}$ & $67.8_{\pm 0.1}$ & $73.2_{\pm 0.2}$ & $70.3_{\pm 0.0}$ & $64.3_{\pm 0.3}$ \\
+TCA & $54.5_{\pm 0.0}$ & $54.9_{\pm 0.1}$ & $55.5_{\pm 0.1}$ & $58.3_{\pm 0.1}$ & $58.7_{\pm 0.1}$ & $63.2_{\pm 0.1}$ & $58.0_{\pm 2.1}$ & $67.1_{\pm 0.0}$ & $65.7_{\pm 0.1}$ & $73.3_{\pm 0.0}$ & $78.2_{\pm 0.1}$ & $68.3_{\pm 0.1}$ & $67.8_{\pm 0.1}$ & $73.2_{\pm 0.2}$ & $70.3_{\pm 0.0}$ & $64.5_{\pm 0.2}$ \\
+NEO & \rev{$55.0_{\pm 0.0}$} & \rev{$55.5_{\pm 0.1}$} & \rev{$56.0_{\pm 0.1}$} & $58.8_{\pm 0.0}$ & \rev{$59.3_{\pm 0.1}$} & $63.6_{\pm 0.2}$ & \rev{$61.3_{\pm 0.1}$} & \rev{$67.7_{\pm 0.0}$} & $66.4_{\pm 0.1}$ & \rev{$73.6_{\pm 0.0}$} & $78.3_{\pm 0.0}$ & \rev{$68.5_{\pm 0.0}$} & $68.6_{\pm 0.1}$ & $73.4_{\pm 0.1}$ & $70.6_{\pm 0.0}$ & \rev{$65.1_{\pm 0.0}$} \\
+MixTTA & $56.0_{\pm 0.2}$ & $56.6_{\pm 0.1}$ & $57.0_{\pm 0.0}$ & $58.2_{\pm 0.3}$ & $59.3_{\pm 0.3}$ & $64.6_{\pm 0.3}$ & $62.2_{\pm 0.1}$ & $\mathbf{68.6}_{\pm 0.1}$ & $\mathbf{67.1}_{\pm 0.1}$ & $\mathbf{74.0}_{\pm 0.2}$ & $\mathbf{78.5}_{\pm 0.1}$ & $68.6_{\pm 0.1}$ & $68.4_{\pm 0.2}$ & $\mathbf{74.2}_{\pm 0.2}$ & $\mathbf{71.0}_{\pm 0.0}$ & $65.6_{\pm 0.1}$ \\
\rowcolor{wcwrow} \wcwfirst{+WCW} & $\mathbf{56.3}_{\pm 0.1}$ & $\mathbf{57.0}_{\pm 0.0}$ & $\mathbf{57.4}_{\pm 0.1}$ & $\mathbf{59.6}_{\pm 0.1}$ & $\mathbf{60.2}_{\pm 0.1}$ & $\mathbf{64.8}_{\pm 0.1}$ & $\mathbf{63.4}_{\pm 0.1}$ & $68.4_{\pm 0.1}$ & $66.9_{\pm 0.1}$ & $73.8_{\pm 0.1}$ & $78.3_{\pm 0.0}$ & $\mathbf{68.9}_{\pm 0.1}$ & $\mathbf{69.5}_{\pm 0.1}$ & $73.8_{\pm 0.1}$ & $\mathbf{71.0}_{\pm 0.0}$ & \wcwlast{$\mathbf{66.0}_{\pm 0.0}$} \\
\midrule
ReCAP & $53.9_{\pm 0.0}$ & $54.2_{\pm 0.1}$ & $55.0_{\pm 0.0}$ & $57.9_{\pm 0.0}$ & $58.2_{\pm 0.1}$ & $62.6_{\pm 0.1}$ & $58.8_{\pm 0.6}$ & $66.4_{\pm 0.0}$ & $65.2_{\pm 0.1}$ & $72.9_{\pm 0.0}$ & $78.0_{\pm 0.1}$ & $67.9_{\pm 0.1}$ & $67.0_{\pm 0.1}$ & $72.7_{\pm 0.1}$ & $69.9_{\pm 0.1}$ & $64.0_{\pm 0.1}$ \\
+TCA & $53.9_{\pm 0.1}$ & $54.2_{\pm 0.1}$ & $55.0_{\pm 0.1}$ & $58.0_{\pm 0.1}$ & $58.1_{\pm 0.1}$ & $62.7_{\pm 0.1}$ & $59.2_{\pm 0.4}$ & $66.5_{\pm 0.0}$ & $65.2_{\pm 0.1}$ & $72.9_{\pm 0.1}$ & $77.9_{\pm 0.0}$ & $67.9_{\pm 0.1}$ & $67.0_{\pm 0.1}$ & $72.7_{\pm 0.1}$ & $69.9_{\pm 0.1}$ & $64.1_{\pm 0.0}$ \\
+NEO & \rev{$54.5_{\pm 0.1}$} & \rev{$54.8_{\pm 0.1}$} & \rev{$55.5_{\pm 0.1}$} & \rev{$58.5_{\pm 0.1}$} & $58.8_{\pm 0.1}$ & \rev{$63.0_{\pm 0.1}$} & \rev{$60.5_{\pm 0.2}$} & \rev{$67.1_{\pm 0.0}$} & \rev{$65.8_{\pm 0.1}$} & \rev{$73.1_{\pm 0.0}$} & \rev{$78.1_{\pm 0.1}$} & \rev{$68.1_{\pm 0.1}$} & \rev{$67.7_{\pm 0.0}$} & $72.9_{\pm 0.1}$ & $70.2_{\pm 0.1}$ & \rev{$64.6_{\pm 0.0}$} \\
+MixTTA & $55.4_{\pm 0.1}$ & $55.7_{\pm 0.1}$ & $56.4_{\pm 0.0}$ & $57.6_{\pm 0.3}$ & $58.6_{\pm 0.2}$ & $63.6_{\pm 0.4}$ & $60.9_{\pm 0.1}$ & $\mathbf{67.9}_{\pm 0.1}$ & $\mathbf{66.4}_{\pm 0.2}$ & $\mathbf{73.4}_{\pm 0.1}$ & $\mathbf{78.2}_{\pm 0.1}$ & $68.4_{\pm 0.1}$ & $67.1_{\pm 0.3}$ & $\mathbf{73.5}_{\pm 0.1}$ & $70.4_{\pm 0.1}$ & $64.9_{\pm 0.1}$ \\
\rowcolor{wcwrow} \wcwfirst{+WCW} & $\mathbf{55.7}_{\pm 0.1}$ & $\mathbf{56.2}_{\pm 0.0}$ & $\mathbf{56.6}_{\pm 0.1}$ & $\mathbf{59.1}_{\pm 0.1}$ & $\mathbf{59.6}_{\pm 0.1}$ & $\mathbf{64.1}_{\pm 0.2}$ & $\mathbf{62.5}_{\pm 0.1}$ & $67.7_{\pm 0.1}$ & $66.3_{\pm 0.0}$ & $\mathbf{73.4}_{\pm 0.1}$ & $78.1_{\pm 0.1}$ & $\mathbf{68.5}_{\pm 0.1}$ & $\mathbf{68.6}_{\pm 0.1}$ & $73.2_{\pm 0.1}$ & $\mathbf{70.6}_{\pm 0.0}$ & \wcwlast{$\mathbf{65.3}_{\pm 0.0}$} \\
\bottomrule
\end{tabular}}
\end{table}
\begin{table}[p]
\centering
\caption{\label{tab:corr-label}ImageNet-C, label shifts: top-1 accuracy (\%) per corruption for ResNet-50 GN (top) and ViT-B/16 (bottom).}
\setlength{\tabcolsep}{2pt}
\resizebox{\textwidth}{!}{%
\begin{tabular}{@{}lcccccccccccccccc@{}}
\toprule
\multirow{2}{*}[-0.5\cmidruleht]{Method} & \multicolumn{3}{c}{Noise} & \multicolumn{4}{c}{Blur} & \multicolumn{4}{c}{Weather} & \multicolumn{4}{c}{Digital} & \multirow{2}{*}[-0.5\cmidruleht]{Avg.} \\
\cmidrule(lr){2-4}\cmidrule(lr){5-8}\cmidrule(lr){9-12}\cmidrule(lr){13-16}
 & Gauss. & Shot & Impulse & Defocus & Glass & Motion & Zoom & Snow & Frost & Fog & Brit. & Contr. & Elastic & Pixel & JPEG & \\
\midrule
\multicolumn{17}{@{}l}{\textit{ResNet-50 GN}} \\
Source & $22.1_{\pm 0.0}$ & $23.0_{\pm 0.1}$ & $22.1_{\pm 0.1}$ & $19.9_{\pm 0.0}$ & $11.4_{\pm 0.0}$ & $21.4_{\pm 0.1}$ & $25.0_{\pm 0.1}$ & $40.3_{\pm 0.1}$ & $47.0_{\pm 0.1}$ & $34.0_{\pm 0.1}$ & $68.8_{\pm 0.1}$ & $36.3_{\pm 0.0}$ & $18.5_{\pm 0.0}$ & $29.2_{\pm 0.0}$ & $52.6_{\pm 0.0}$ & $31.4_{\pm 0.0}$ \\
+TCA & $23.2_{\pm 0.0}$ & $24.0_{\pm 0.1}$ & $23.0_{\pm 0.1}$ & $20.5_{\pm 0.1}$ & $12.3_{\pm 0.0}$ & $23.0_{\pm 0.1}$ & $26.1_{\pm 0.1}$ & $42.4_{\pm 0.1}$ & $47.6_{\pm 0.1}$ & $39.2_{\pm 0.0}$ & $69.2_{\pm 0.1}$ & $38.2_{\pm 0.0}$ & $20.9_{\pm 0.1}$ & $29.7_{\pm 0.0}$ & $53.4_{\pm 0.0}$ & $32.8_{\pm 0.0}$ \\
+NEO & \rev{$24.2_{\pm 0.1}$} & \rev{$25.0_{\pm 0.1}$} & \rev{$24.4_{\pm 0.1}$} & $21.9_{\pm 0.1}$ & $13.0_{\pm 0.1}$ & \rev{$24.1_{\pm 0.0}$} & $27.0_{\pm 0.1}$ & $42.7_{\pm 0.1}$ & $48.7_{\pm 0.1}$ & \rev{$47.9_{\pm 0.1}$} & $69.1_{\pm 0.1}$ & \rev{$38.6_{\pm 0.1}$} & $21.8_{\pm 0.0}$ & $31.1_{\pm 0.0}$ & $53.6_{\pm 0.0}$ & $34.2_{\pm 0.0}$ \\
+MixTTA & \textemdash & \textemdash & \textemdash & \textemdash & \textemdash & \textemdash & \textemdash & \textemdash & \textemdash & \textemdash & \textemdash & \textemdash & \textemdash & \textemdash & \textemdash & \textemdash \\
\rowcolor{wcwrow} \wcwfirst{+WCW} & $\mathbf{26.5}_{\pm 0.0}$ & $\mathbf{27.4}_{\pm 0.1}$ & $\mathbf{26.6}_{\pm 0.1}$ & $\mathbf{23.7}_{\pm 0.1}$ & $\mathbf{15.3}_{\pm 0.1}$ & $\mathbf{27.2}_{\pm 0.1}$ & $\mathbf{30.1}_{\pm 0.1}$ & $\mathbf{46.2}_{\pm 0.2}$ & $\mathbf{50.5}_{\pm 0.2}$ & $\mathbf{50.1}_{\pm 0.1}$ & $\mathbf{69.8}_{\pm 0.1}$ & $\mathbf{42.6}_{\pm 0.1}$ & $\mathbf{27.4}_{\pm 0.1}$ & $\mathbf{33.9}_{\pm 0.1}$ & $\mathbf{55.7}_{\pm 0.1}$ & \wcwlast{$\mathbf{36.9}_{\pm 0.0}$} \\
\midrule
SAR & $36.2_{\pm 0.3}$ & $38.4_{\pm 0.2}$ & $37.7_{\pm 0.2}$ & $18.4_{\pm 0.4}$ & $20.6_{\pm 1.2}$ & $33.6_{\pm 0.3}$ & $30.4_{\pm 3.6}$ & $25.0_{\pm 1.8}$ & $44.9_{\pm 0.6}$ & $20.9_{\pm 20.9}$ & $71.4_{\pm 0.1}$ & $47.0_{\pm 0.0}$ & $6.7_{\pm 1.0}$ & $52.4_{\pm 0.3}$ & $56.5_{\pm 0.0}$ & $36.0_{\pm 1.2}$ \\
+TCA & $36.8_{\pm 0.3}$ & $39.1_{\pm 0.4}$ & $38.4_{\pm 0.2}$ & $19.8_{\pm 0.4}$ & $21.6_{\pm 1.2}$ & $34.4_{\pm 0.3}$ & $32.0_{\pm 4.0}$ & $31.6_{\pm 2.3}$ & $46.7_{\pm 0.3}$ & $39.3_{\pm 16.9}$ & $71.7_{\pm 0.1}$ & $47.8_{\pm 0.1}$ & $8.6_{\pm 0.9}$ & $53.2_{\pm 0.2}$ & $57.0_{\pm 0.1}$ & $38.5_{\pm 1.2}$ \\
+NEO & \rev{$37.9_{\pm 0.3}$} & \rev{$39.9_{\pm 0.5}$} & \rev{$39.1_{\pm 0.4}$} & \rev{$27.4_{\pm 0.9}$} & \rev{$25.9_{\pm 0.5}$} & \rev{$36.9_{\pm 0.2}$} & \rev{$38.9_{\pm 0.4}$} & \rev{$50.2_{\pm 0.3}$} & \rev{$48.3_{\pm 0.1}$} & \rev{$54.2_{\pm 0.3}$} & \rev{$71.5_{\pm 0.1}$} & \rev{$48.6_{\pm 0.2}$} & \rev{$40.8_{\pm 0.3}$} & \rev{$53.9_{\pm 0.1}$} & $57.5_{\pm 0.1}$ & \rev{$44.7_{\pm 0.1}$} \\
+MixTTA & $37.9_{\pm 0.3}$ & $40.1_{\pm 0.2}$ & $38.7_{\pm 0.3}$ & $18.5_{\pm 0.7}$ & $20.8_{\pm 1.7}$ & $34.5_{\pm 0.2}$ & $35.4_{\pm 0.7}$ & $21.5_{\pm 2.6}$ & $45.3_{\pm 0.5}$ & $35.3_{\pm 23.6}$ & $71.7_{\pm 0.1}$ & $47.4_{\pm 0.1}$ & $5.8_{\pm 0.3}$ & $53.5_{\pm 0.2}$ & $56.5_{\pm 0.0}$ & $37.5_{\pm 1.6}$ \\
\rowcolor{wcwrow} \wcwfirst{+WCW} & $\mathbf{42.4}_{\pm 0.2}$ & $\mathbf{44.3}_{\pm 0.1}$ & $\mathbf{43.5}_{\pm 0.4}$ & $\mathbf{34.6}_{\pm 0.1}$ & $\mathbf{33.4}_{\pm 0.1}$ & $\mathbf{42.2}_{\pm 0.2}$ & $\mathbf{45.4}_{\pm 0.1}$ & $\mathbf{53.9}_{\pm 0.1}$ & $\mathbf{53.3}_{\pm 0.2}$ & $\mathbf{58.4}_{\pm 0.0}$ & $\mathbf{72.6}_{\pm 0.1}$ & $\mathbf{53.2}_{\pm 0.2}$ & $\mathbf{50.2}_{\pm 0.4}$ & $\mathbf{58.3}_{\pm 0.2}$ & $\mathbf{60.0}_{\pm 0.1}$ & \wcwlast{$\mathbf{49.7}_{\pm 0.1}$} \\
\midrule
DeYO & $42.6_{\pm 0.1}$ & $45.0_{\pm 0.2}$ & $41.7_{\pm 2.7}$ & $21.9_{\pm 0.8}$ & $8.8_{\pm 11.0}$ & $41.1_{\pm 0.4}$ & $14.1_{\pm 6.9}$ & $52.5_{\pm 0.2}$ & $50.0_{\pm 0.3}$ & $20.3_{\pm 27.5}$ & $73.2_{\pm 0.2}$ & $52.5_{\pm 0.1}$ & $36.6_{\pm 13.8}$ & $59.5_{\pm 0.3}$ & $59.3_{\pm 0.1}$ & $41.3_{\pm 3.0}$ \\
+TCA & $42.9_{\pm 0.2}$ & $45.3_{\pm 0.3}$ & $44.0_{\pm 0.2}$ & $23.3_{\pm 1.0}$ & $9.5_{\pm 11.4}$ & $41.7_{\pm 0.3}$ & $17.2_{\pm 7.5}$ & $53.1_{\pm 0.1}$ & $49.3_{\pm 2.9}$ & $24.7_{\pm 24.8}$ & \rev{$\mathbf{73.3}_{\pm 0.2}$} & $52.8_{\pm 0.1}$ & $40.2_{\pm 10.1}$ & $60.2_{\pm 0.2}$ & $59.7_{\pm 0.2}$ & $42.5_{\pm 2.3}$ \\
+NEO & \rev{$43.8_{\pm 0.3}$} & \rev{$46.0_{\pm 0.1}$} & \rev{$44.7_{\pm 0.2}$} & \rev{$34.3_{\pm 0.3}$} & \rev{$32.5_{\pm 0.5}$} & \rev{$43.5_{\pm 0.3}$} & \rev{$45.5_{\pm 0.2}$} & \rev{$54.8_{\pm 0.2}$} & \rev{$52.8_{\pm 0.3}$} & \rev{$60.1_{\pm 0.2}$} & \rev{$73.1_{\pm 0.1}$} & \rev{$53.9_{\pm 0.1}$} & \rev{$51.1_{\pm 0.3}$} & \rev{$60.9_{\pm 0.2}$} & \rev{$60.2_{\pm 0.2}$} & \rev{$50.5_{\pm 0.1}$} \\
+MixTTA & $43.6_{\pm 0.5}$ & $45.9_{\pm 0.3}$ & $44.8_{\pm 0.1}$ & $18.5_{\pm 5.7}$ & $8.7_{\pm 10.8}$ & $42.9_{\pm 0.5}$ & $7.7_{\pm 2.3}$ & $53.3_{\pm 0.6}$ & $51.0_{\pm 0.2}$ & $20.4_{\pm 28.0}$ & \rev{$\mathbf{73.3}_{\pm 0.2}$} & $52.9_{\pm 0.1}$ & $49.2_{\pm 0.4}$ & $60.5_{\pm 0.4}$ & $59.1_{\pm 0.2}$ & $42.1_{\pm 2.7}$ \\
\rowcolor{wcwrow} \wcwfirst{+WCW} & $\mathbf{45.0}_{\pm 0.4}$ & $\mathbf{46.7}_{\pm 0.3}$ & $\mathbf{45.7}_{\pm 0.3}$ & $\mathbf{36.5}_{\pm 0.4}$ & $\mathbf{37.0}_{\pm 0.2}$ & $\mathbf{46.6}_{\pm 0.3}$ & $\mathbf{50.5}_{\pm 0.2}$ & $\mathbf{57.1}_{\pm 0.1}$ & $\mathbf{55.0}_{\pm 0.2}$ & \rev{$\mathbf{61.4}_{\pm 0.5}$} & $72.8_{\pm 0.1}$ & $\mathbf{56.0}_{\pm 0.3}$ & $\mathbf{55.6}_{\pm 0.2}$ & $\mathbf{63.1}_{\pm 0.1}$ & $\mathbf{61.6}_{\pm 0.0}$ & \wcwlast{$\mathbf{52.7}_{\pm 0.0}$} \\
\midrule
ReCAP & $43.4_{\pm 0.3}$ & $45.5_{\pm 0.2}$ & $43.7_{\pm 0.6}$ & $24.3_{\pm 0.3}$ & $9.1_{\pm 11.4}$ & $42.8_{\pm 0.4}$ & $32.7_{\pm 5.1}$ & $53.6_{\pm 0.4}$ & $52.0_{\pm 0.1}$ & $20.4_{\pm 27.9}$ & \rev{$\mathbf{73.4}_{\pm 0.1}$} & $53.1_{\pm 0.0}$ & $24.9_{\pm 19.2}$ & $60.6_{\pm 0.2}$ & $59.9_{\pm 0.3}$ & $42.6_{\pm 3.9}$ \\
+TCA & $43.5_{\pm 0.2}$ & $45.6_{\pm 0.0}$ & $44.1_{\pm 0.1}$ & $25.4_{\pm 0.5}$ & $10.1_{\pm 12.3}$ & $43.2_{\pm 0.4}$ & $35.4_{\pm 4.2}$ & $54.0_{\pm 0.2}$ & $52.4_{\pm 0.2}$ & $24.3_{\pm 25.6}$ & \rev{$\mathbf{73.4}_{\pm 0.2}$} & $53.7_{\pm 0.0}$ & $28.5_{\pm 19.5}$ & $61.0_{\pm 0.2}$ & $60.3_{\pm 0.2}$ & $43.7_{\pm 3.8}$ \\
+NEO & \rev{$43.9_{\pm 0.2}$} & \rev{$45.9_{\pm 0.1}$} & \rev{$44.7_{\pm 0.0}$} & \rev{$34.3_{\pm 0.5}$} & \rev{$32.8_{\pm 0.4}$} & \rev{$44.3_{\pm 0.3}$} & \rev{$46.7_{\pm 0.1}$} & \rev{$55.2_{\pm 0.1}$} & \rev{$53.1_{\pm 0.2}$} & \rev{$59.4_{\pm 1.2}$} & \rev{$73.2_{\pm 0.1}$} & \rev{$54.3_{\pm 0.3}$} & \rev{$51.5_{\pm 0.7}$} & \rev{$61.4_{\pm 0.3}$} & \rev{$60.7_{\pm 0.2}$} & \rev{$50.8_{\pm 0.1}$} \\
+MixTTA & $43.7_{\pm 0.4}$ & \rev{$\mathbf{46.2}_{\pm 0.2}$} & $44.5_{\pm 0.2}$ & $24.4_{\pm 1.0}$ & $16.8_{\pm 11.5}$ & $43.7_{\pm 0.8}$ & $18.8_{\pm 13.0}$ & $54.2_{\pm 0.7}$ & $51.9_{\pm 0.3}$ & $20.7_{\pm 28.3}$ & \rev{$\mathbf{73.4}_{\pm 0.2}$} & $53.6_{\pm 0.1}$ & $39.9_{\pm 15.1}$ & $61.7_{\pm 0.5}$ & $59.9_{\pm 0.4}$ & $43.5_{\pm 2.3}$ \\
\rowcolor{wcwrow} \wcwfirst{+WCW} & \rev{$\mathbf{44.4}_{\pm 0.3}$} & $46.1_{\pm 0.2}$ & $\mathbf{45.4}_{\pm 0.1}$ & $\mathbf{36.2}_{\pm 0.1}$ & $\mathbf{36.7}_{\pm 0.4}$ & $\mathbf{46.5}_{\pm 0.3}$ & $\mathbf{50.5}_{\pm 0.1}$ & $\mathbf{56.9}_{\pm 0.1}$ & $\mathbf{55.0}_{\pm 0.4}$ & \rev{$\mathbf{60.8}_{\pm 0.8}$} & $72.7_{\pm 0.1}$ & $\mathbf{55.8}_{\pm 0.2}$ & $\mathbf{55.3}_{\pm 0.1}$ & $\mathbf{63.1}_{\pm 0.2}$ & $\mathbf{61.7}_{\pm 0.1}$ & \wcwlast{$\mathbf{52.5}_{\pm 0.1}$} \\
\midrule
\multicolumn{17}{@{}l}{\textit{ViT-B/16}} \\
Source & $16.7_{\pm 0.0}$ & $11.9_{\pm 0.0}$ & $16.4_{\pm 0.1}$ & $29.3_{\pm 0.0}$ & $23.6_{\pm 0.0}$ & $34.0_{\pm 0.0}$ & $27.3_{\pm 0.0}$ & $15.8_{\pm 0.1}$ & $26.5_{\pm 0.0}$ & $47.5_{\pm 0.2}$ & $55.2_{\pm 0.2}$ & $44.2_{\pm 0.0}$ & $30.9_{\pm 0.0}$ & $45.1_{\pm 0.0}$ & $48.9_{\pm 0.1}$ & $31.6_{\pm 0.0}$ \\
+TCA & $17.5_{\pm 0.0}$ & $12.7_{\pm 0.0}$ & $17.1_{\pm 0.1}$ & $29.7_{\pm 0.0}$ & $23.9_{\pm 0.0}$ & $35.3_{\pm 0.0}$ & $28.3_{\pm 0.0}$ & $16.7_{\pm 0.0}$ & $27.4_{\pm 0.0}$ & $49.0_{\pm 0.2}$ & $55.5_{\pm 0.2}$ & $45.1_{\pm 0.1}$ & $32.3_{\pm 0.0}$ & $45.6_{\pm 0.0}$ & $49.3_{\pm 0.0}$ & $32.4_{\pm 0.0}$ \\
+NEO & $19.5_{\pm 0.0}$ & $14.5_{\pm 0.1}$ & $19.0_{\pm 0.1}$ & $33.2_{\pm 0.0}$ & $26.6_{\pm 0.0}$ & $37.1_{\pm 0.1}$ & $30.9_{\pm 0.0}$ & $18.7_{\pm 0.0}$ & $30.0_{\pm 0.0}$ & $52.4_{\pm 0.1}$ & \rev{$57.0_{\pm 0.2}$} & $48.0_{\pm 0.1}$ & $35.8_{\pm 0.0}$ & $47.4_{\pm 0.0}$ & $51.8_{\pm 0.0}$ & $34.8_{\pm 0.0}$ \\
+MixTTA & \textemdash & \textemdash & \textemdash & \textemdash & \textemdash & \textemdash & \textemdash & \textemdash & \textemdash & \textemdash & \textemdash & \textemdash & \textemdash & \textemdash & \textemdash & \textemdash \\
\rowcolor{wcwrow} \wcwfirst{+WCW} & $\mathbf{21.4}_{\pm 0.1}$ & $\mathbf{16.6}_{\pm 0.1}$ & $\mathbf{21.2}_{\pm 0.1}$ & $\mathbf{35.8}_{\pm 0.0}$ & $\mathbf{29.0}_{\pm 0.1}$ & $\mathbf{40.2}_{\pm 0.1}$ & $\mathbf{34.3}_{\pm 0.1}$ & $\mathbf{21.1}_{\pm 0.1}$ & $\mathbf{32.5}_{\pm 0.1}$ & $\mathbf{55.8}_{\pm 0.1}$ & $\mathbf{58.8}_{\pm 0.2}$ & $\mathbf{51.5}_{\pm 0.1}$ & $\mathbf{39.4}_{\pm 0.2}$ & $\mathbf{49.5}_{\pm 0.1}$ & $\mathbf{53.6}_{\pm 0.1}$ & \wcwlast{$\mathbf{37.4}_{\pm 0.1}$} \\
\midrule
SAR & $50.0_{\pm 0.1}$ & $49.1_{\pm 0.2}$ & $50.6_{\pm 0.0}$ & $55.3_{\pm 0.2}$ & $54.2_{\pm 0.3}$ & $59.1_{\pm 0.2}$ & $54.6_{\pm 0.1}$ & $57.2_{\pm 6.1}$ & $45.6_{\pm 2.8}$ & $69.7_{\pm 0.3}$ & $76.3_{\pm 0.0}$ & $66.3_{\pm 0.1}$ & $60.8_{\pm 0.4}$ & $69.8_{\pm 0.2}$ & $66.9_{\pm 0.1}$ & $59.0_{\pm 0.5}$ \\
+TCA & $50.2_{\pm 0.1}$ & $49.3_{\pm 0.2}$ & $50.8_{\pm 0.1}$ & $55.6_{\pm 0.2}$ & $54.4_{\pm 0.3}$ & $59.4_{\pm 0.2}$ & $55.2_{\pm 0.1}$ & $59.7_{\pm 3.3}$ & $53.9_{\pm 0.1}$ & $69.9_{\pm 0.3}$ & $76.3_{\pm 0.0}$ & $66.3_{\pm 0.2}$ & $61.3_{\pm 0.4}$ & $69.8_{\pm 0.1}$ & $67.0_{\pm 0.2}$ & $59.9_{\pm 0.3}$ \\
+NEO & \rev{$50.9_{\pm 0.0}$} & \rev{$50.1_{\pm 0.1}$} & \rev{$51.7_{\pm 0.2}$} & \rev{$56.1_{\pm 0.2}$} & \rev{$55.4_{\pm 0.3}$} & \rev{$59.9_{\pm 0.1}$} & \rev{$56.5_{\pm 0.1}$} & \rev{$63.5_{\pm 0.1}$} & \rev{$62.9_{\pm 0.2}$} & \rev{$70.4_{\pm 0.2}$} & $76.4_{\pm 0.1}$ & \rev{$66.6_{\pm 0.0}$} & \rev{$63.4_{\pm 0.2}$} & \rev{$70.1_{\pm 0.1}$} & \rev{$67.6_{\pm 0.1}$} & \rev{$61.4_{\pm 0.0}$} \\
+MixTTA & $52.0_{\pm 0.1}$ & $51.2_{\pm 0.1}$ & $52.7_{\pm 0.2}$ & $54.6_{\pm 0.1}$ & $54.6_{\pm 0.7}$ & $59.5_{\pm 0.3}$ & $54.8_{\pm 0.2}$ & $63.1_{\pm 0.3}$ & $58.4_{\pm 2.2}$ & $70.4_{\pm 0.3}$ & $76.3_{\pm 0.1}$ & $66.3_{\pm 0.2}$ & $60.1_{\pm 0.8}$ & $70.5_{\pm 0.2}$ & $67.5_{\pm 0.1}$ & $60.8_{\pm 0.2}$ \\
\rowcolor{wcwrow} \wcwfirst{+WCW} & $\mathbf{53.4}_{\pm 0.1}$ & $\mathbf{53.1}_{\pm 0.1}$ & $\mathbf{54.3}_{\pm 0.1}$ & $\mathbf{57.5}_{\pm 0.1}$ & $\mathbf{57.7}_{\pm 0.1}$ & $\mathbf{61.9}_{\pm 0.0}$ & $\mathbf{59.7}_{\pm 0.2}$ & $\mathbf{65.4}_{\pm 0.1}$ & $\mathbf{64.6}_{\pm 0.1}$ & $\mathbf{71.8}_{\pm 0.2}$ & $\mathbf{77.2}_{\pm 0.0}$ & $\mathbf{67.6}_{\pm 0.1}$ & $\mathbf{66.4}_{\pm 0.2}$ & $\mathbf{71.6}_{\pm 0.2}$ & $\mathbf{69.1}_{\pm 0.0}$ & \wcwlast{$\mathbf{63.4}_{\pm 0.0}$} \\
\midrule
DeYO & $54.5_{\pm 0.1}$ & $55.1_{\pm 0.0}$ & $55.8_{\pm 0.3}$ & $58.0_{\pm 0.3}$ & $58.8_{\pm 0.0}$ & $63.8_{\pm 0.1}$ & $61.3_{\pm 0.2}$ & $67.9_{\pm 0.3}$ & $66.1_{\pm 0.1}$ & $73.0_{\pm 0.2}$ & $78.0_{\pm 0.1}$ & $66.8_{\pm 0.1}$ & $69.1_{\pm 0.2}$ & $73.6_{\pm 0.1}$ & $70.6_{\pm 0.1}$ & $64.8_{\pm 0.0}$ \\
+TCA & $54.6_{\pm 0.1}$ & $55.3_{\pm 0.1}$ & $55.9_{\pm 0.3}$ & $58.0_{\pm 0.4}$ & $59.0_{\pm 0.2}$ & $63.9_{\pm 0.2}$ & $61.7_{\pm 0.4}$ & $68.1_{\pm 0.2}$ & $66.3_{\pm 0.1}$ & $73.1_{\pm 0.1}$ & $78.1_{\pm 0.1}$ & $66.8_{\pm 0.2}$ & $69.2_{\pm 0.3}$ & $73.7_{\pm 0.1}$ & $70.6_{\pm 0.1}$ & $65.0_{\pm 0.1}$ \\
+NEO & \rev{$54.8_{\pm 0.1}$} & \rev{$55.6_{\pm 0.1}$} & \rev{$56.1_{\pm 0.3}$} & \rev{$58.2_{\pm 0.2}$} & \rev{$59.2_{\pm 0.2}$} & \rev{$64.0_{\pm 0.2}$} & \rev{$62.4_{\pm 0.1}$} & $68.2_{\pm 0.2}$ & $66.3_{\pm 0.1}$ & \rev{$73.1_{\pm 0.1}$} & $77.9_{\pm 0.1}$ & \rev{$66.6_{\pm 0.2}$} & \rev{$69.4_{\pm 0.3}$} & \rev{$73.5_{\pm 0.0}$} & \rev{$70.6_{\pm 0.1}$} & \rev{$65.1_{\pm 0.0}$} \\
+MixTTA & $56.0_{\pm 0.5}$ & $56.3_{\pm 0.3}$ & $56.9_{\pm 0.2}$ & $57.9_{\pm 0.1}$ & $59.3_{\pm 0.1}$ & $64.7_{\pm 0.2}$ & $62.8_{\pm 0.2}$ & $68.9_{\pm 0.2}$ & $67.2_{\pm 0.3}$ & $\mathbf{73.9}_{\pm 0.0}$ & $\mathbf{78.4}_{\pm 0.1}$ & $67.4_{\pm 0.3}$ & $69.2_{\pm 0.3}$ & $\mathbf{74.2}_{\pm 0.1}$ & $71.1_{\pm 0.1}$ & $65.6_{\pm 0.1}$ \\
\rowcolor{wcwrow} \wcwfirst{+WCW} & $\mathbf{56.6}_{\pm 0.1}$ & $\mathbf{57.4}_{\pm 0.1}$ & $\mathbf{57.7}_{\pm 0.1}$ & $\mathbf{59.4}_{\pm 0.2}$ & $\mathbf{60.4}_{\pm 0.1}$ & $\mathbf{65.7}_{\pm 0.1}$ & $\mathbf{64.6}_{\pm 0.1}$ & $\mathbf{69.4}_{\pm 0.1}$ & $\mathbf{67.4}_{\pm 0.2}$ & $73.8_{\pm 0.2}$ & $78.1_{\pm 0.0}$ & $\mathbf{67.6}_{\pm 0.1}$ & $\mathbf{70.4}_{\pm 0.1}$ & $\mathbf{74.2}_{\pm 0.0}$ & $\mathbf{71.3}_{\pm 0.2}$ & \wcwlast{$\mathbf{66.3}_{\pm 0.0}$} \\
\midrule
ReCAP & $54.4_{\pm 0.3}$ & $54.9_{\pm 0.2}$ & $55.6_{\pm 0.1}$ & $58.1_{\pm 0.2}$ & $58.9_{\pm 0.1}$ & $63.6_{\pm 0.1}$ & $61.0_{\pm 0.4}$ & $67.8_{\pm 0.1}$ & $66.1_{\pm 0.2}$ & $73.2_{\pm 0.2}$ & $77.9_{\pm 0.1}$ & $66.9_{\pm 0.0}$ & $68.7_{\pm 0.0}$ & $73.4_{\pm 0.1}$ & $70.4_{\pm 0.2}$ & $64.7_{\pm 0.1}$ \\
+TCA & $54.6_{\pm 0.2}$ & $55.0_{\pm 0.2}$ & $55.7_{\pm 0.1}$ & $58.2_{\pm 0.2}$ & $59.0_{\pm 0.1}$ & $63.7_{\pm 0.0}$ & $46.5_{\pm 21.5}$ & $67.9_{\pm 0.1}$ & $66.1_{\pm 0.2}$ & $73.2_{\pm 0.1}$ & $78.0_{\pm 0.1}$ & $67.2_{\pm 0.2}$ & $68.8_{\pm 0.0}$ & $73.5_{\pm 0.2}$ & $70.4_{\pm 0.1}$ & $63.9_{\pm 1.5}$ \\
+NEO & \rev{$54.8_{\pm 0.2}$} & \rev{$55.2_{\pm 0.1}$} & \rev{$55.9_{\pm 0.2}$} & $58.2_{\pm 0.2}$ & \rev{$59.2_{\pm 0.0}$} & $63.8_{\pm 0.2}$ & \rev{$61.9_{\pm 0.2}$} & \rev{$67.9_{\pm 0.1}$} & \rev{$66.2_{\pm 0.2}$} & \rev{$73.0_{\pm 0.1}$} & $77.9_{\pm 0.1}$ & \rev{$67.0_{\pm 0.0}$} & $69.0_{\pm 0.1}$ & \rev{$73.3_{\pm 0.1}$} & $70.4_{\pm 0.1}$ & $64.9_{\pm 0.1}$ \\
+MixTTA & $55.8_{\pm 0.4}$ & $56.1_{\pm 0.2}$ & $56.8_{\pm 0.1}$ & $57.8_{\pm 0.0}$ & $59.3_{\pm 0.2}$ & $64.9_{\pm 0.0}$ & $63.5_{\pm 0.5}$ & $\mathbf{69.0}_{\pm 0.2}$ & $67.2_{\pm 0.4}$ & $\mathbf{73.8}_{\pm 0.2}$ & $\mathbf{78.4}_{\pm 0.1}$ & $\mathbf{67.9}_{\pm 0.1}$ & $69.3_{\pm 0.3}$ & $\mathbf{74.3}_{\pm 0.1}$ & $71.0_{\pm 0.1}$ & $65.7_{\pm 0.1}$ \\
\rowcolor{wcwrow} \wcwfirst{+WCW} & $\mathbf{56.3}_{\pm 0.2}$ & $\mathbf{56.8}_{\pm 0.1}$ & $\mathbf{57.4}_{\pm 0.1}$ & $\mathbf{59.3}_{\pm 0.3}$ & $\mathbf{60.2}_{\pm 0.1}$ & $\mathbf{65.2}_{\pm 0.2}$ & $\mathbf{63.8}_{\pm 0.2}$ & $68.9_{\pm 0.0}$ & $\mathbf{67.3}_{\pm 0.1}$ & $\mathbf{73.8}_{\pm 0.1}$ & $78.1_{\pm 0.2}$ & $\mathbf{67.9}_{\pm 0.1}$ & $\mathbf{69.8}_{\pm 0.1}$ & $73.9_{\pm 0.1}$ & $\mathbf{71.1}_{\pm 0.1}$ & \wcwlast{$\mathbf{66.0}_{\pm 0.1}$} \\
\bottomrule
\end{tabular}}
\end{table}
\begin{table}[p]
\centering
\caption{\label{tab:corr-bs1}ImageNet-C, batch size 1: top-1 accuracy (\%) per corruption for ResNet-50 GN (top) and ViT-B/16 (bottom).}
\setlength{\tabcolsep}{2pt}
\resizebox{\textwidth}{!}{%
\begin{tabular}{@{}lcccccccccccccccc@{}}
\toprule
\multirow{2}{*}[-0.5\cmidruleht]{Method} & \multicolumn{3}{c}{Noise} & \multicolumn{4}{c}{Blur} & \multicolumn{4}{c}{Weather} & \multicolumn{4}{c}{Digital} & \multirow{2}{*}[-0.5\cmidruleht]{Avg.} \\
\cmidrule(lr){2-4}\cmidrule(lr){5-8}\cmidrule(lr){9-12}\cmidrule(lr){13-16}
 & Gauss. & Shot & Impulse & Defocus & Glass & Motion & Zoom & Snow & Frost & Fog & Brit. & Contr. & Elastic & Pixel & JPEG & \\
\midrule
\multicolumn{17}{@{}l}{\textit{ResNet-50 GN}} \\
Source & $22.1_{\pm 0.0}$ & $23.0_{\pm 0.0}$ & $22.0_{\pm 0.0}$ & $19.8_{\pm 0.0}$ & $11.4_{\pm 0.0}$ & $21.5_{\pm 0.0}$ & $25.0_{\pm 0.0}$ & $40.3_{\pm 0.0}$ & $47.0_{\pm 0.0}$ & $34.0_{\pm 0.0}$ & $68.8_{\pm 0.0}$ & $36.2_{\pm 0.0}$ & $18.5_{\pm 0.0}$ & $29.2_{\pm 0.0}$ & $52.6_{\pm 0.0}$ & $31.4_{\pm 0.0}$ \\
+TCA & $22.9_{\pm 0.0}$ & $23.6_{\pm 0.0}$ & $22.7_{\pm 0.0}$ & $20.3_{\pm 0.0}$ & $12.1_{\pm 0.0}$ & $22.8_{\pm 0.0}$ & $25.8_{\pm 0.0}$ & $41.6_{\pm 0.0}$ & $47.5_{\pm 0.0}$ & $39.0_{\pm 0.0}$ & $69.1_{\pm 0.0}$ & $37.6_{\pm 0.0}$ & $20.4_{\pm 0.0}$ & $29.7_{\pm 0.0}$ & $52.9_{\pm 0.0}$ & $32.5_{\pm 0.0}$ \\
+NEO & $24.3_{\pm 0.0}$ & \rev{$25.1_{\pm 0.0}$} & \rev{$24.5_{\pm 0.0}$} & \rev{$22.0_{\pm 0.0}$} & $13.1_{\pm 0.0}$ & $24.2_{\pm 0.0}$ & $27.1_{\pm 0.0}$ & $42.8_{\pm 0.0}$ & $48.8_{\pm 0.0}$ & \rev{$48.1_{\pm 0.0}$} & \rev{$69.2_{\pm 0.0}$} & $38.7_{\pm 0.0}$ & \rev{$21.7_{\pm 0.0}$} & $31.3_{\pm 0.0}$ & $53.7_{\pm 0.0}$ & $34.3_{\pm 0.0}$ \\
+MixTTA & \textemdash & \textemdash & \textemdash & \textemdash & \textemdash & \textemdash & \textemdash & \textemdash & \textemdash & \textemdash & \textemdash & \textemdash & \textemdash & \textemdash & \textemdash & \textemdash \\
\rowcolor{wcwrow} \wcwfirst{+WCW} & $\mathbf{26.2}_{\pm 0.0}$ & $\mathbf{27.0}_{\pm 0.0}$ & $\mathbf{26.2}_{\pm 0.0}$ & $\mathbf{23.2}_{\pm 0.0}$ & $\mathbf{14.9}_{\pm 0.0}$ & $\mathbf{26.6}_{\pm 0.1}$ & $\mathbf{29.8}_{\pm 0.0}$ & $\mathbf{45.8}_{\pm 0.1}$ & $\mathbf{50.3}_{\pm 0.1}$ & $\mathbf{49.1}_{\pm 0.0}$ & $\mathbf{69.7}_{\pm 0.0}$ & $\mathbf{42.1}_{\pm 0.0}$ & $\mathbf{26.7}_{\pm 0.1}$ & $\mathbf{33.5}_{\pm 0.1}$ & $\mathbf{55.4}_{\pm 0.1}$ & \wcwlast{$\mathbf{36.4}_{\pm 0.0}$} \\
\midrule
SAR & $28.7_{\pm 0.1}$ & $31.0_{\pm 0.1}$ & $29.2_{\pm 0.2}$ & $18.4_{\pm 0.2}$ & $15.2_{\pm 0.0}$ & $28.7_{\pm 0.2}$ & $30.5_{\pm 0.1}$ & $44.9_{\pm 0.4}$ & $44.4_{\pm 0.2}$ & $33.8_{\pm 0.4}$ & $72.0_{\pm 0.1}$ & $44.7_{\pm 0.0}$ & $14.4_{\pm 0.4}$ & $47.7_{\pm 0.4}$ & $56.3_{\pm 0.1}$ & $36.0_{\pm 0.0}$ \\
+TCA & $29.3_{\pm 0.2}$ & $31.3_{\pm 0.0}$ & $29.8_{\pm 0.2}$ & $19.1_{\pm 0.2}$ & $16.0_{\pm 0.1}$ & $29.6_{\pm 0.2}$ & $31.4_{\pm 0.1}$ & $46.4_{\pm 0.3}$ & $45.3_{\pm 0.2}$ & $41.2_{\pm 0.5}$ & $72.0_{\pm 0.0}$ & $45.3_{\pm 0.0}$ & $17.1_{\pm 0.3}$ & $48.1_{\pm 0.4}$ & $56.6_{\pm 0.1}$ & $37.2_{\pm 0.0}$ \\
+NEO & \rev{$31.0_{\pm 0.1}$} & \rev{$33.0_{\pm 0.1}$} & \rev{$31.8_{\pm 0.1}$} & \rev{$22.8_{\pm 0.1}$} & \rev{$17.2_{\pm 0.2}$} & \rev{$31.1_{\pm 0.2}$} & \rev{$33.2_{\pm 0.2}$} & \rev{$49.1_{\pm 0.2}$} & \rev{$46.8_{\pm 0.1}$} & \rev{$48.0_{\pm 0.1}$} & \rev{$72.2_{\pm 0.1}$} & \rev{$46.4_{\pm 0.1}$} & \rev{$32.7_{\pm 0.3}$} & \rev{$49.2_{\pm 0.4}$} & \rev{$57.5_{\pm 0.1}$} & \rev{$40.1_{\pm 0.0}$} \\
+MixTTA & $29.9_{\pm 0.1}$ & $32.6_{\pm 0.5}$ & $30.6_{\pm 0.2}$ & $18.5_{\pm 0.0}$ & $17.0_{\pm 0.1}$ & $29.9_{\pm 0.2}$ & $31.5_{\pm 0.2}$ & $45.4_{\pm 0.3}$ & $44.6_{\pm 0.2}$ & $33.9_{\pm 2.6}$ & $72.2_{\pm 0.1}$ & $44.8_{\pm 0.3}$ & $13.5_{\pm 0.6}$ & $49.3_{\pm 0.2}$ & $56.3_{\pm 0.0}$ & $36.7_{\pm 0.3}$ \\
\rowcolor{wcwrow} \wcwfirst{+WCW} & \rev{$\mathbf{37.1}_{\pm 0.0}$} & \rev{$\mathbf{38.9}_{\pm 0.1}$} & \rev{$\mathbf{37.7}_{\pm 0.2}$} & $\mathbf{28.5}_{\pm 0.1}$ & $\mathbf{24.0}_{\pm 0.2}$ & $\mathbf{37.6}_{\pm 0.0}$ & $\mathbf{40.4}_{\pm 0.1}$ & $\mathbf{51.9}_{\pm 0.1}$ & $\mathbf{52.2}_{\pm 0.1}$ & \rev{$\mathbf{56.7}_{\pm 0.1}$} & \rev{$\mathbf{72.6}_{\pm 0.0}$} & $\mathbf{50.8}_{\pm 0.1}$ & $\mathbf{42.6}_{\pm 0.2}$ & \rev{$\mathbf{52.5}_{\pm 0.2}$} & $\mathbf{59.1}_{\pm 0.0}$ & \wcwlast{$\mathbf{45.5}_{\pm 0.0}$} \\
\midrule
DeYO & $42.7_{\pm 0.2}$ & $45.1_{\pm 0.2}$ & $44.1_{\pm 0.1}$ & $23.0_{\pm 0.2}$ & $24.1_{\pm 0.1}$ & $41.7_{\pm 0.1}$ & $26.2_{\pm 10.9}$ & $54.0_{\pm 0.0}$ & $52.0_{\pm 0.1}$ & $39.6_{\pm 26.3}$ & $73.3_{\pm 0.0}$ & $53.4_{\pm 0.1}$ & $47.7_{\pm 0.4}$ & $60.1_{\pm 0.3}$ & $59.8_{\pm 0.1}$ & $45.8_{\pm 1.7}$ \\
+TCA & $42.8_{\pm 0.1}$ & $45.2_{\pm 0.2}$ & $44.1_{\pm 0.2}$ & $23.9_{\pm 0.2}$ & $24.8_{\pm 0.2}$ & $42.0_{\pm 0.2}$ & $28.7_{\pm 10.2}$ & $54.4_{\pm 0.1}$ & $52.3_{\pm 0.0}$ & $27.9_{\pm 21.9}$ & $73.3_{\pm 0.1}$ & $53.7_{\pm 0.1}$ & $48.2_{\pm 0.4}$ & $60.3_{\pm 0.1}$ & $60.0_{\pm 0.1}$ & $45.5_{\pm 0.8}$ \\
+NEO & \rev{$44.2_{\pm 0.1}$} & \rev{$46.2_{\pm 0.2}$} & \rev{$45.3_{\pm 0.1}$} & \rev{$34.3_{\pm 0.0}$} & \rev{$31.7_{\pm 0.1}$} & \rev{$43.7_{\pm 0.1}$} & \rev{$45.8_{\pm 0.1}$} & \rev{$55.9_{\pm 0.1}$} & \rev{$53.5_{\pm 0.1}$} & \rev{$\mathbf{60.3}_{\pm 0.1}$} & \rev{$\mathbf{73.4}_{\pm 0.0}$} & \rev{$54.9_{\pm 0.1}$} & \rev{$51.3_{\pm 0.3}$} & \rev{$61.4_{\pm 0.1}$} & \rev{$60.8_{\pm 0.1}$} & \rev{$50.8_{\pm 0.0}$} \\
+MixTTA & $44.1_{\pm 0.6}$ & \rev{$\mathbf{46.5}_{\pm 0.2}$} & $45.2_{\pm 0.4}$ & $22.9_{\pm 0.2}$ & $25.2_{\pm 0.2}$ & $43.7_{\pm 0.2}$ & $30.2_{\pm 1.7}$ & $55.1_{\pm 0.4}$ & $52.5_{\pm 0.2}$ & $21.0_{\pm 27.7}$ & \rev{$\mathbf{73.4}_{\pm 0.1}$} & $54.0_{\pm 0.2}$ & $51.2_{\pm 0.4}$ & $61.6_{\pm 0.2}$ & $59.9_{\pm 0.1}$ & $45.8_{\pm 1.8}$ \\
\rowcolor{wcwrow} \wcwfirst{+WCW} & \rev{$\mathbf{44.4}_{\pm 0.2}$} & \rev{$\mathbf{46.5}_{\pm 0.1}$} & \rev{$\mathbf{45.6}_{\pm 0.2}$} & $\mathbf{35.9}_{\pm 0.2}$ & $\mathbf{35.4}_{\pm 0.4}$ & \rev{$\mathbf{45.6}_{\pm 0.1}$} & $\mathbf{49.2}_{\pm 0.1}$ & \rev{$\mathbf{56.7}_{\pm 0.1}$} & \rev{$\mathbf{54.6}_{\pm 0.1}$} & $60.1_{\pm 0.4}$ & $73.1_{\pm 0.0}$ & \rev{$\mathbf{55.8}_{\pm 0.1}$} & $\mathbf{54.3}_{\pm 0.0}$ & \rev{$\mathbf{62.3}_{\pm 0.0}$} & $\mathbf{61.5}_{\pm 0.1}$ & \wcwlast{\rev{$\mathbf{52.1}_{\pm 0.1}$}} \\
\midrule
ReCAP & $43.4_{\pm 0.1}$ & $45.8_{\pm 0.1}$ & $44.4_{\pm 0.1}$ & $26.8_{\pm 1.2}$ & $26.7_{\pm 0.9}$ & $43.4_{\pm 0.1}$ & $41.8_{\pm 3.9}$ & $55.8_{\pm 0.3}$ & $52.9_{\pm 0.1}$ & $40.8_{\pm 27.0}$ & $73.5_{\pm 0.0}$ & $54.7_{\pm 0.1}$ & $40.6_{\pm 13.8}$ & $61.6_{\pm 0.1}$ & $60.7_{\pm 0.1}$ & $47.5_{\pm 2.5}$ \\
+TCA & $43.5_{\pm 0.3}$ & $45.9_{\pm 0.1}$ & $44.7_{\pm 0.1}$ & $27.7_{\pm 1.2}$ & $27.3_{\pm 0.9}$ & $43.7_{\pm 0.1}$ & $43.8_{\pm 1.0}$ & $56.3_{\pm 0.3}$ & $53.2_{\pm 0.1}$ & $60.1_{\pm 0.3}$ & $73.5_{\pm 0.1}$ & $54.8_{\pm 0.1}$ & $43.1_{\pm 11.3}$ & $61.7_{\pm 0.1}$ & $60.9_{\pm 0.1}$ & $49.3_{\pm 0.6}$ \\
+NEO & \rev{$44.4_{\pm 0.1}$} & \rev{$\mathbf{46.6}_{\pm 0.2}$} & \rev{$\mathbf{45.6}_{\pm 0.1}$} & \rev{$34.7_{\pm 0.4}$} & \rev{$32.5_{\pm 0.1}$} & \rev{$44.8_{\pm 0.2}$} & \rev{$47.5_{\pm 0.0}$} & \rev{$56.9_{\pm 0.1}$} & \rev{$54.0_{\pm 0.1}$} & \rev{$\mathbf{60.9}_{\pm 0.3}$} & \rev{$73.5_{\pm 0.0}$} & \rev{$55.7_{\pm 0.1}$} & \rev{$52.9_{\pm 0.1}$} & \rev{$62.4_{\pm 0.0}$} & \rev{$61.5_{\pm 0.0}$} & \rev{$51.6_{\pm 0.0}$} \\
+MixTTA & \rev{$\mathbf{44.5}_{\pm 0.3}$} & \rev{$\mathbf{46.6}_{\pm 0.1}$} & $45.4_{\pm 0.3}$ & $26.4_{\pm 0.3}$ & $28.5_{\pm 0.5}$ & $45.9_{\pm 0.2}$ & $32.9_{\pm 10.0}$ & $57.0_{\pm 0.3}$ & $53.7_{\pm 0.2}$ & $21.7_{\pm 28.5}$ & \rev{$\mathbf{73.6}_{\pm 0.1}$} & $55.3_{\pm 0.2}$ & $53.9_{\pm 0.4}$ & \rev{$\mathbf{63.1}_{\pm 0.1}$} & $60.9_{\pm 0.0}$ & $47.3_{\pm 2.2}$ \\
\rowcolor{wcwrow} \wcwfirst{+WCW} & $44.3_{\pm 0.1}$ & $46.5_{\pm 0.3}$ & $45.3_{\pm 0.4}$ & $\mathbf{36.0}_{\pm 0.1}$ & \rev{$\mathbf{35.5}_{\pm 0.5}$} & \rev{$\mathbf{46.1}_{\pm 0.3}$} & $\mathbf{49.8}_{\pm 0.1}$ & \rev{$\mathbf{57.3}_{\pm 0.2}$} & \rev{$\mathbf{54.6}_{\pm 0.2}$} & $60.6_{\pm 0.1}$ & $73.0_{\pm 0.0}$ & \rev{$\mathbf{56.0}_{\pm 0.1}$} & \rev{$\mathbf{54.8}_{\pm 0.3}$} & $62.6_{\pm 0.1}$ & \rev{$\mathbf{61.6}_{\pm 0.1}$} & \wcwlast{\rev{$\mathbf{52.3}_{\pm 0.0}$}} \\
\midrule
\multicolumn{17}{@{}l}{\textit{ViT-B/16}} \\
Source & $16.8_{\pm 0.0}$ & $12.0_{\pm 0.0}$ & $16.5_{\pm 0.0}$ & $29.2_{\pm 0.0}$ & $23.6_{\pm 0.0}$ & $33.9_{\pm 0.0}$ & $27.3_{\pm 0.0}$ & $15.8_{\pm 0.0}$ & $26.6_{\pm 0.0}$ & $47.5_{\pm 0.0}$ & $55.4_{\pm 0.0}$ & $44.3_{\pm 0.0}$ & $31.0_{\pm 0.0}$ & $45.1_{\pm 0.0}$ & $49.1_{\pm 0.0}$ & $31.6_{\pm 0.0}$ \\
+TCA & $17.3_{\pm 0.0}$ & $12.6_{\pm 0.0}$ & $17.0_{\pm 0.0}$ & $29.3_{\pm 0.0}$ & $23.9_{\pm 0.0}$ & $34.7_{\pm 0.0}$ & $28.0_{\pm 0.0}$ & $16.5_{\pm 0.0}$ & $27.1_{\pm 0.0}$ & $48.6_{\pm 0.0}$ & $55.5_{\pm 0.0}$ & $44.8_{\pm 0.0}$ & $32.0_{\pm 0.0}$ & $45.3_{\pm 0.0}$ & $49.1_{\pm 0.0}$ & $32.1_{\pm 0.0}$ \\
+NEO & $19.7_{\pm 0.0}$ & $14.7_{\pm 0.0}$ & $19.2_{\pm 0.0}$ & $33.3_{\pm 0.0}$ & $26.7_{\pm 0.0}$ & $37.1_{\pm 0.0}$ & $31.1_{\pm 0.0}$ & $18.8_{\pm 0.0}$ & $30.1_{\pm 0.0}$ & $52.7_{\pm 0.0}$ & $57.4_{\pm 0.0}$ & $48.2_{\pm 0.0}$ & $36.2_{\pm 0.0}$ & $47.5_{\pm 0.0}$ & $52.0_{\pm 0.0}$ & $35.0_{\pm 0.0}$ \\
+MixTTA & \textemdash & \textemdash & \textemdash & \textemdash & \textemdash & \textemdash & \textemdash & \textemdash & \textemdash & \textemdash & \textemdash & \textemdash & \textemdash & \textemdash & \textemdash & \textemdash \\
\rowcolor{wcwrow} \wcwfirst{+WCW} & $\mathbf{21.3}_{\pm 0.0}$ & $\mathbf{16.3}_{\pm 0.0}$ & $\mathbf{21.1}_{\pm 0.0}$ & $\mathbf{35.3}_{\pm 0.0}$ & $\mathbf{28.8}_{\pm 0.1}$ & $\mathbf{39.7}_{\pm 0.0}$ & $\mathbf{33.9}_{\pm 0.1}$ & $\mathbf{20.9}_{\pm 0.0}$ & $\mathbf{32.2}_{\pm 0.0}$ & $\mathbf{55.4}_{\pm 0.1}$ & $\mathbf{58.7}_{\pm 0.1}$ & $\mathbf{51.2}_{\pm 0.0}$ & $\mathbf{39.1}_{\pm 0.1}$ & $\mathbf{49.2}_{\pm 0.0}$ & $\mathbf{53.5}_{\pm 0.0}$ & \wcwlast{$\mathbf{37.1}_{\pm 0.0}$} \\
\midrule
SAR & $45.6_{\pm 0.1}$ & $43.2_{\pm 0.1}$ & $46.3_{\pm 0.1}$ & $53.6_{\pm 0.0}$ & $50.5_{\pm 0.1}$ & $57.6_{\pm 0.1}$ & $53.1_{\pm 0.2}$ & $58.7_{\pm 0.1}$ & $54.8_{\pm 2.9}$ & $68.9_{\pm 0.2}$ & $75.4_{\pm 0.7}$ & $65.6_{\pm 0.1}$ & $58.1_{\pm 0.1}$ & $69.0_{\pm 0.1}$ & $66.3_{\pm 0.1}$ & $57.8_{\pm 0.2}$ \\
+TCA & $45.7_{\pm 0.1}$ & $43.3_{\pm 0.2}$ & $46.4_{\pm 0.1}$ & $53.6_{\pm 0.1}$ & $50.6_{\pm 0.2}$ & $57.7_{\pm 0.0}$ & $53.4_{\pm 0.2}$ & $59.0_{\pm 0.1}$ & $56.5_{\pm 2.2}$ & $69.0_{\pm 0.1}$ & $75.4_{\pm 0.6}$ & $65.6_{\pm 0.1}$ & $58.3_{\pm 0.1}$ & $69.0_{\pm 0.0}$ & $66.4_{\pm 0.1}$ & $58.0_{\pm 0.2}$ \\
+NEO & \rev{$46.7_{\pm 0.2}$} & \rev{$44.3_{\pm 0.1}$} & \rev{$47.6_{\pm 0.1}$} & \rev{$54.7_{\pm 0.1}$} & \rev{$52.4_{\pm 0.1}$} & \rev{$58.5_{\pm 0.1}$} & \rev{$54.8_{\pm 0.2}$} & \rev{$60.2_{\pm 0.2}$} & \rev{$61.4_{\pm 0.1}$} & \rev{$69.9_{\pm 0.0}$} & \rev{$75.4_{\pm 0.2}$} & \rev{$66.3_{\pm 0.0}$} & \rev{$60.7_{\pm 0.1}$} & \rev{$69.6_{\pm 0.0}$} & $67.3_{\pm 0.1}$ & \rev{$59.3_{\pm 0.1}$} \\
+MixTTA & $47.1_{\pm 0.3}$ & $44.9_{\pm 0.3}$ & $48.4_{\pm 0.3}$ & $52.0_{\pm 0.4}$ & $49.5_{\pm 1.2}$ & $57.0_{\pm 0.4}$ & $51.6_{\pm 0.4}$ & $59.5_{\pm 0.7}$ & $58.7_{\pm 0.5}$ & $69.0_{\pm 0.1}$ & $\mathbf{76.0}_{\pm 0.0}$ & $65.4_{\pm 0.3}$ & $56.0_{\pm 0.6}$ & $67.4_{\pm 1.5}$ & $66.1_{\pm 0.1}$ & $57.9_{\pm 0.2}$ \\
\rowcolor{wcwrow} \wcwfirst{+WCW} & $\mathbf{49.4}_{\pm 0.1}$ & $\mathbf{47.7}_{\pm 0.3}$ & $\mathbf{50.3}_{\pm 0.1}$ & $\mathbf{55.9}_{\pm 0.1}$ & $\mathbf{54.4}_{\pm 0.2}$ & $\mathbf{60.3}_{\pm 0.1}$ & $\mathbf{57.7}_{\pm 0.1}$ & $\mathbf{62.4}_{\pm 0.1}$ & $\mathbf{62.7}_{\pm 0.0}$ & $\mathbf{71.0}_{\pm 0.1}$ & $75.8_{\pm 0.4}$ & $\mathbf{67.0}_{\pm 0.1}$ & $\mathbf{63.6}_{\pm 0.1}$ & $\mathbf{70.7}_{\pm 0.0}$ & $\mathbf{68.3}_{\pm 0.0}$ & \wcwlast{$\mathbf{61.1}_{\pm 0.1}$} \\
\midrule
DeYO & $55.2_{\pm 0.1}$ & $55.6_{\pm 0.1}$ & $56.3_{\pm 0.0}$ & $58.9_{\pm 0.0}$ & $59.4_{\pm 0.2}$ & $64.4_{\pm 0.1}$ & $46.5_{\pm 3.0}$ & $68.1_{\pm 0.1}$ & $66.5_{\pm 0.1}$ & $73.8_{\pm 0.0}$ & $78.4_{\pm 0.1}$ & $68.3_{\pm 0.0}$ & $69.0_{\pm 0.1}$ & $73.9_{\pm 0.1}$ & $70.9_{\pm 0.0}$ & $64.3_{\pm 0.2}$ \\
+TCA & $55.2_{\pm 0.1}$ & $55.6_{\pm 0.2}$ & $56.3_{\pm 0.0}$ & $58.9_{\pm 0.0}$ & $59.4_{\pm 0.1}$ & $64.3_{\pm 0.1}$ & $49.5_{\pm 5.6}$ & $68.1_{\pm 0.1}$ & $66.5_{\pm 0.0}$ & $73.8_{\pm 0.1}$ & $78.4_{\pm 0.1}$ & $68.3_{\pm 0.1}$ & $69.0_{\pm 0.1}$ & $73.9_{\pm 0.1}$ & $70.9_{\pm 0.1}$ & $64.5_{\pm 0.4}$ \\
+NEO & \rev{$55.6_{\pm 0.2}$} & \rev{$56.1_{\pm 0.2}$} & \rev{$56.7_{\pm 0.1}$} & $59.2_{\pm 0.1}$ & $59.9_{\pm 0.1}$ & $64.6_{\pm 0.1}$ & \rev{$62.6_{\pm 0.2}$} & \rev{$68.5_{\pm 0.1}$} & \rev{$66.9_{\pm 0.1}$} & \rev{$73.9_{\pm 0.1}$} & $78.4_{\pm 0.1}$ & \rev{$68.5_{\pm 0.1}$} & $69.5_{\pm 0.0}$ & \rev{$74.0_{\pm 0.1}$} & \rev{$71.1_{\pm 0.1}$} & $65.7_{\pm 0.0}$ \\
+MixTTA & $56.2_{\pm 0.0}$ & $56.8_{\pm 0.2}$ & $57.2_{\pm 0.1}$ & $58.6_{\pm 0.2}$ & $59.9_{\pm 0.3}$ & $\mathbf{65.6}_{\pm 0.3}$ & $63.9_{\pm 0.4}$ & $\mathbf{69.3}_{\pm 0.1}$ & $\mathbf{67.6}_{\pm 0.1}$ & $\mathbf{74.5}_{\pm 0.1}$ & $\mathbf{78.8}_{\pm 0.1}$ & $\mathbf{69.0}_{\pm 0.1}$ & $69.4_{\pm 0.2}$ & $\mathbf{74.7}_{\pm 0.1}$ & $\mathbf{71.5}_{\pm 0.1}$ & $66.2_{\pm 0.1}$ \\
\rowcolor{wcwrow} \wcwfirst{+WCW} & $\mathbf{56.7}_{\pm 0.1}$ & $\mathbf{57.3}_{\pm 0.1}$ & $\mathbf{57.8}_{\pm 0.0}$ & $\mathbf{60.0}_{\pm 0.1}$ & $\mathbf{60.7}_{\pm 0.0}$ & $\mathbf{65.6}_{\pm 0.1}$ & $\mathbf{64.4}_{\pm 0.1}$ & $69.1_{\pm 0.2}$ & $67.4_{\pm 0.0}$ & $74.2_{\pm 0.1}$ & $78.5_{\pm 0.1}$ & $68.9_{\pm 0.1}$ & $\mathbf{70.1}_{\pm 0.1}$ & $74.2_{\pm 0.1}$ & $71.4_{\pm 0.0}$ & \wcwlast{$\mathbf{66.4}_{\pm 0.0}$} \\
\midrule
ReCAP & $56.0_{\pm 0.1}$ & $56.8_{\pm 0.2}$ & $57.2_{\pm 0.2}$ & $59.1_{\pm 0.3}$ & $60.3_{\pm 0.0}$ & $65.5_{\pm 0.0}$ & $47.3_{\pm 14.3}$ & $69.2_{\pm 0.1}$ & $67.3_{\pm 0.1}$ & $74.0_{\pm 0.1}$ & $78.5_{\pm 0.0}$ & $65.7_{\pm 2.9}$ & $70.1_{\pm 0.1}$ & $74.4_{\pm 0.1}$ & $71.3_{\pm 0.0}$ & $64.8_{\pm 1.0}$ \\
+TCA & $56.0_{\pm 0.2}$ & $56.9_{\pm 0.1}$ & $57.2_{\pm 0.1}$ & $59.2_{\pm 0.1}$ & $60.3_{\pm 0.1}$ & $65.4_{\pm 0.0}$ & $57.2_{\pm 5.8}$ & $69.1_{\pm 0.1}$ & $67.4_{\pm 0.1}$ & $74.0_{\pm 0.1}$ & $78.5_{\pm 0.1}$ & $66.2_{\pm 2.0}$ & $70.1_{\pm 0.1}$ & $74.4_{\pm 0.1}$ & $71.4_{\pm 0.1}$ & $65.6_{\pm 0.4}$ \\
+NEO & \rev{$56.3_{\pm 0.1}$} & \rev{$57.1_{\pm 0.1}$} & \rev{$57.7_{\pm 0.1}$} & \rev{$59.6_{\pm 0.1}$} & \rev{$60.4_{\pm 0.1}$} & \rev{$65.5_{\pm 0.1}$} & \rev{$64.3_{\pm 0.1}$} & \rev{$69.4_{\pm 0.2}$} & \rev{$67.5_{\pm 0.1}$} & \rev{$74.2_{\pm 0.1}$} & $78.6_{\pm 0.0}$ & \rev{$67.9_{\pm 0.0}$} & \rev{$70.4_{\pm 0.1}$} & \rev{$74.5_{\pm 0.1}$} & \rev{$71.4_{\pm 0.0}$} & \rev{$66.3_{\pm 0.0}$} \\
+MixTTA & $56.6_{\pm 0.1}$ & $57.5_{\pm 0.3}$ & $57.9_{\pm 0.1}$ & $58.6_{\pm 0.3}$ & $60.6_{\pm 0.1}$ & $\mathbf{66.3}_{\pm 0.1}$ & $\mathbf{66.5}_{\pm 0.1}$ & $\mathbf{70.1}_{\pm 0.1}$ & $\mathbf{68.3}_{\pm 0.1}$ & $\mathbf{74.5}_{\pm 0.1}$ & $\mathbf{78.8}_{\pm 0.1}$ & $67.9_{\pm 0.1}$ & $\mathbf{70.8}_{\pm 0.0}$ & $\mathbf{75.0}_{\pm 0.0}$ & $\mathbf{71.8}_{\pm 0.1}$ & $66.8_{\pm 0.1}$ \\
\rowcolor{wcwrow} \wcwfirst{+WCW} & $\mathbf{57.3}_{\pm 0.1}$ & $\mathbf{58.0}_{\pm 0.1}$ & $\mathbf{58.3}_{\pm 0.1}$ & $\mathbf{60.3}_{\pm 0.1}$ & $\mathbf{61.1}_{\pm 0.0}$ & $\mathbf{66.3}_{\pm 0.0}$ & $65.5_{\pm 0.1}$ & $69.6_{\pm 0.0}$ & $67.9_{\pm 0.1}$ & $74.4_{\pm 0.1}$ & $78.5_{\pm 0.0}$ & $\mathbf{68.7}_{\pm 0.1}$ & $70.6_{\pm 0.1}$ & $74.6_{\pm 0.0}$ & $71.6_{\pm 0.0}$ & \wcwlast{$\mathbf{66.9}_{\pm 0.0}$} \\
\bottomrule
\end{tabular}}
\end{table}

\FloatBarrier

\end{document}